\documentclass[10pt]{article}
\usepackage{balance}
\usepackage[top=2.5cm, bottom=2.9cm, left=2.5cm,
right=2.5cm]{geometry}
\usepackage{amsmath,amsfonts,bm}

\def\eqref#1{equation~\ref{#1}}
\def\Eqref#1{Equation~\ref{#1}}
\def\1{\bm{1}}

\DeclareMathAlphabet{\mathsfit}{\encodingdefault}{\sfdefault}{m}{sl}
\SetMathAlphabet{\mathsfit}{bold}{\encodingdefault}{\sfdefault}{bx}{n}

\newcommand{\R}{\mathbb{R}}

\usepackage[authoryear,round]{natbib}
\usepackage{hyperref}
\usepackage{url}
\usepackage{graphicx}
\usepackage{tikz}
\usetikzlibrary{arrows.meta,positioning,calc}
\usepackage{amsmath,amssymb,amsthm,mathtools,bm}
\usepackage{enumitem}
\usepackage{microtype}
\usepackage{xcolor}
\usepackage{booktabs}
\usepackage{caption}
\usepackage{subcaption}

\newtheorem{theorem}{Theorem}
\newtheorem{lemma}{Lemma}
\newtheorem{proposition}{Proposition}
\newtheorem{assumption}{Assumption}

\newtheorem{corollary}{Corollary}
 
\newcommand{\X}{\mathcal{X}}
\newcommand{\W}{\mathbf{W}}

\newcommand{\cvec}{\mathbf{c}}

\def\O{\mathcal{O}}

\def\X{\mathcal{X}}

\def\Z{\mathcal{Z}}

\def\bW{\mathbf{W}}

\def\0{\mathbf{0}}

\usepackage[capitalize,noabbrev]{cleveref}

\theoremstyle{plain}

\usepackage[textsize=tiny]{todonotes}

\begin{document}

\title{Understanding Deep One-Class Classification: A Training-Dynamics Viewpoint}
\author{Puyu Wang$^1$ \quad Marcio Monteiro$^1$ \quad Dennis Wagner$^1$ \quad Junyu Zhou$^2$ \quad Boris Ndjia Njike$^1$ \\ \quad Sophie Fellenz$^1$    \quad Marius Kloft$^1$ \\ 
\smallskip \\
$^{1}$ RPTU Kaiserslautern-Landau, Kaiserslautern, Germany\\
$^{2}$ Catholic University of Eichstätt-Ingolstadt, Ingolstadt, Germany}

 \date{}

\maketitle

\begin{abstract}
Deep one-class classification (DOCC) maps normal samples toward a fixed center, yet at test time it must distinguish unseen normal and anomalous inputs. How DOCC training shapes representations of inputs that never appear in the training objective remains poorly understood. We study the training dynamics of DOCC under gradient descent and derive a finite-time first-order description of the representation change of an unseen input. We show that its movement is determined by cumulative normal-sample updates transferred through gradient coupling, while the representations of normal training samples are progressively driven toward the center. This analysis identifies two key factors governing the behavior of unseen inputs: their initial separation from the center and the training-induced displacement. These factors explain representative success and failure cases for both unseen normal and anomalous inputs and yield a sufficient condition for an anomaly to remain detectable after training. We further extend the training-dynamics view to anomaly supervision and explain how labeled anomalies induce additional displacements that can correct anomalies missed by one-class training. Experiments support the predicted representation dynamics, anomaly scores, failure modes, and coupling geometry under Gaussian initialization. 
\end{abstract}

% ============================================================
\section{Introduction}
% ============================================================

Detecting deviations from normality is an integral aspect of many domains, including medical diagnosis, safety, security, and optimization \citep{yao2026rethinking}. Such deviations are generally called \emph{anomalies}. Automating Anomaly Detection (AD) is necessary to deal with the large amounts of complex data. 

One of the first methods to provide a neural-network-based solution to AD was Deep One-Class Classification (DOCC), which encloses normal data in a hypersphere in the feature space of a neural network. DOCC is a fundamental element of some of the most significant advancements in the field of AD \citep{shen2020timeseries,liznerski2022exposing}, and to this day, it and its extensions, e.g. Deep Semi-Supervised AD (Deep SAD) \citep{ruff2020deep}, are important baselines for evaluations in different areas of deep AD \citep{ye2025drl, tsai2025anollm, yao2026rethinking}. 

A central difficulty in AD is the lack of anomaly labels. Most AD methods, including DOCC, are trained using only normal data, while some extensions incorporate a limited amount of labeled anomalies or auxiliary data from other domains \citep{ruff2020rethinking}. Outlier exposure (OE) \cite{hendrycks2019deep}, the technique of including out-of-domain data in DOCC through its semi-supervised extension Deep SAD, has improved performance on existing benchmarks by up to 30\% AUC-ROC \citep{liznerski2021explainable}, marking an important advance in the field.

Despite their empirical success, DOCC and deep AD more broadly remain largely unexplored theoretically. \citet{steinwart2005classification} established a connection between shallow AD and binary classification of the normal-data distribution vs. a uniform distribution. Building on this connection, \citet{zhou2026learningdetectcyberattacks} proposed a neural-network classifier and showed that its excess risk converges to the optimum identified in \citet{steinwart2005classification}.  Further related work is discussed in Appendix~\ref{sec:relatedwork}.

However, for neural networks, the learned detector is shaped by the optimization dynamics: the objective is nonconvex, and the solution reached by gradient descent can depend on the initialization and training trajectory~\citep{jacot2018neural,du2019gradient,arora2019fine}. These dynamics remain poorly understood for DOCC and Deep SAD. %A key difficulty is that unseen inputs do not appear in the training objective, so their representations are not directly constrained by an optimality condition and must instead be tracked along the nonlinear training trajectory. 

In this work, we derive a finite-time first-order description of the training dynamics of DOCC and Deep SAD. It shows that the representations of the normal training samples contract toward the center, while the representation of an unseen input is displaced by the accumulated updates of the training samples, transferred through the gradient coupling between that input and the training samples.
 
Adding labeled anomalies during training, as in Deep SAD, introduces an additional anomaly-induced displacement that can help correct missed anomalies. 
The analysis yields a sufficient condition for an unseen anomaly to remain detectable after DOCC training and, under the first-order approximation, explains when anomaly supervision can move a missed anomaly outside the normal region. 
Detection is thus governed by the initial separation from the center and the training-induced displacement, which explain the success and failure cases in Sec.~\ref{sec:why}.

Our contributions are as follows.
\begin{itemize}[leftmargin=2em]
   \item We derive a finite-time first-order description of how DOCC training moves the representations of unseen inputs through gradient coupling, and a sufficient condition for an unseen anomaly to remain detectable (Sec.~\ref{sec:how}--\ref{sec:why}).
   \item We show that, under Gaussian initialization, the gradient coupling concentrates around a deterministic deep ReLU kernel of the input inner product (Sec.~\ref{sec:initialization}).
   \item We extend the analysis to Deep SAD, where labeled anomalies generate repulsive updates transferred through the same coupling, and derive a first-order sufficient condition for these updates to correct missed anomalies (Sec.~\ref{sec:anomaly}).
   \item We confirm the predicted representation dynamics, anomaly scores, and failure modes experimentally and examine the coupling geometry under Gaussian initialization (Sec.~\ref{sec:experiments}).
\end{itemize}

% ============================================================
\section{Deep One-Class Classification}
\label{sec:setup}

This section  introduces the one-class AD problem, the DOCC score and objective, the ReLU network that parameterizes the representation, and the gradient-descent procedure by which it is trained.

\paragraph{One-class AD setting.}
In classical one-class AD, training data is available only from the normal class. We study the case when additional information is available in Sec.~\ref{sec:anomaly}. Let $P_{\mathrm{N}}$ denote the distribution of normal observations on the input domain $\X\subseteq\R^d$, and let $S=(x_1,\ldots,x_n)\sim P_{\mathrm{N}}^n$ be the training sample.  Our goal is to learn an anomaly score $s_{\W}:\X\to[0,\infty)$ that assigns small values to normal observations and large values to anomalous ones. Given a threshold $\tau>0$, an observation $x$ is declared anomalous whenever $s_{\W}(x)>\tau$.

\paragraph{DOCC score and objective.}
%DOCC \citep{ruff2018deep} constructs the anomaly score through a learned representation $\phi_{\W}:\X\to\R^s$ by measuring its squared distance to a fixed center $\cvec\in\R^s$: $s_{\W}(x)=\|\phi_{\W}(x)-\cvec\|_2^2$. Under this scoring rule, an observation is accepted as normal when its representation lies within the ball of radius $\sqrt{\tau}$ centered at $\cvec$.
The anomaly score of DOCC \citep{ruff2018deep} is defined as the squared distance of a learned representation $\phi_{\W}:\X\to\R^s$ to a fixed center $\cvec\in\R^s$: $s_{\W}(x)=\|\phi_{\W}(x)-\cvec\|_2^2$. 
With this scoring rule, an observation is accepted as normal when its representation lies within the ball of radius $\sqrt{\tau}$ centered at $\cvec$. 
The representation is learned through the DOCC objective
\begin{equation}
\min_{\W} F_n(\W), \qquad F_n(\W)=\frac{1}{2n}\sum_{i=1}^n\|\phi_{\W}(x_i)-\cvec\|_2^2+\frac{\lambda}{2}\|\W\|_2^2,
\label{eq:objective}
\end{equation}
where $\lambda\ge0$ is the regularization parameter and $\|\W\|_2$ denotes the Euclidean norm of the vector of all trainable parameters. We fix a nonzero center $\cvec$ throughout training to exclude the trivial zero solution that would be admissible if the center were zero or jointly optimized alongside $\W$.

\paragraph{Deep ReLU network.}
We parameterize $\phi_{\W}$ by a fully connected ReLU network with $L$ hidden layers of width $m$ and a fixed linear output map, following \citet{zhou2026optimal}. The network is bias-free, consistent with the recommendation of \citet{ruff2018deep} to avoid trivial constant representations enabled by biases. For an input $x\in\X$, we define the layers of our network $h^1_{\W}(x)=\sqrt{ {2}/{m}}\,\sigma(W^1x)$ with $W^1\in\R^{m\times d}$, and   $h^\ell_{\W}(x)=\sqrt{ {2}/{m}}\,\sigma \left(W^\ell h^{\ell-1}_{\W}(x)\right)$ with $W^\ell\in\R^{m\times m}$ for $ \ell=2,\ldots,L$, 
and set $\phi_{\W}(x)=Ah^L_{\W}(x)$. Here $\sigma(u)=\max\{u,0\}$ is applied coordinate-wise. The entries of $A\in\R^{s\times m}$ are drawn independently from $\operatorname{Unif}\{-1,1\}$, independently of $\W(0)$, and $A$ is held fixed throughout training. The trainable parameters are $\W=(W^1,\ldots,W^L)$, with $\|\W\|_2^2=\sum_{\ell=1}^L\|W^\ell\|_{\mathrm{F}}^2$, where $\|\cdot\|_{\mathrm{F}}$ denotes the Frobenius norm.  

\paragraph{Gradient descent training.}
After initializing the weights at $\W(0)$, we minimize $F_n(\W)$ by gradient descent (GD): $\W(t+1)=\W(t)-\eta\nabla F_n(\W(t)) $ for $ t=0,\ldots,T-1,$ 
where $\eta>0$ is the step size. At nondifferentiable points of the ReLU activation, we use the convention $\sigma'(0)=0$. After $T$ iterations, the learned anomaly score is $s_T(x):=s_{\W(T)}(x)=\|\phi_{\W(T)}(x)-\cvec\|_2^2$. Although the training objective is evaluated only on $S$, the shared parameter updates also change the representations of unseen inputs. We study this effect along the training trajectory.

\section{A Training-Dynamics View of Deep One-Class Classification}
\label{sec:mechanism}

DOCC is trained only on normal samples, yet must distinguish unseen normal and anomalous inputs at test time. A central question is therefore how normal-data training shapes learned representations, both for the training samples themselves and for inputs that never appear during training. 

In this section, we develop a training-dynamics description of these effects and use it to understand when unseen anomalies remain detectable, when detection can fail, and how initialization shapes the transfer of normal-data updates. The formal conditions and finite-width error bounds underlying the analysis are given in Appendix~\ref{app:how}--\ref{app:ini}.

\subsection{How Normal-Data Training Affects Unseen Inputs}
\label{sec:how}

We begin by examining how the update generated by a normal training sample $x_i$ affects an unseen input $x$. Let $r_i(t):=\phi_{\W(t)}(x_i)-\cvec$ denote the residual of $x_i$ at iteration $t$, and let $J_{\W}(x)$ denote the Jacobian of $\phi_{\W}(x)$ with respect to the trainable parameters. From the GD update \[\W(t+1)-\W(t)
= -\frac{\eta}{n}\sum\nolimits_{i=1}^n J_{\W(t)}(x_i)^\top r_i(t) -\eta\lambda\W(t),\] 
the data-fitting update generated by $x_i$ is
$-\frac{\eta}{n}J_{\W(t)}(x_i)^\top r_i(t)$.
 
Although an unseen input $x$ does not appear in the training objective, the update generated by $x_i$ also changes its representation. Linearizing $\phi_{\W}(x)$ w.r.t.\ $\W$ around $\W(t)$, the first-order contribution of $x_i$ is
$-\frac{\eta}{n}J_{\W(t)}(x)J_{\W(t)}(x_i)^\top r_i(t)$.
Thus, the gradient coupling $J_{\W(t)}(x)J_{\W(t)}(x_i)^\top$ controls how this update is transferred to $x$. We use its value at initialization to obtain a time-independent first-order description: 
\begin{align}\label{eq:drift}
K_0(x,x_i)
:=
J_{\W(0)}(x)J_{\W(0)}(x_i)^\top.
\end{align}
We then define
$u_{i,t}(x):=-\frac{\eta}{n}K_0(x,x_i)r_i(t)$,
which gives the first-order contribution of $x_i$ at iteration $t$ to the representation change of the unseen input $x$.

We now accumulate these contributions over the full training trajectory. Define 
\begin{align}\label{eq:u_T}
u_T(x)
:=
\sum_{t=0}^{T-1}\sum_{i=1}^n u_{i,t}(x)
=
\sum_{i=1}^n K_0(x,x_i)\beta_i(T) \quad \text{with} \quad \beta_i(T):=
-\frac{\eta}{n}\sum_{t=0}^{T-1}r_i(t).
\end{align}
Thus, $u_T(x)$ is the leading-order displacement of the unseen representation induced by training. 
This suggests the first-order description $\phi_{\W(T)}(x)
\approx \phi_{\W(0)}(x)+u_T(x)$. 
The following theorem makes this approximation precise and quantifies the approximation error.
Our derivation builds on standard finite-width NTK-style linearization arguments, adapted to the vector-valued DOCC setting. The formal conditions and the explicit expression of $E_T$ are given in Theorem~\ref{thm:apn-trajectory} in Appendix~\ref{app:how}. 
\begin{theorem}[How training affects unseen inputs]
\label{thm:trajectory}
For any $x\in\X$, under suitable conditions on the initialization, step size, and regularization parameter,
\[
\phi_{\W(T)}(x)
= \phi_{\W(0)}(x)+u_T(x)+\rho_T(x) 
\quad \text{with} \quad 
\|\rho_T(x)\|_2\le E_T,
\]
where $E_T$ is an explicit finite-width error bound. 
\end{theorem}
The remainder $\rho_T(x)$ collects the effects omitted by the first-order description. Correspondingly, $E_T$ consists of three components: the local linearization error, the error from replacing the time-varying gradient coupling by $K_0(x,x_i)$, and the direct contribution of weight decay, which is not included in $u_T(x)$. 
For the deep ReLU network under Gaussian initialization studied in Sec.~\ref{sec:initialization}, we have
$E_T\lesssim \operatorname{Poly}(s,L,\eta T)\bigl(m^{-1/6} {\sqrt{\log m}}+\lambda m\bigr)$.
For fixed $m$, $\eta$, and $\lambda$, the bound generally increases with $T$, suggesting that the first-order approximation becomes less accurate later in training, as also observed in Fig.~\ref{fig:trajectory-exp}. 
The term $\lambda m$ further motivates choosing $\lambda$ sufficiently small in our experiments.
The precise bound is given in Proposition~\ref{prop:gaussian-error} in the appendix.

Theorem~\ref{thm:trajectory} shows that, up to the controlled remainder, the representation of an unseen input after training is governed by two components:
\begin{itemize}[leftmargin=2em]
    \item Initial representation:
    $\phi_{\W(0)}(x)$ determines where the unseen input $x$ starts before training.

    \item {Training-induced displacement:}
    $u_T(x)$ aggregates the cumulative effects of the normal training samples, with $K_0(x,x_i)$ controlling how strongly each sample influences $x$.
\end{itemize}
%\[\underbrace{x_i}_{\text{normal sample}}\;\xrightarrow[\;\text{cumulative residual}\,\beta_i(T)\;]{\;\text{coupling}\, K_0(x,x_i)\;}\underbrace{K_0(x,x_i)\beta_i(T)}_{\text{effect on unseen }x}\;\xrightarrow{\;\sum_{i=1}^n\;}\underbrace{u_T(x)}_{\text{total training effect}}.\] Consequently, weak coupling to the normal training samples limits the effect of training on $x$, whereas stronger coupling allows a larger representation change. \end{itemize}

\subsection{How Training Shapes the Representations of Normal Training Samples}
\label{sec:convergence}

In Sec.~\ref{sec:how}, we studied how normal-data training affects unseen inputs. Now, we turn to the normal training samples themselves and study how their representations evolve during optimization. Indeed, we show that training progressively drives the normal training representations toward $\cvec$. 

Let the gradient kernel matrix on the normal training samples be $\mathbf K_0:=[K_0(x_i,x_j)]_{i,j=1}^n\in\R^{ns\times ns},$ 
and let $\lambda_{\min}(\mathbf K_0)$ denote its smallest eigenvalue.
If $\mathbf K_0$ is non-degenerate, in the sense that
$\lambda_{\min}(\mathbf K_0)\ge\lambda_0>0$, then the linearized dynamics are contractive in every residual direction. The following result formalizes this behavior. 
\begin{theorem}[Contraction of the Normal Training Representations]
\label{thm:optimization}
Assume that $\lambda_{\min}(\mathbf K_0)\ge\lambda_0>0$. Under suitable conditions on the initialization, step size, and regularization parameter,
\[
\frac{1}{2n}\sum_{i=1}^n
\|\phi_{\W(t)}(x_i)-\cvec\|_2^2
\lesssim
\Big(1-\frac{\eta\lambda_0}{4n}\Big)^{2t}
\frac{1}{2n}\sum_{i=1}^n
\|\phi_{\W(0)}(x_i)-\cvec\|_2^2
+
\mathrm{Bias}_{\lambda},
\]
where $\mathrm{Bias}_{\lambda}$ is a $t$-independent additive term induced by weight decay and can be made small by choosing $\lambda$ sufficiently small. The formal conditions and explicit expression of $\mathrm{Bias}_{\lambda}$ are given in Appendix~\ref{app:convergence}. 
\end{theorem}

Theorem~\ref{thm:optimization} shows that, under a non-degenerate $\mathbf K_0$, the average squared distance of the normal training representations to the center decreases geometrically, up to the additive effect of weight decay.

\subsection{Why Anomalous Inputs Remain Detectable}
\label{sec:why}

At test time, DOCC must distinguish between unseen normal and anomalous inputs, although neither participates in training. We now use the trajectory description in Sec.~\ref{sec:how} to understand when an anomalous input can remain sufficiently separated from the center after training.

Since DOCC detects an input by thresholding its anomaly score
$s_T(x)=\|\phi_{\W(T)}(x)-\cvec\|_2^2$, an anomalous input remains detectable whenever
$\|\phi_{\W(T)}(x)-\cvec\|_2>\sqrt{\tau}$,
where $\tau>0$ is the decision threshold.
By Theorem~\ref{thm:trajectory}, we have
\[
\|\phi_{\W(T)}(x)-\cvec\|_2
\ge \|\phi_{\W(0)}(x)-\cvec\|_2
-\|u_T(x)\|_2 -E_T.
\]
The effect of the training-induced displacement depends on both its magnitude and direction. The bound above gives a direction-independent sufficient condition in terms of $\|u_T(x)\|_2$.
This yields the following sufficient condition for an anomalous input to remain detectable after training.
 \begin{theorem}[Why anomalous inputs remain detectable]
\label{thm:detection}
Under the conditions of Theorem~\ref{thm:trajectory}, if
\[
\|\phi_{\W(0)}(x)-\cvec\|_2-\|u_T(x)\|_2-E_T>\sqrt{\tau},
\]
then $s_T(x)>\tau$, 
and hence $x$ is detected as anomalous.
\end{theorem}
Theorem~\ref{thm:detection} shows that an anomalous input remains detectable when its initial separation from the center is large enough to dominate the training-induced displacement and the trajectory error. 
The formal assumptions and proof are given in  Appendix~\ref{app:why}. 

%To obtain a scalar and more interpretable measure of the gradient coupling, we exploit the structure of  the matrix-valued coupling $K_0(x,x')$ to a scalar quantity. Define $H_0(x):=\frac{\partial h_{\W=\W(0)}^L(x)}{\partial\W}$ and $k_0(x,x'):=\langle H_0(x),H_0(x')\rangle_{\mathrm F}$. For the fixed random output matrix $A$, the matrix-valued coupling satisfies $K_0(x,x')\approx k_0(x,x')I_s$. Recalling that $u_T(x)=\sum_{i=1}^n K_0(x,x_i)\beta_i(T)$, we therefore have $u_T(x)\approx\sum_{i=1}^n k_0(x,x_i)\beta_i(T)$. Thus, $k_0(x,x_i)$ provides a scalar measure of how strongly the update generated by the normal training sample $x_i$ is transferred to the unseen input $x$. 

\begin{figure}[t]
    \centering
    \includegraphics[width=0.98\linewidth]{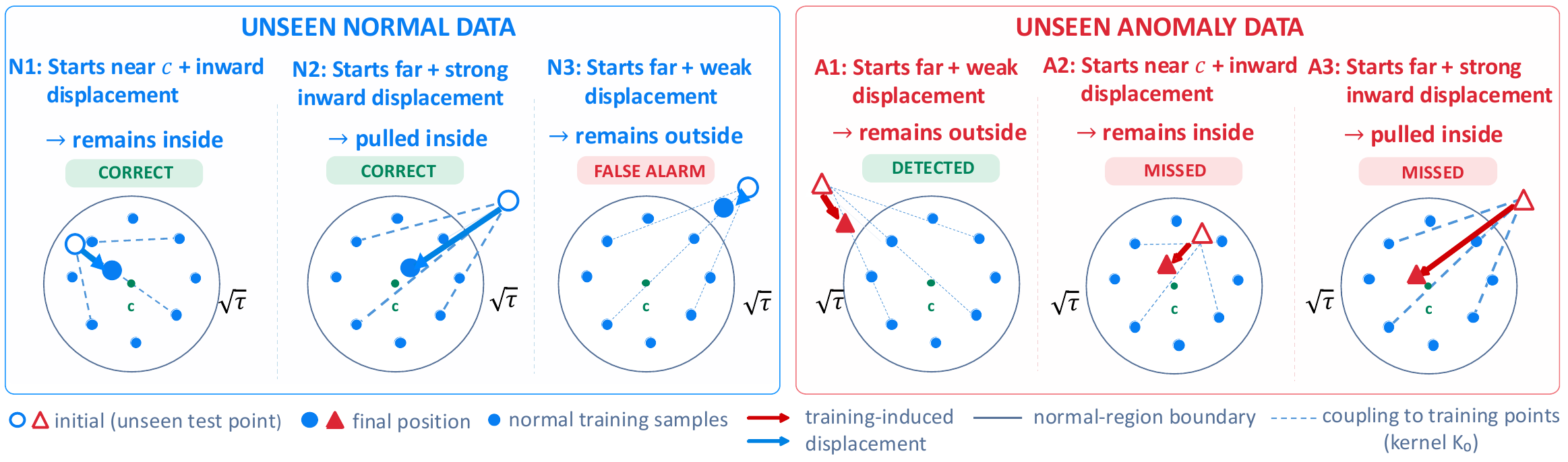}
    \vspace{-2mm}
 \caption{
Six representative cases for unseen inputs under DOCC. For unseen normals, acceptance occurs when the input starts close to the center (N1) or is moved sufficiently toward it during training (N2), whereas insufficient movement can lead to a false alarm (N3). For anomalies, detection succeeds when the input remains sufficiently separated from the center (A1), while starting too close (A2) or being moved too far toward the center (A3) can lead to a missed anomaly.
\vspace{-2mm}
} 
    \label{fig:detvs.fail}
\end{figure}

{ 
The condition in Theorem~\ref{thm:detection} discards the direction of $u_T(x)$. Retaining it yields the following sharper, direction-aware condition, which follows directly from Theorem~\ref{thm:trajectory}. Theorem~\ref{thm:detection} is recovered from Corollary~\ref{cor:detection-direction} by the triangle inequality, since the condition of Theorem~\ref{thm:detection} implies the condition below. An empirical comparison of the two conditions is given in Appendix~\ref{app:ext-init} (Table~\ref{tab:coverage}).
\begin{corollary}
\label{cor:detection-direction}
Under the conditions of Theorem~\ref{thm:trajectory}, if $\|\phi_{\W(0)}(x)+u_T(x)-\cvec\|_2-E_T>\sqrt{\tau}$, then $s_T(x)>\tau$, and hence $x$ is detected as anomalous.
\end{corollary}
}
 
\subsubsection{Representative Cases for Unseen Normal and Anomalous Inputs}
The preceding analysis identifies two key factors governing the final position of an unseen input: its initial separation from the center and its training-induced displacement $u_T(x)$.  Figure~\ref{fig:detvs.fail} illustrates six representative cases based on these two factors.
 
\paragraph{Unseen normal inputs.}
For an unseen normal input, successful acceptance occurs when its final representation lies sufficiently close to the center. This can happen either because it starts close to the center or because normal-data training induces a sufficiently large center-directed displacement.
\begin{itemize}[leftmargin=2em]
\vspace{-1mm}
    \item \textbf{Case N1 (correctly accepted normal).}
    The unseen normal input starts close to the center and remains inside the normal region after training.
    
    \item \textbf{Case N2 (correctly accepted normal).}
    The unseen normal input starts farther from the center, but receives a center-directed displacement with sufficiently large magnitude, i.e., large $\|u_T(x)\|_2$, and is brought into the normal region.
    
    \item \textbf{Case N3 (false alarm).}
    The unseen normal input starts farther from the center, but the training-induced displacement is too small, i.e., $\|u_T(x)\|_2$ is small, to bring it into the normal region.
\end{itemize}

\paragraph{Unseen anomalous inputs.}
For an unseen anomalous input, successful detection occurs when its final representation remains sufficiently separated from the center. Detection can fail either because the anomaly starts too close to the center or because normal-data training induces a sufficiently large center-directed displacement.
\begin{itemize}[leftmargin=2em]
\vspace{-1mm}
    \item \textbf{Case A1 (correctly detected anomaly).}
    The anomalous input starts sufficiently far from the center and receives only a small training-induced displacement, i.e., $\|u_T(x)\|_2$ is small, so it remains outside the normal region after training.
    
    \item \textbf{Case A2 (missed anomaly).}
    The anomalous input starts too close to the center, leaving insufficient separation for detection even when the training-induced displacement is small.
    
    \item \textbf{Case A3 (missed anomaly).}
    The anomalous input starts sufficiently far from the center, but receives a center-directed displacement with sufficiently large magnitude, i.e., large $\|u_T(x)\|_2$, and is moved into the normal region.
\end{itemize}
These cases also highlight the role of initialization in two ways: it determines the initial separation of an unseen input from the center and shapes its coupling with the normal training samples through $k_0$.
 %In the next subsection, we study the latter effect under Gaussian initialization and characterize $k_0$ explicitly.

\subsection{How Initialization Shapes the Effect of Training}
\label{sec:initialization}

Sec.~\ref{sec:why} shows that the behavior of an unseen input $x$ depends on the training-induced displacement $u_T(x)$, which is governed by the gradient couplings $K_0(x,x_i)$. To obtain a scalar description of these couplings, we introduce $k_0(x,x'):=\langle H_0(x),H_0(x')\rangle_{\mathrm F}$ with  $H_0(x)=\frac{\partial h_{\W(0)}^L(x)}{\partial\W}$. For the fixed random output matrix $A$, we have $K_0(x,x')\approx k_0(x,x')I_s$ (see Appendix~\ref{app:why} for more details). Thus, $k_0(x,x_i)$ provides a scalar measure of how strongly the update generated by $x_i$ is transferred to $x$. 
Since $k_0$ is defined at initialization, the initialization determines the coupling geometry through which normal-data updates are transferred to unseen inputs. This raises a natural question:
\textit{How does initialization shape the coupling $k_0(x,x_i)$ governing this transfer?}

We consider Gaussian initialization. Writing $w_r^\ell(0)^\top$ for the $r$th row of $W^\ell(0)$, we initialize $w_r^1(0)\sim\mathcal N(0,I_d)$ and 
$w_r^\ell(0)\sim\mathcal N(0,I_m)$ for   $\ell=2,\ldots,L$, 
independently across neurons and layers.
Under this initialization, $k_0(x,x')$ admits a simple characterization in terms of the input similarity $\langle x,x'\rangle$.

\begin{theorem}[Coupling under Gaussian initialization]
\label{thm:gaussian-coupling}
Let $\kappa_L:[-1,1]\to\R$ denote the deterministic depth-$L$ ReLU kernel, which depends only on the depth $L$ and is nondecreasing on $[0,1]$. Assume $\X \subseteq \mathbb S^{d-1}$. Under Gaussian initialization, for sufficiently large width $m$, with high probability,
\[
\sup_{x,x'\in\X}
\left| k_0(x,x')-\kappa_L(\langle x,x'\rangle) \right|
 \lesssim
L^{3/2}m^{-1/6}
+
L (dL \log(m))^{1/2}  m^{-1/2}
+
L^4m^{-1/3}. 
\] 
The explicit form of $\kappa_L$, together with the width and probability conditions, is given in Appendix~\ref{app:ini}.
\end{theorem} 

Theorem~\ref{thm:gaussian-coupling} shows that, under Gaussian initialization, $k_0(x,x')$ concentrates around the deterministic kernel $\kappa_L(\langle x,x'\rangle)$, which depends only on the network depth $L$ and not on the normal-data distribution or the particular realization of the initialization.
Since $\kappa_L$ is nondecreasing on $[0,1]$, we have
$u_T(x)\approx \sum_{i=1}^n \kappa_L(\langle x,x_i\rangle)\beta_i(T)$,
showing that, under Gaussian initialization, raw input similarity governs the transfer strength of normal training updates to unseen inputs.

%\paragraph{Pretraining.} Pretraining changes the initialization $\W(0)$ and therefore changes both the initial representation $\phi_{\W(0)}(x)$ and the coupling geometry $k_0(x,x')$. Thus, unlike Gaussian initialization, which induces a coupling geometry determined by the architecture and raw inputs, pretraining can induce a data-dependent coupling geometry before one-class training. 

\section{Beyond DOCC Training: The Effect of Anomaly Supervision}
\label{sec:anomaly}

This section extends the training-dynamics view of Sec.~\ref{sec:mechanism} to Deep Semi-Supervised AD (Deep SAD)~\citep{ruff2020deep}, which adds a few labeled anomalies to the DOCC objective. Anomaly supervision is known to improve detection~\citep{ruff2020deep,liznerski2022exposing}. We show that labeled anomalies generate repulsive updates, transferred to unseen inputs through the same gradient coupling, whose displacement can help correct missed anomalies. 

\paragraph{Deep SAD objective.}
In addition to the $n$ unlabeled normal samples $\{x_i\}_{i=1}^n$, suppose that $\tilde n$ labeled samples $\{(\widetilde{x}_j,\widetilde{y}_j)\}_{j=1}^{\tilde n}$ are available, where $\widetilde{y}_j\in\{-1,+1\}$, with $\widetilde{y}_j=+1$ denoting a normal sample and $\widetilde{y}_j=-1$ an anomalous sample. Deep SAD considers
\[
\min_{\W}\;
\frac{1}{2(n+\tilde n)}
\Big[
\sum_{i=1}^n
\|\phi_{\W}(x_i)-\cvec\|_2^2
+
\nu
\sum_{j=1}^{\tilde n}
\left(
\|\phi_{\W}(\widetilde{x}_j)-\cvec\|_2^2
\right)^{\widetilde y_j}
\Big]
+
\frac{\lambda}{2}
\sum_{\ell=1}^L
\|W^\ell\|_{\mathrm F}^2,
\]
where $\nu>0$ controls the weight of the labeled term. A labeled normal sample contributes the usual center-seeking loss, whereas a labeled anomaly contributes $\|\phi_{\W}(\widetilde x_j)-\cvec\|_2^{-2}$ and therefore induces a repulsive update away from $\cvec$.

We now characterize the additional representation displacement induced by anomaly supervision. For a labeled sample $\widetilde x_j$, define $\widetilde r_j(t):=\phi_{\W(t)}(\widetilde x_j)-\cvec$. Following the same first-order decomposition as in Sec.~\ref{sec:how}, after $T$ iterations,
\begin{equation}\label{eq:approx}
\phi_{\W(T)}(x)
\approx
\phi_{\W(0)}(x)
+ u_T^{\rm nor}(x)
+ u_T^{\rm ano}(x).
\end{equation}
Here, $u_T^{\rm nor}(x)$ collects the contributions from the unlabeled and labeled normal samples, while the labeled anomalies induce
$u_T^{\rm ano}(x) = \sum_{j:\widetilde y_j=-1}
K_0(x,\widetilde x_j)\widetilde\beta_j^{\rm ano}(T)$, with
$\widetilde\beta_j^{\rm ano}(T) = \frac{\eta\nu}{n+\tilde n} \sum_{t=0}^{T-1} \widetilde r_j(t)  \|\widetilde r_j(t)\|_2^{-4}$.

Thus, labeled normal samples generate center-seeking updates, whereas labeled anomalies generate updates that push their representations away from $\cvec$. Indeed, the negative-gradient direction of the anomaly loss satisfies $-\nabla_{\phi_{\W(t)}(\widetilde x_j)}
 \|\phi_{\W(t)}(\widetilde x_j)-\cvec\|_2^{-2} 
= \frac{2\widetilde r_j(t)}{\|\widetilde r_j(t)\|_2^4}$,
which points away from the center. For an unseen input $x$, the repulsive update generated by the labeled anomaly $\widetilde x_j$ is transferred through the same gradient-coupling mechanism as before. Under the scalarization $K_0(x,x')\approx k_0(x,x')I_s$, the strength of the contribution from a labeled anomaly $\widetilde x_j$ is governed by $|k_0(x,\widetilde x_j)|$. 
 
 \begin{figure}[t]
    \centering
    \includegraphics[width=0.92\linewidth]{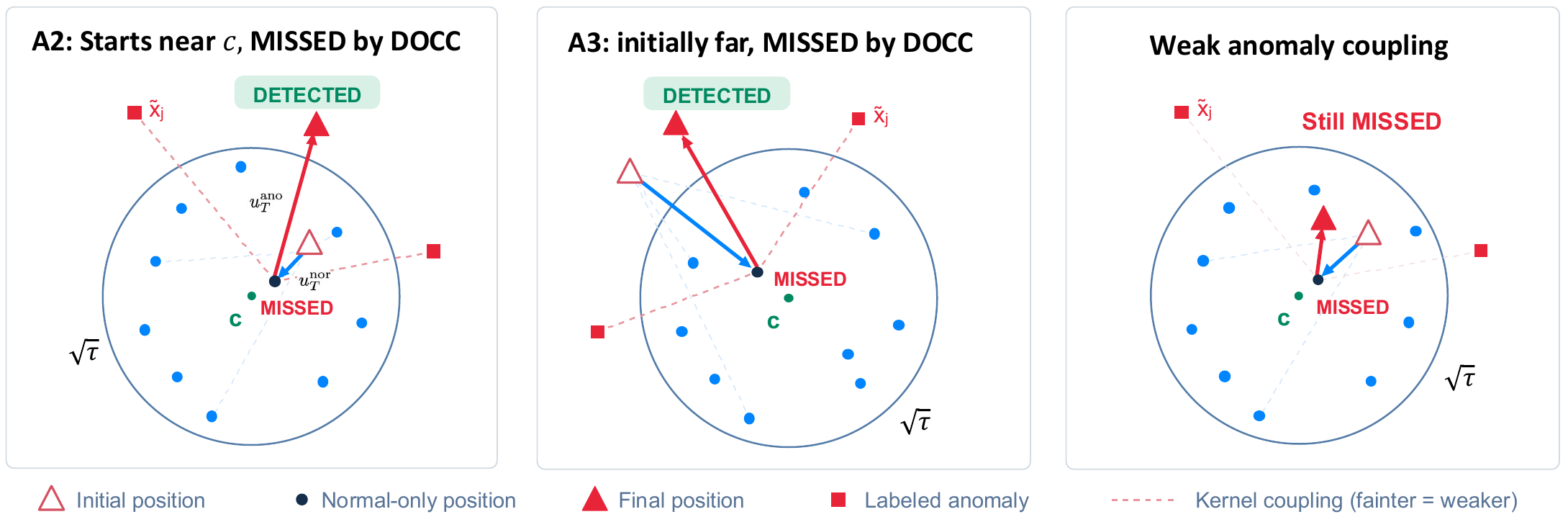}
    \vspace{-2mm}
 \caption{
Illustration of how anomaly supervision can correct the A2 and A3 failure modes in Deep SAD. Normal-data training induces an inward displacement that can move an anomaly into the normal region, while anomaly supervision adds an outward displacement $u_T^{\rm ano}$ that can push it back outside. If the coupling to labeled anomalies is too weak, this outward correction may be insufficient.
}
    \label{fig:deepSAD}
\end{figure}

\subsection{Repulsive Displacement Corrects Missed Anomalies} 
We derive a condition under which the additional displacement induced by anomaly supervision moves an anomaly outside the normal region when the normal contribution alone leaves it inside.
Define
$q_T^{\rm nor}(x):=\phi_{\mathbf W(0)}(x)-\mathbf c+u_T^{\rm nor}(x)$,
which is the first-order residual induced by the normal-sample contribution along the same Deep SAD trajectory, before adding the anomaly-induced contribution.
\begin{lemma}[Correction by anomaly supervision]\label{lem:corrct}
Under the first-order approximation in \Eqref{eq:approx}, suppose that an anomalous input $x$ is missed before adding the anomaly-induced displacement, i.e., $\|q_T^{\rm nor}(x)\|_2^2\le \tau$.
If
\begin{equation}\label{eq:condition}
2\langle q_T^{\rm nor}(x),u_T^{\rm ano}(x)\rangle+\|u_T^{\rm ano}(x)\|_2^2
> \tau-\|q_T^{\rm nor}(x)\|_2^2,
\end{equation}
then the first-order representation lies outside the normal region, i.e.,  $\|q_T^{\rm nor}(x)+u_T^{\rm ano}(x)\|_2^2>\tau$. 
\end{lemma}
Lemma~\ref{lem:corrct} gives a sufficient condition under the first-order approximation. %Accounting for the trajectory remainder as in Theorem~\ref{thm:trajectory}, if $\|\rho_T(x)\|_2\le \widetilde E_T$, then actual detection is guaranteed whenever$\|q_T^{\rm nor}(x)+u_T^{\rm ano}(x)\|_2-\widetilde E_T>\sqrt{\tau}$. 
Condition~\ref{eq:condition} admits a simple geometric interpretation. The anomaly-induced displacement changes the squared distance of $x$ from the center by
$2\langle q_T^{\rm nor}(x),u_T^{\rm ano}(x)\rangle+\|u_T^{\rm ano}(x)\|_2^2$,
while $\tau-\|q_T^{\rm nor}(x)\|_2^2$ is the remaining squared-distance gap to the detection boundary. Hence, condition~\ref{eq:condition} states that anomaly supervision corrects the missed anomaly whenever this increase exceeds the remaining gap. This explains how Deep SAD can correct the two missed-anomaly failure modes identified in Figure~\ref{fig:detvs.fail}:
\begin{itemize}[leftmargin=2em]
\vspace{-1mm}
   \item \textbf{Case A2: starts near $\mathbf c$ and remains inside.}
The anomaly starts too close to the center and remains inside under the normal-sample contribution. A sufficiently large outward anomaly-induced displacement can then move it outside the normal region and restore detection.
   \item \textbf{Case A3: starts far but is moved inside.}
The anomaly starts sufficiently far from the center but is moved inside by the normal-sample contribution. An outward anomaly-induced displacement can counteract this movement and restore detection. 
\end{itemize}
Figure~\ref{fig:deepSAD} illustrates these mechanisms and shows that weak coupling to labeled anomalies can leave a missed anomaly uncorrected. Our analysis thus explains how anomaly supervision can correct the A2 and A3 failure modes, while a complete analysis of Deep SAD is left for future work.

\begin{figure}[t]
    \centering
    \begin{subfigure}[b]{0.45\textwidth}
        \centering
        \includegraphics[width=\textwidth]{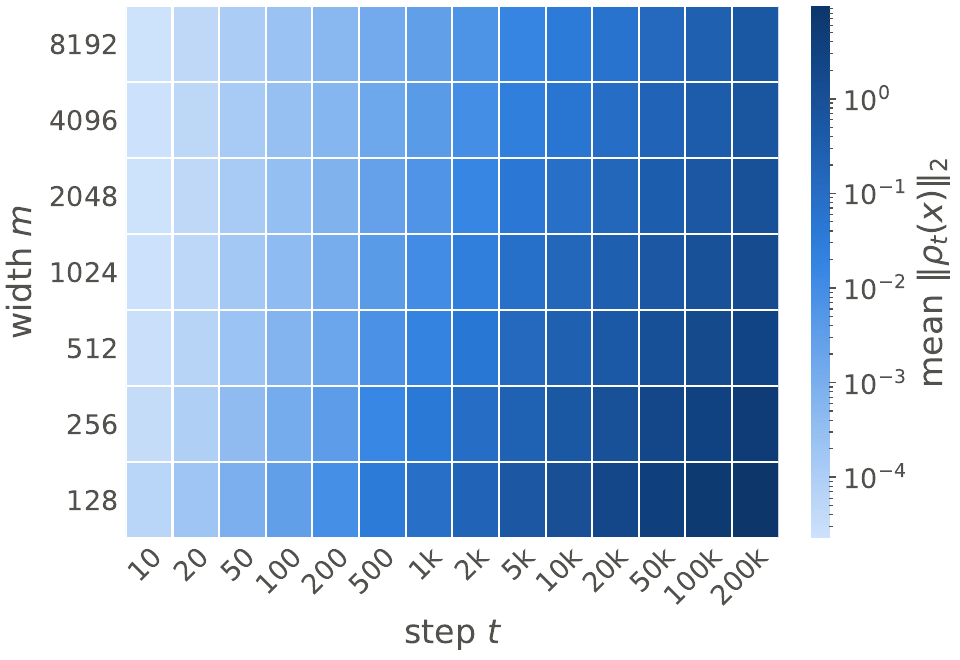}
    \end{subfigure}
    \hfill
    \begin{subfigure}[b]{0.45\textwidth}
        \centering
        \includegraphics[width=\textwidth]{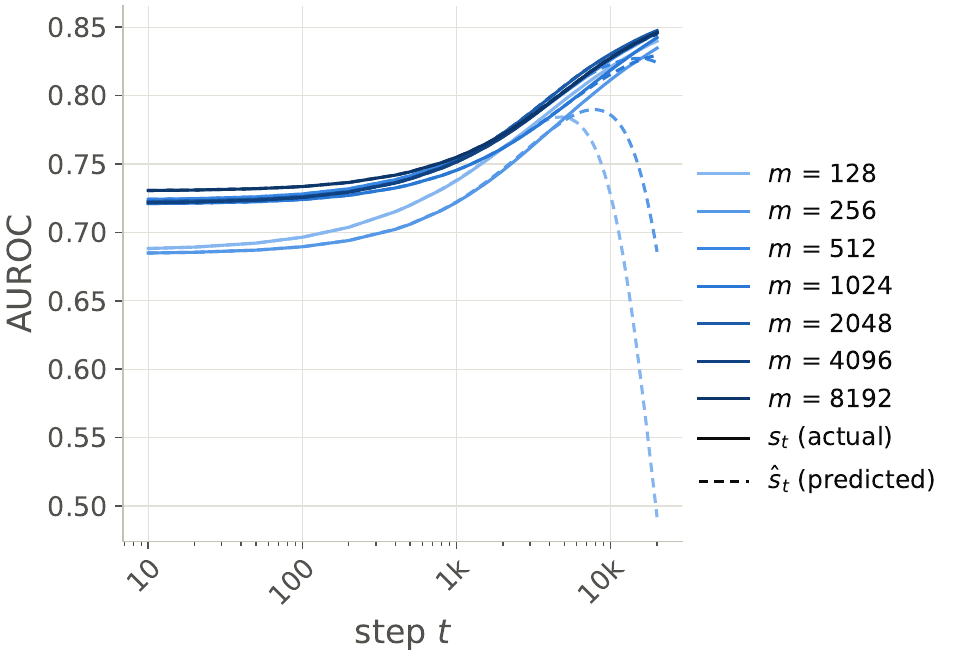}
    \end{subfigure}
    \vspace{-3mm}
    \caption{
First-order trajectory approximation ($\lambda=10^{-4}$, $T=200$k, three seeds).
\textsc{Left}: mean error $\|\rho_t(x)\|_2$ over held-out normals, averaged over the ten anomaly-detection setups.
\textsc{Right}: AUROC of the anomaly score $s_t$ and of its first-order approximation $\widehat{s}_t$ for digit~3, $t\le 20$k.
The error grows with $t$ and shrinks with $m$, more slowly late in training because the weight-decay part of $\rho_t$ does not shrink with $m$. The predicted AUROC matches the actual one early and deviates later, earlier for narrower networks.
}
    \label{fig:trajectory-exp}
\end{figure}

\section{Experiments}\label{sec:experiments}
We empirically examine the representation dynamics, detection behavior, and coupling structure predicted by our analysis.

\paragraph{Experimental Setup.} Following \citet{ruff2018deep}, we construct ten anomaly-detection setups from MNIST~\citep{mnist}, taking each class in turn as normal and the remaining classes as anomalies. Unless stated otherwise, figures show the setup with digit~3 as the normal class. We use $1000$ training normals,  up to $1000$ held-out normals, and $1000$ anomalies, with all inputs normalized to unit Euclidean norm. We use the bias-free ReLU network in Sec.~\ref{sec:setup} with $L=3$, $s=16$, and $m\in\{128,256,\ldots,8192\}$, unless stated otherwise. The network is Gaussian initialized. Each configuration is run with three random seeds. For anomaly supervision, we train Deep SAD (Sec.~\ref{sec:anomaly}) with $\tilde n=50$ labeled anomalies from the training split of the other digits and $\nu=100$, from the same initialization and center as DOCC. Further experimental details, together with results on all ten tasks and on Fashion-MNIST, are provided in Appendix~\ref{app:experiment}.
We compare the actual anomaly score $s_t(x)=\|\phi_{\W(t)}(x)-\cvec\|_2^2$  with its first-order approximation $\widehat s_t(x)=\|\phi_{\W(0)}(x)+u_t(x)-\cvec\|_2^2.$
Here, $u_t(x)$ is computed using the realized training residuals, while the coupling is fixed at its initialization value $K_0$.
We report AUROC.

\begin{figure}[t]
    \centering
    \vspace{-1mm} 
    \includegraphics[width=0.98\linewidth,
    height=3.6cm]{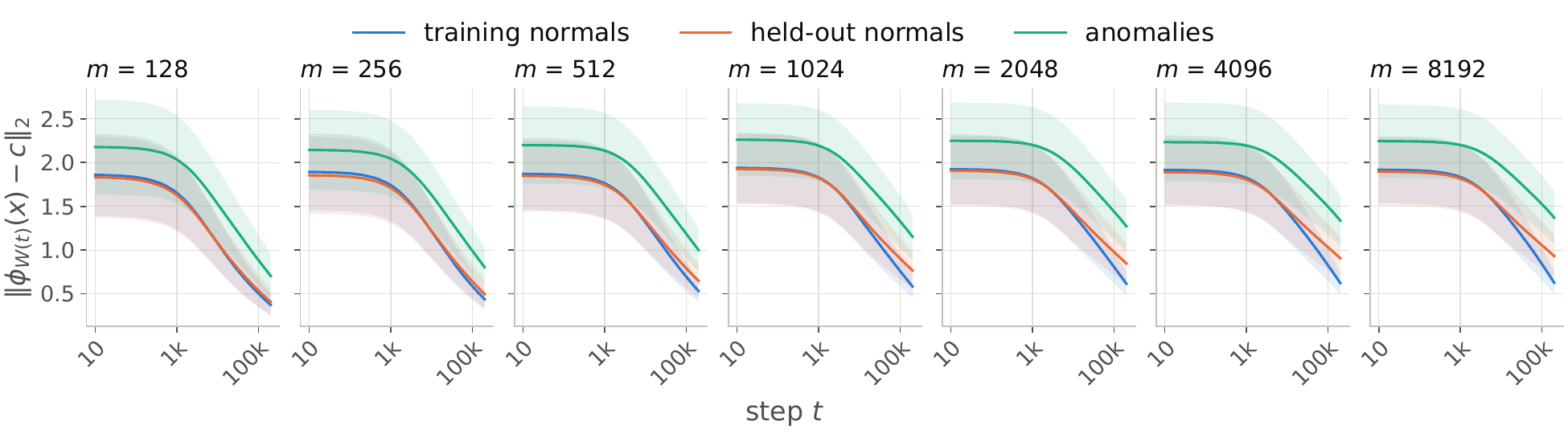}
    \vspace{-3mm}
   \caption{
Distance to the center $\mathbf c$ during training across widths $m$ (digit~3, $\lambda=10^{-4}$, per-group means over three seeds, $\pm1$ std band). As predicted in Sec.~\ref{sec:mechanism}, training normals contract toward $\mathbf c$, and unseen inputs move only through their coupling to them. Held-out normals follow at small $m$ but lag at large $m$ ($0.93$ vs.\ $0.63$ for training normals at $T$, $m=8192$), and anomalies move toward $\mathbf c$ but remain separated.
}
\label{fig:center-distance}
\vspace{-3mm}
\end{figure}

\subsection{Empirical Results}

We organize the results around four aspects of our analysis: trajectory approximation, normal-representation contraction, anomaly detection, and initialization-induced coupling.

\paragraph{Accuracy of the trajectory approximation.}
Under Gaussian initialization, Theorem~\ref{thm:trajectory} gives
$\|\rho_T(x)\|_2\le E_T\lesssim \operatorname{Poly}(s,L,\eta T)\bigl(m^{-1/6} {\sqrt{\log m}}+\lambda m\bigr)$.
The underlying width conditions are conservative and are not expected to be tight at the experimental widths. Figure~\ref{fig:trajectory-exp} qualitatively supports the predicted finite-width behavior: the first-order trajectory closely tracks detection performance at early stages, while the anomaly-score approximation becomes less accurate as the remainder grows. 

\paragraph{Convergence of normal training representations.}
Figure~\ref{fig:center-distance} supports Theorem~\ref{thm:optimization}, which predicts contraction of the normal training representations toward $\cvec$. The behavior of the held-out samples further illustrates how normal-data training affects unseen inputs differently. 

\begin{figure}[t]
    \centering
    \vspace{-3mm} 
    \includegraphics[width=0.92\linewidth]{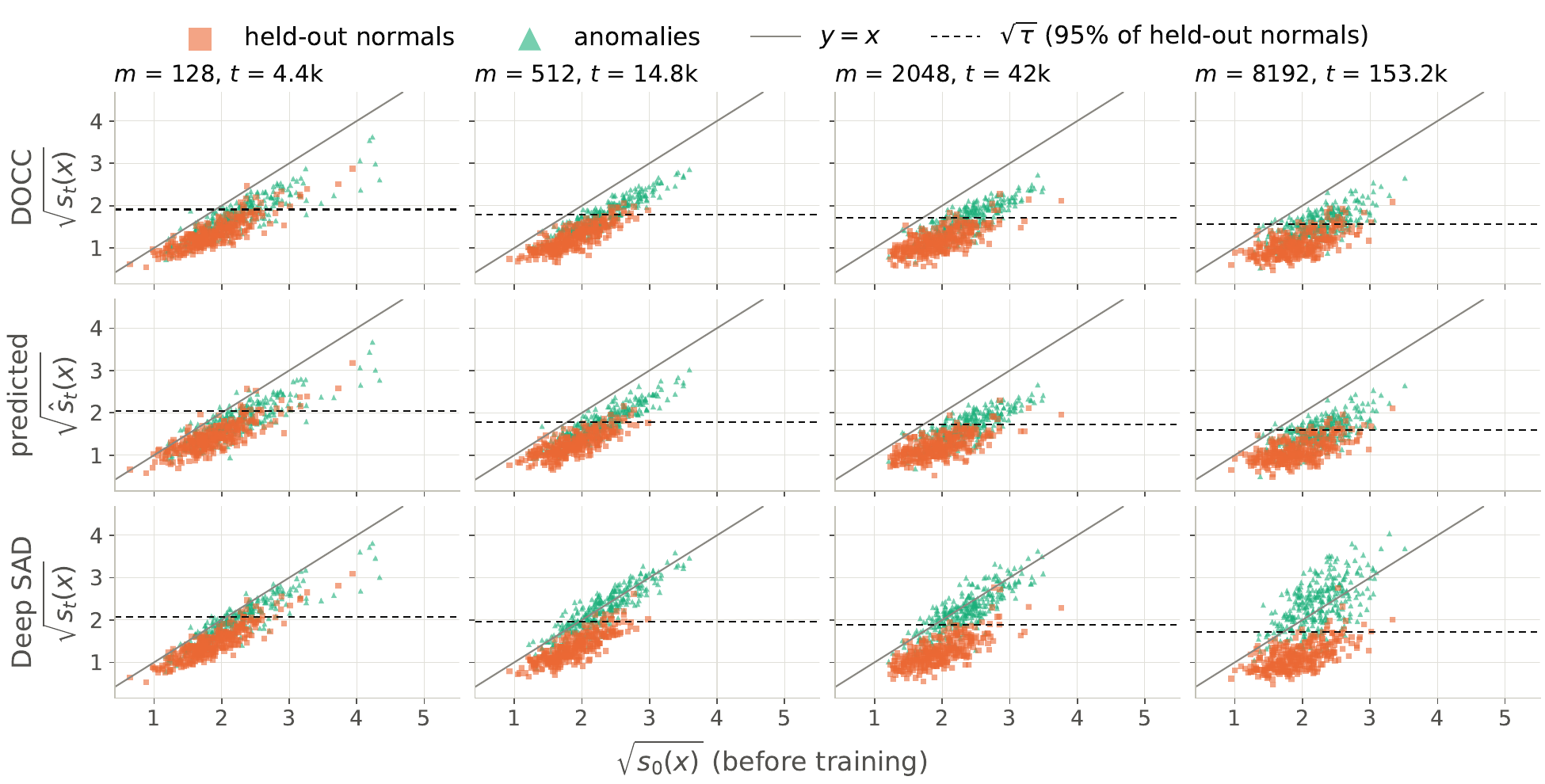}
    \vspace{-3mm} 
\caption{
Distance to the center at initialization versus at step $t$ (MNIST, digit~3), where $t$ is the last step at which the first-order AUROC is within $0.01$ of the actual AUROC. \textsc{Top}: DOCC trajectories. \textsc{Middle}: their first-order predictions. \textsc{Bottom}: Deep SAD trajectories. Under DOCC, anomalies are missed when they start close to the center (A2) or are moved inside the detection boundary (A3). As Lemma~\ref{lem:corrct} predicts, Deep SAD moves many of them back outside, more so at larger $t$ (wider networks), where the accumulated repulsive displacement is larger.
}  %Initial versus later separation from the center across widths (MNIST, digit~3, $\lambda = 0$, seed~0), at the last step $t$ before the first-order AUROC deviates from the actual one by more than 0.01. Top: the actual trajectory under DOCC; middle: its first-order prediction; bottom: Deep SAD ($\tilde n = 50$ labeled anomalies, $\nu = 100$) trained from the same initialization. Each row uses its own detection threshold $\sqrt{\tau}$ (95th percentile of its held-out normals). Detection depends jointly on initial separation and training-induced movement; anomaly supervision moves many anomalies back above $\sqrt{\tau}$, detecting 14\%, 44\%, 58\%, and 76\% of those missed by DOCC at $m = 128$, 512, 2048, and 8192 (over three seeds).} 
\label{fig:distance_before}
\end{figure}

\paragraph{Initial separation, training-induced movement, and anomaly supervision.}
Figure~\ref{fig:distance_before} supports the two factors highlighted in Theorem~\ref{thm:detection}: initial separation and training-induced movement jointly determine whether an anomaly remains detectable. The first-order prediction captures the observed DOCC dynamics, while Deep SAD corrects many missed anomalies through the additional outward displacement analyzed in Sec.~\ref{sec:anomaly}. 

\begin{figure}[t]
    \centering
    \vspace{-1mm}
    \includegraphics[width=0.90\linewidth]{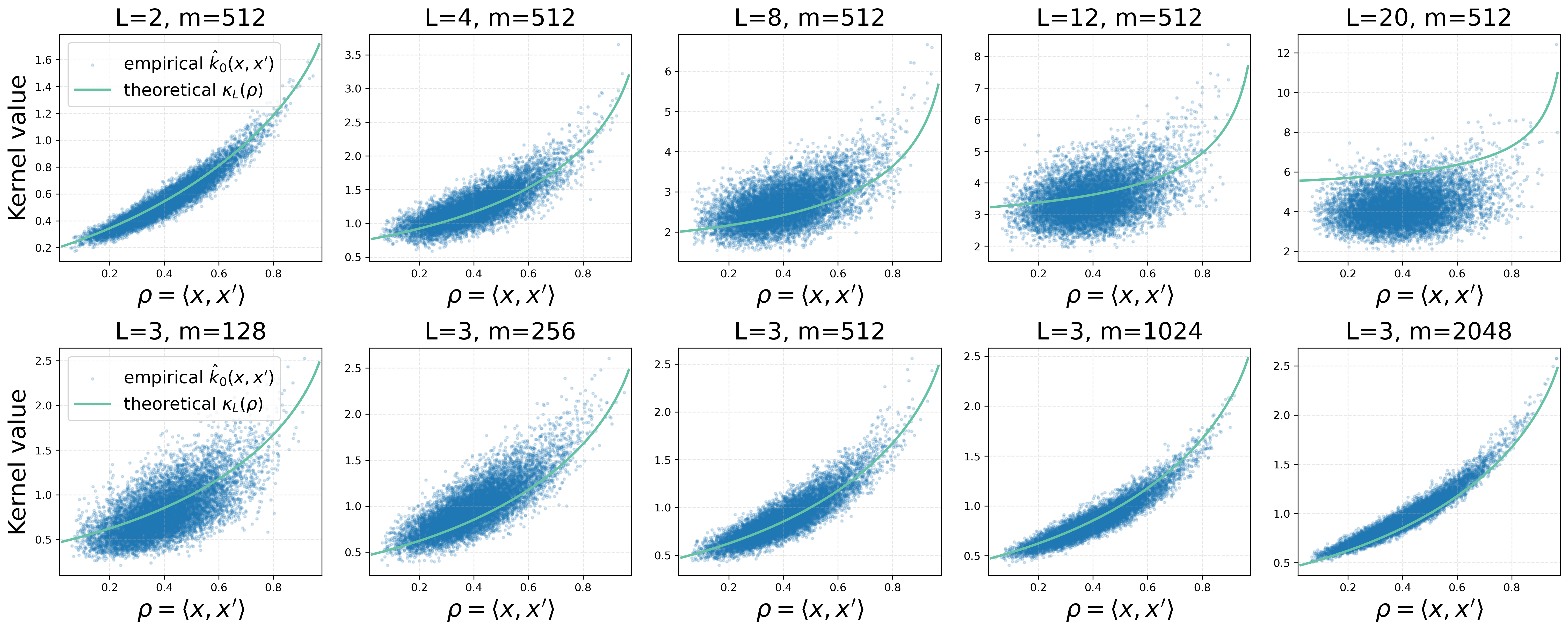}
    \vspace{-2mm}
   \caption{
Empirical coupling $\hat k_0(x,x')$ against $\rho=\langle x,x'\rangle$ under Gaussian initialization versus the deterministic kernel $\kappa_L(\rho)$ of Theorem~\ref{thm:gaussian-coupling}. As predicted, the coupling concentrates around $\kappa_L$ as width $m$ grows, and deviates more with depth $L$.
} \vspace{-2mm}
    \label{fig:kernel}
\end{figure}

\paragraph{Coupling under Gaussian initialization.}
Figure~\ref{fig:kernel} supports Theorem~\ref{thm:gaussian-coupling}, showing that the finite-width coupling converges toward the deterministic deep ReLU kernel and that the approximation becomes less accurate for deeper networks. 

%We provide a finite-time training-dynamics view of DOCC, showing how normal-data updates affect unseen representations and hence the anomaly score. This viewpoint explains representative success and failure cases and extends to Deep SAD. Two observations concern hyperparameters: the weight-decay error grows with $\lambda m$, so $\lambda$ should shrink with the width (Figure~\ref{fig:trajectory-exp}), and Deep SAD recovers $14\%$ of the anomalies missed by DOCC at $m=128$ and $76\%$ at $m=8192$ (Appendix~\ref{app:experiment}).

%Our analysis explains how unseen representations respond to training through gradient coupling; the direction of the displacement is not studied. Future work should determine when training moves unseen normal and anomalous inputs differently. Anomaly supervision addresses missed-detection cases such as A2 and A3; false-alarm cases such as N3 remain open.

% ============================================================
\section{{Discussion}}
\label{sec:discussion}
% ============================================================
{ 
Our analysis suggests a principle for the design of one-class detectors, which we call \emph{selective contraction}: training should pull normal-like inputs toward the center while preventing anomaly-like inputs from being unnecessarily pulled into the normal region. When anomaly information is available, this can be complemented by an explicit outward correction.

\paragraph{Selective contraction in DOCC.} By Theorem~\ref{thm:trajectory}, normal-training updates are transferred to an unseen input through its coupling to the training normals, and by Theorem~\ref{thm:gaussian-coupling}, this coupling is governed by input-space similarity under Gaussian initialization. Inputs that are more similar to the training normals are therefore affected more strongly, so the contraction of unseen inputs is inherently nonuniform. Our controlled experiments show that this selectivity is already present in DOCC: at the same initial distance from the center, held-out normals are more strongly coupled to the training normals and contract substantially more than anomalies (Table~\ref{tab:bins} and Figure~\ref{fig:groups}). Thus, although both groups contract, their separation arises from the difference in contraction strength. This provides a mechanism by which cases such as N2 can be pulled inside while cases such as A1 remain outside (Figure~\ref{fig:detvs.fail}). The relevant quantity to control is therefore not the overall amount of contraction, but its selectivity across unseen inputs. Since gradient coupling is a key source of this selectivity and is determined at initialization in our first-order description, one possible direction is to shape the representation before DOCC training, for example through pretraining, so that unseen normals couple more strongly to the normal training data while anomalous inputs couple more weakly.

\paragraph{Anomalies close to the center.} Normal-only training provides no explicit mechanism for pushing an anomaly outward, so anomalies that start close to the center can be missed. Anomaly supervision addresses this case: labeled anomalies introduce an additional outward displacement (Sec.~\ref{sec:anomaly}), which is transferred to unseen anomalies through the same coupling mechanism. Deep SAD recovers a substantial fraction of the anomalies missed by DOCC, and at a comparable coupling to the training normals, the recovered anomalies are more strongly coupled to the labeled ones (Tables~\ref{tab:recovery} and~\ref{tab:single-class}), consistent with our analysis showing that weak coupling limits the outward correction. This suggests making anomaly supervision coupling-aware, for example by selecting or weighting labeled anomalies to provide broader coverage in the relevant coupling geometry, so that the outward correction can be transferred more effectively to unseen anomalies.

\paragraph{Scope and extensions.} The trajectory description, the contraction result and the detection condition (Theorems~\ref{thm:trajectory}--\ref{thm:detection}) are formulated in terms of general local regularity and coupling conditions rather than properties specific to ReLU networks. The bias-free fully connected ReLU network with Gaussian initialization is used to verify the required local regularity (Proposition~\ref{prop:relu-local}) and to obtain the explicit kernel of Theorem~\ref{thm:gaussian-coupling}. The bias-free design follows the recommendation of \citet{ruff2018deep} for DOCC. Pretraining fits the same viewpoint: it changes the initialization, and hence the initial representation and the coupling that govern unseen inputs. The first-order mechanism of Theorem~\ref{thm:trajectory} remains the same, provided that the local-regularity conditions hold at the pretrained initialization, while the explicit kernel of Theorem~\ref{thm:gaussian-coupling} no longer applies. The first-order transfer of updates through gradient coupling is not specific to the center-based objective, and may also help interpret boundary- or margin-based anomaly-supervised methods such as BGAD~\citep{yao2023explicit}, although the corresponding guarantees would require a separate analysis. Adaptive or mini-batch optimizers are beyond the present analysis, as are regimes with substantial feature learning, in which the first-order description breaks down (Figure~\ref{fig:trajectory-exp}).

Developing and evaluating coupling-aware strategies along these lines, and extending the analysis beyond the present setting, are left for future work.
}
% ============================================================
% ============================================================
\section{Conclusion and Limitations} 
\label{sec:conclusion}
% ============================================================

In this paper, we provide a finite-time training-dynamics view of DOCC, showing how normal-data updates affect unseen representations and, consequently, the final anomaly score. This viewpoint explains representative success and failure cases and extends naturally to Deep SAD.

Our analysis explains how individual unseen representations respond to training through gradient coupling,  and our experiments show that this response differs systematically between unseen normal and anomalous inputs. A theoretical characterization of the direction of the induced displacement remains open, and the scope of our guarantees is discussed in Sec.~\ref{sec:discussion}.  The extension to anomaly supervision mainly explains how labeled anomalies can improve missed-detection cases such as A2 and A3, while false-alarm cases such as N3 remain open.

\bibliographystyle{plainnat}
\bibliography{learning}

% ============================================================
\newpage
\appendix

\begin{center}
   {\Large \bf  Appendix}
\end{center}

\section{Further Related Work}\label{sec:relatedwork}
\paragraph{Theoretical studies of anomaly detection.}
Compared with the large empirical literature on anomaly detection, theoretical analysis remain relatively limited. 
\cite{steinwart2005classification} developed a classification framework for anomaly detection and established consistency guarantees for kernel-based detectors. Closely related to the one-class setting, \cite{vert2006consistency} provided a theoretical analysis of one-class SVMs, including consistency and convergence guarantees. More recently, \cite{zhou2026learningdetectcyberattacks} established minimax-optimal excess-risk guarantees for neural anomaly detection with synthetic anomalies.
Despite these advances, theoretical understanding of modern deep one-class objectives and their training dynamics remains limited.

\paragraph{Neural tangent kernel and lazy-training analyses.}
Our analysis builds on the neural tangent kernel (NTK) and lazy-training literature, which studies the evolution of wide neural networks through their linearization around initialization
\citep{jacot2018neural,lee2019wide,chizat2019lazy,du2019gradient,arora2019fine,wang2025generalization,cao2020generalization,zou2020gradient,cao2019generalization}.
We use this framework as a technical tool to control the finite-time representation trajectory \citep{arora2019fine,du2019gradient}.  The required local stability bounds under independent Gaussian initialization build on the perturbation estimates of \citet{zou2020gradient}, while the initialization-kernel analysis builds on \citet{zhou2026optimal}.  Our focus differs in using these dynamics to study deep one-class classification, where the central question is how updates generated by normal training samples are transferred to unseen normal and anomalous inputs and how this transfer affects detection.

\section{Formal Guarantees for Sec.~\ref{sec:how}}
\label{app:how}

Define the data-fitting loss
\[
\mathcal L_n(\W):=\frac{1}{2n}\sum_{i=1}^n\|\phi_{\W}(x_i)-\cvec\|_2^2,
\]
so that $F_n(\W)=\mathcal L_n(\W)+\frac{\lambda}{2}\|\W\|_2^2$.

Let $P$ denote the total number of trainable parameters. Identifying $\W=(W^1,\ldots,W^L)$ with its vectorization in $\R^P$, the Jacobian of the representation $\phi_{\W}(x)=(\phi_{\W,1}(x),\ldots,\phi_{\W,s}(x))^\top$ takes the form
\[
J_{\W}(x):=\frac{\partial \phi_{\W}(x)}{\partial \W}
=
\begin{bmatrix}
\nabla_{\W}\phi_{\W,1}(x)^\top\\
\vdots\\
\nabla_{\W}\phi_{\W,s}(x)^\top
\end{bmatrix}
\in\R^{s\times P}.
\]
In particular, for any $r\in\R^s$, $J_{\W}(x)^\top r=\sum_{j=1}^s r_j\nabla_{\W}\phi_{\W,j}(x)\in\R^P$. 

For $R>0$, let $\mathcal B_R(\W(0)):=\{\W:\|\W-\W(0)\|_{\mathrm{op},\infty}\le R\}$, where $\|\W\|_{\mathrm{op},\infty}:=\max_{\ell\in[L]}\|W^\ell\|_{\mathrm{op}}$. For a fixed unseen input $x\in\X$, let $\mathcal Z_x:=\{x_1,\ldots,x_n\}\cup\{x\}$. For brevity, we write $J_0(x):=J_{\W(0)}(x)$ for the Jacobian at initialization. 

\begin{assumption}[Initialization and local regularity]
\label{ass:local}
Suppose that the initialization satisfies $\|\W(0)\|_2\le M_0$ and $\max_{z\in\mathcal Z_x}\|J_0(z)\|_{\mathrm{op}}\le G_0$. Moreover, for $R>0$, there exist $\varepsilon_{\mathrm{grad}}(R),\varepsilon_{\mathrm{lin}}(R)\ge0$ such that, for all $\W,\widetilde{\W}\in\mathcal B_R(\W(0))$ and $z\in\mathcal Z_x$,
\begin{align*}
\|J_{\W}(z)-J_0(z)\|_{\mathrm{op}}&\le \varepsilon_{\mathrm{grad}}(R),\\
\|\phi_{\widetilde{\W}}(z)-\phi_{\W}(z)-J_{\W}(z)(\widetilde{\W}-\W)\|_2&\le \varepsilon_{\mathrm{lin}}(R)\|\widetilde{\W}-\W\|_{\mathrm{op},\infty}.
\end{align*}
\end{assumption}

The quantities $M_0$ and $G_0$ control the size of the initialization and of its Jacobian, while $\varepsilon_{\mathrm{grad}}(R)$ and $\varepsilon_{\mathrm{lin}}(R)$ quantify the Jacobian drift and the departure from linearity near the initialization. We will verify these conditions for the deep ReLU network under Gaussian initialization in Proposition~\ref{prop:relu-local} of Appendix~\ref{app:ini}.

Throughout this section, fix an arbitrary input $x\in\X$ and consider Assumption~\ref{ass:local} with the corresponding set $\mathcal Z_x$.

We first show that the GD iterates remain close to the initialization. Define $R_T:=\sqrt{8\eta T\,\mathcal L_n(\W(0))}$.

\begin{lemma}
\label{lem:trajectory-localization}
Suppose that Assumption~\ref{ass:local} holds with $R=R_T$. Assume that $\eta\bigl(G_0+\varepsilon_{\mathrm{grad}}(R_T)\bigr)^2\le 1/8$ and $\varepsilon_{\mathrm{lin}}(R_T)R_T\le \sqrt{\mathcal L_n(\W(0))/2}$. Assume further that
\[
\lambda R_T M_0+\eta\lambda^2(M_0+R_T)^2\le \frac12\mathcal L_n(\W(0)).
\]
Then, for every $t=0,\ldots,T$,
\begin{equation}
\|\W(t)-\W(0)\|_{\mathrm{op},\infty}^2
\le
\|\W(t)-\W(0)\|_2^2
\le
8\eta t\,\mathcal L_n(\W(0)).
\label{eq:trajectory-localization}
\end{equation}
In particular, $\W(t)\in\mathcal B_{R_T}(\W(0))$ for all $t\le T$. Moreover,
\[
\sum_{t=0}^{T-1}\mathcal L_n(\W(t))\le 8T\,\mathcal L_n(\W(0)).
\]
\end{lemma}

\begin{proof}
For brevity, write $V_t:=\W(t)-\W(0)$ and $\mathcal L_t:=\mathcal L_n(\W(t))$. We prove \eqref{eq:trajectory-localization} by induction on $t$. The claim is immediate for $t=0$. Suppose that $\|V_t\|_2^2\le 8\eta t\,\mathcal L_0$ for some $t\le T-1$. Then $\|V_t\|_{\mathrm{op},\infty}\le \|V_t\|_2\le R_T$, and hence $\W(t)\in\mathcal B_{R_T}(\W(0))$.

Recall that $r_i(t):=\phi_{\W(t)}(x_i)-\cvec$. Note that $\nabla\mathcal L_n(\W(t))=(1/n)\sum_{i=1}^nJ_{\W(t)}(x_i)^\top r_i(t)$ and Assumption~\ref{ass:local} implies $\max_{i\in[n]}\|J_{\W(t)}(x_i)\|_{\mathrm{op}}\le G_0+\varepsilon_{\mathrm{grad}}(R_T)$. Therefore, by Jensen's inequality and the Jacobian bound,
\begin{equation}
\|\nabla\mathcal L_n(\W(t))\|_2^2
\le
\frac{1}{n}\sum_{i=1}^n\|J_{\W(t)}(x_i)^\top r_i(t)\|_2^2
\le
2\bigl(G_0+\varepsilon_{\mathrm{grad}}(R_T)\bigr)^2\mathcal L_t.
\label{eq:grad-loss-bound}
\end{equation}

We next control the inner product between the gradient and $V_t$. By the convexity of $u\mapsto\frac12\|u-\cvec\|_2^2$, for each $i\in[n]$,
\[
\frac12\|\phi_{\W(0)}(x_i)-\cvec\|_2^2
\ge
\frac12\|\phi_{\W(t)}(x_i)-\cvec\|_2^2
+
\left\langle r_i(t),\phi_{\W(0)}(x_i)-\phi_{\W(t)}(x_i)\right\rangle.
\]
Averaging over the training samples gives
\begin{equation}
\mathcal L_0-\mathcal L_t
\ge
\frac1n\sum_{i=1}^n\left\langle r_i(t),\phi_{\W(0)}(x_i)-\phi_{\W(t)}(x_i)\right\rangle.
\label{eq:convexity-loss}
\end{equation}

Since both $\W(t)$ and $\W(0)$ belong to $\mathcal B_{R_T}(\W(0))$, Assumption~\ref{ass:local} gives
\[
\phi_{\W(0)}(x_i)-\phi_{\W(t)}(x_i)=-J_{\W(t)}(x_i)V_t+e_i(t),
\]
where $\|e_i(t)\|_2\le\varepsilon_{\mathrm{lin}}(R_T)R_T$. Substituting this into \eqref{eq:convexity-loss} yields
\[
\mathcal L_0-\mathcal L_t
\ge
-\left\langle V_t,\nabla\mathcal L_n(\W(t))\right\rangle
+
\frac1n\sum_{i=1}^n\langle r_i(t),e_i(t)\rangle.
\]
By the Cauchy--Schwarz inequality,
\begin{equation}
-\left\langle V_t,\nabla\mathcal L_n(\W(t))\right\rangle
\le
\mathcal L_0-\mathcal L_t
+
\varepsilon_{\mathrm{lin}}(R_T)R_T\sqrt{2\mathcal L_t}.
\label{eq:almost-convex-loss}
\end{equation}

The GD update yields
\[
V_{t+1}=V_t-\eta\nabla\mathcal L_n(\W(t))-\eta\lambda\W(t).
\]
Hence,
\begin{align}
\|V_{t+1}\|_2^2
\le{}&
\|V_t\|_2^2
-2\eta\left\langle V_t,\nabla\mathcal L_n(\W(t))\right\rangle
-2\eta\lambda\langle V_t,\W(t)\rangle \nonumber\\
&+
2\eta^2\|\nabla\mathcal L_n(\W(t))\|_2^2
+
2\eta^2\lambda^2\|\W(t)\|_2^2.
\label{eq:trajectory-expansion}
\end{align}
Since $\W(t)=\W(0)+V_t$, by the Cauchy--Schwarz inequality and the induction hypothesis,
\[
-\langle V_t,\W(t)\rangle=-\|V_t\|_2^2-\langle V_t,\W(0)\rangle\le\|V_t\|_2\|\W(0)\|_2\le R_TM_0.
\]
Moreover, $\|\W(t)\|_2\le M_0+R_T$. Substituting \eqref{eq:grad-loss-bound} and \eqref{eq:almost-convex-loss} into \eqref{eq:trajectory-expansion}, we obtain
\begin{align}
\|V_{t+1}\|_2^2
\le{}&
\|V_t\|_2^2
+2\eta\mathcal L_0
-2\eta\mathcal L_t
+4\eta^2\bigl(G_0+\varepsilon_{\mathrm{grad}}(R_T)\bigr)^2\mathcal L_t
\nonumber\\
&+
2\eta\varepsilon_{\mathrm{lin}}(R_T)R_T\sqrt{2\mathcal L_t}
+
2\eta\lambda R_TM_0
+
2\eta^2\lambda^2(M_0+R_T)^2.
\label{eq:trajectory-before-absorb}
\end{align}

By Young's inequality,
\[
2\varepsilon_{\mathrm{lin}}(R_T)R_T\sqrt{2\mathcal L_t}\le\mathcal L_t+2\varepsilon_{\mathrm{lin}}(R_T)^2R_T^2.
\]
The step-size condition gives $4\eta^2\bigl(G_0+\varepsilon_{\mathrm{grad}}(R_T)\bigr)^2\mathcal L_t\le(\eta/2)\mathcal L_t$. Furthermore, $\varepsilon_{\mathrm{lin}}(R_T)R_T\le\sqrt{\mathcal L_0/2}$ implies $2\eta\varepsilon_{\mathrm{lin}}(R_T)^2R_T^2\le\eta\mathcal L_0$, while the condition on $\lambda$ gives
\[
2\eta\lambda R_TM_0+2\eta^2\lambda^2(M_0+R_T)^2\le\eta\mathcal L_0.
\]
Therefore, \eqref{eq:trajectory-before-absorb} yields
\begin{equation}
\|V_{t+1}\|_2^2\le\|V_t\|_2^2-\frac{\eta}{2}\mathcal L_t+4\eta\mathcal L_0.
\label{eq:trajectory-descent}
\end{equation}
Dropping the nonpositive term and using the induction hypothesis gives
\[
\|V_{t+1}\|_2^2\le 8\eta t\,\mathcal L_0+4\eta\mathcal L_0\le 8\eta(t+1)\mathcal L_0.
\]
This closes the induction and proves \eqref{eq:trajectory-localization}.

Finally, summing \eqref{eq:trajectory-descent} over $t=0,\ldots,T-1$ and using $V_0=0$ and $\|V_T\|_2^2\ge0$ gives
\[
\frac{\eta}{2}\sum_{t=0}^{T-1}\mathcal L_t\le 4\eta T\mathcal L_0
\quad\text{and hence}\quad
\sum_{t=0}^{T-1}\mathcal L_t\le 8T\mathcal L_0,
\]
which completes the proof.
\end{proof}

We next decompose the parameter change into a leading term determined by the Jacobian at initialization and an error caused by Jacobian drift and weight decay. Recall that $\beta_i(T):=-(\eta/n)\sum_{t=0}^{T-1}r_i(t)$.

\begin{lemma}
\label{lem:parameter-decomposition}
Under the conditions of Lemma~\ref{lem:trajectory-localization},
\[
\W(T)-\W(0)=\sum_{i=1}^nJ_0(x_i)^\top\beta_i(T)+\xi_T,
\]
where
\[
\|\xi_T\|_2\le 4\eta T\,\varepsilon_{\mathrm{grad}}(R_T)\sqrt{\mathcal L_n(\W(0))}+\eta\lambda T(M_0+R_T).
\]
\end{lemma}

\begin{proof}
By the GD update,
\[
\W(t+1)-\W(t)=-\frac{\eta}{n}\sum_{i=1}^nJ_{\W(t)}(x_i)^\top r_i(t)-\eta\lambda\W(t).
\]
Summing over $t=0,\ldots,T-1$ and adding and subtracting $J_0(x_i)$ gives
\begin{align}
\W(T)-\W(0)
={}&
-\frac{\eta}{n}\sum_{t=0}^{T-1}\sum_{i=1}^nJ_0(x_i)^\top r_i(t)
\nonumber\\
&-
\frac{\eta}{n}\sum_{t=0}^{T-1}\sum_{i=1}^n\bigl(J_{\W(t)}(x_i)-J_0(x_i)\bigr)^\top r_i(t)
-\eta\lambda\sum_{t=0}^{T-1}\W(t).
\label{eq:parameter-expansion}
\end{align}
By the definition of $\beta_i(T)$, the first term on the right-hand side equals $\sum_{i=1}^nJ_0(x_i)^\top\beta_i(T)$. Hence,
\[
\W(T)-\W(0)=\sum_{i=1}^nJ_0(x_i)^\top\beta_i(T)+\xi_T,
\]
where
\[
\xi_T=-\frac{\eta}{n}\sum_{t=0}^{T-1}\sum_{i=1}^n\bigl(J_{\W(t)}(x_i)-J_0(x_i)\bigr)^\top r_i(t)-\eta\lambda\sum_{t=0}^{T-1}\W(t).
\]

By Lemma~\ref{lem:trajectory-localization}, $\W(t)\in\mathcal B_{R_T}(\W(0))$ for all $t\le T$. Therefore, Assumption~\ref{ass:local} gives $\|J_{\W(t)}(x_i)-J_0(x_i)\|_{\mathrm{op}}\le\varepsilon_{\mathrm{grad}}(R_T)$, while $\|\W(t)\|_2\le M_0+R_T$. It follows that
\begin{equation}
\|\xi_T\|_2\le\frac{\eta\varepsilon_{\mathrm{grad}}(R_T)}{n}\sum_{t=0}^{T-1}\sum_{i=1}^n\|r_i(t)\|_2+\eta\lambda T(M_0+R_T).
\label{eq:xi-intermediate}
\end{equation}

For each $t$, the Cauchy--Schwarz inequality gives
\[
\frac1n\sum_{i=1}^n\|r_i(t)\|_2\le\sqrt{\frac1n\sum_{i=1}^n\|r_i(t)\|_2^2}=\sqrt{2\mathcal L_t}.
\]
Hence, using Lemma~\ref{lem:trajectory-localization},
\[
\frac{\eta}{n}\sum_{t=0}^{T-1}\sum_{i=1}^n\|r_i(t)\|_2
\le
\eta\sum_{t=0}^{T-1}\sqrt{2\mathcal L_t}
\le
\eta\sqrt{2T\sum_{t=0}^{T-1}\mathcal L_t}
\le
4\eta T\sqrt{\mathcal L_n(\W(0))}.
\]
Substituting this bound into \eqref{eq:xi-intermediate} completes the proof.
\end{proof}

We next translate the parameter trajectory decomposition into a representation trajectory decomposition for the fixed input $x\in\X$. Recall that $K_0(x,x_i):=J_0(x)J_0(x_i)^\top$.

\begin{lemma}
\label{lem:representation-decomposition}
Under the conditions of Lemma~\ref{lem:trajectory-localization},
\[
\phi_{\W(T)}(x)=\phi_{\W(0)}(x)+\sum_{i=1}^nK_0(x,x_i)\beta_i(T)+\rho_T(x),
\]
where
\[
\|\rho_T(x)\|_2\le\varepsilon_{\mathrm{lin}}(R_T)R_T+4\eta T G_0\varepsilon_{\mathrm{grad}}(R_T)\sqrt{\mathcal L_n(\W(0))}+\eta\lambda T G_0(M_0+R_T).
\]
\end{lemma}

\begin{proof}
By Lemma~\ref{lem:trajectory-localization}, both $\W(T)$ and $\W(0)$ belong to $\mathcal B_{R_T}(\W(0))$. Hence, Assumption~\ref{ass:local} gives
\[
\phi_{\W(T)}(x)-\phi_{\W(0)}(x)=J_0(x)\bigl(\W(T)-\W(0)\bigr)+e_T(x),
\]
where $\|e_T(x)\|_2\le\varepsilon_{\mathrm{lin}}(R_T)R_T$.

Applying Lemma~\ref{lem:parameter-decomposition}, we obtain
\begin{align*}
\phi_{\W(T)}(x)-\phi_{\W(0)}(x)
&=
J_0(x)\sum_{i=1}^nJ_0(x_i)^\top\beta_i(T)+J_0(x)\xi_T+e_T(x)\\
&=
\sum_{i=1}^nK_0(x,x_i)\beta_i(T)+J_0(x)\xi_T+e_T(x).
\end{align*}
Thus,
\[
\phi_{\W(T)}(x)=\phi_{\W(0)}(x)+\sum_{i=1}^nK_0(x,x_i)\beta_i(T)+\rho_T(x),
\]
with $\rho_T(x):=J_0(x)\xi_T+e_T(x)$. Since $\|J_0(x)\|_{\mathrm{op}}\le G_0$, we have
\[
\|\rho_T(x)\|_2\le\varepsilon_{\mathrm{lin}}(R_T)R_T+4\eta T G_0\varepsilon_{\mathrm{grad}}(R_T)\sqrt{\mathcal L_n(\W(0))}+\eta\lambda T G_0(M_0+R_T),
\]
which completes the proof.
\end{proof}

Define
\[ E_T^{\mathrm{nl}}
:= \varepsilon_{\mathrm{lin}}(R_T)R_T,
\quad
E_T^{\mathrm{drift}}
:= 4\eta T G_0\varepsilon_{\mathrm{grad}}(R_T)
\sqrt{\mathcal L_n(\W(0))} \quad  E_T^{\mathrm{wd}}
:= \eta\lambda T G_0(M_0+R_T). \]
We further write
\[ E_T := E_T^{\mathrm{nl}} + E_T^{\mathrm{drift}}
+ E_T^{\mathrm{wd}}. \]
\begin{theorem}[Restatement of Theorem~\ref{thm:trajectory}] \label{thm:apn-trajectory} 
Fix any $x\in\X$. Under the conditions of Lemma~\ref{lem:trajectory-localization},
\[
\phi_{\W(T)}(x)=\phi_{\W(0)}(x)+u_T(x)+\rho_T(x),
\]
where $\|\rho_T(x)\|_2\le E_T$. 
\end{theorem}
\begin{proof}
Note $u_T(x)=\sum_{i=1}^nK_0(x,x_i)\beta_i(T)$. 
By Lemma~\ref{lem:representation-decomposition}, we have
\[
\phi_{\W(T)}(x)=\phi_{\W(0)}(x)+u_T(x)+\rho_T(x),
\]
where
\[
\|\rho_T(x)\|_2 \le \varepsilon_{\mathrm{lin}}(R_T)R_T
+ 4\eta T G_0\varepsilon_{\mathrm{grad}}(R_T)\sqrt{\mathcal L_n(\W(0))}
+ \eta\lambda T G_0(M_0+R_T)=E_T.
\] 
The proof is completed. 
\end{proof}

\section{Formal Guarantees for Section~\ref{sec:convergence}}
\label{app:convergence}
The convergence argument in this section is architecture-independent, requiring only local Jacobian stability and a positive empirical gradient Gram matrix at initialization. The deep ReLU structure is invoked later only to verify these conditions
(see Proposition~\ref{prop:relu-local} in Appendix~\ref{app:ini}). The proof follows the standard NTK-style argument of preserving the positive definiteness of the empirical gradient Gram matrix throughout training \citep{du2019gradient,arora2019fine}.

We now formalize the convergence result in Section~\ref{sec:convergence}. Recall that $r_i(t) =\phi_{\W(t)}(x_i)-\cvec$, $\mathbf K_0=[K_0(x_i,x_j)]_{i,j=1}^n$ and \[
\mathcal L_n(\W) =\frac{1}{2n}\sum_{i=1}^n\|\phi_{\W}(x_i)-\cvec\|_2^2.
\] 
Let \[\mathbf r(t):=(r_1(t)^\top,\ldots,r_n(t)^\top)^\top\in\R^{ns}\] and define 
\[\mathbf K_t:=\bigl[J_{\W(t)}(x_i)J_{\W(t)}(x_j)^\top\bigr]_{i,j=1}^n\in\R^{ns\times ns}.\]
Then  $\mathbf K_t=\mathbf K_0$ at $t=0$ and 
\[\mathcal L_n(\W(t))=\frac{1}{2n}\|\mathbf r(t)\|_2^2.\]
Further, let \[\mathbf J_t:=(J_{\W(t)}(x_1)^\top,\ldots,J_{\W(t)}(x_n)^\top)^\top \in\R^{ns\times P},\]
then $\mathbf K_t=\mathbf J_t\mathbf J_t^\top$.

We first show that the empirical gradient Gram matrix remains stable along the training trajectory, so that the positive definiteness at initialization is preserved during optimization.
\begin{lemma}\label{lem:gram-stability}
Under the conditions of Lemma~\ref{lem:trajectory-localization}, for every $t\in\{0,\ldots,T\}$, it holds
\[
\|\mathbf K_t-\mathbf K_0\|_{\mathrm{op}}
\le
n\varepsilon_{\mathrm{grad}}(R_T)\bigl(2G_0+\varepsilon_{\mathrm{grad}}(R_T)\bigr).
\]
Furthermore, if $\lambda_{\min}(\mathbf K_0)\ge \lambda_0>0$ and  $n\varepsilon_{\mathrm{grad}}(R_T)\bigl(2G_0+\varepsilon_{\mathrm{grad}}(R_T)\bigr)\le\frac{ \lambda_0}{2},$ 
then \[\lambda_{\min}(\mathbf K_t)\ge \frac{\lambda_0}{2},  \qquad \text{ for every } \quad   t\in\{0,\ldots,T\}.\]
\end{lemma}

\begin{proof}
By Lemma~\ref{lem:trajectory-localization}, it holds $\W(t)\in\mathcal B_{R_T}(\W(0))$ for every $t\le T$. Hence, Assumption~\ref{ass:local} gives
\[
\|\mathbf J_t-\mathbf J_0\|_{\mathrm{op}}\le\sqrt n\,\varepsilon_{\mathrm{grad}}(R_T),
\qquad
\|\mathbf J_0\|_{\mathrm{op}}\le\sqrt n\,G_0,
\]
and therefore $\|\mathbf J_t\|_{\mathrm{op}}\le\sqrt n\bigl(G_0+\varepsilon_{\mathrm{grad}}(R_T)\bigr)$. 
It then follows that
\[
\begin{aligned}
\|\mathbf K_t-\mathbf K_0\|_{\mathrm{op}}
&\le \|\mathbf J_t-\mathbf J_0\|_{\mathrm{op}}\|\mathbf J_t\|_{\mathrm{op}}
+ \|\mathbf J_0\|_{\mathrm{op}}\|\mathbf J_t-\mathbf J_0\|_{\mathrm{op}}\le n\varepsilon_{\mathrm{grad}}(R_T)\bigl(2G_0+\varepsilon_{\mathrm{grad}}(R_T)\bigr).
\end{aligned}
\]
Since $\mathbf K_t$ and $\mathbf K_0$ are symmetric, we have
\[
\lambda_{\min}(\mathbf K_t)
\ge \lambda_{\min}(\mathbf K_0)-\|\mathbf K_t-\mathbf K_0\|_{\mathrm{op}}.
\]
Therefore, if $\lambda_{\min}(\mathbf K_0)\ge \lambda_0$ and
\[
n\varepsilon_{\mathrm{grad}}(R_T)\bigl(2G_0+\varepsilon_{\mathrm{grad}}(R_T)\bigr)\le\frac{\lambda_0}{2},
\]
then $\lambda_{\min}(\mathbf K_t)\ge \lambda_0/2$ for every $t\in\{0,\ldots,T\}$. This completes the proof. 
\end{proof}

We are now ready to establish the geometric convergence of the normal training representations.

\begin{theorem}[Restatement of Theorem~\ref{thm:optimization}]
\label{thm:app-optimitzaion}
Suppose that the conditions of Lemma~\ref{lem:trajectory-localization} hold and $\lambda_{\min}(\mathbf K_0)\ge\lambda_0>0$. Assume further that
\[
n\varepsilon_{\mathrm{grad}}(R_T)\bigl(2G_0+\varepsilon_{\mathrm{grad}}(R_T)\bigr)\le\frac{\lambda_0}{2},
\qquad
\varepsilon_{\mathrm{lin}}(R_T)\bigl(G_0+\varepsilon_{\mathrm{grad}}(R_T)\bigr)\le\frac{\lambda_0}{4n}.
\]
Then, for every $t=0,\ldots,T$,
\[
\mathcal L_n(\W(t))
\le 2\Big(1-\frac{\eta\lambda_0}{4n}\Big)^{2t}\mathcal L_n(\W(0))
+ \frac{16\lambda^2n^2}{\lambda_0^2}
\bigl(G_0+\varepsilon_{\mathrm{grad}}(R_T)+\varepsilon_{\mathrm{lin}}(R_T)\bigr)^2(M_0+R_T)^2 
\]
with $ 
\mathcal L_n(\W) =\frac{1}{2n}\sum_{i=1}^n\|\phi_{\W}(x_i)-\cvec\|_2^2 $ for any $\bW$. 
\end{theorem}

\begin{proof}
By Lemma~\ref{lem:gram-stability}, the first additional condition implies that $\lambda_{\min}(\mathbf K_t)\ge\lambda_0/2$ for every $t\le T$. Moreover, since $\mathbf K_t=\mathbf J_t\mathbf J_t^\top$ and $\|\mathbf J_t\|_{\mathrm{op}}\le\sqrt n\bigl(G_0+\varepsilon_{\mathrm{grad}}(R_T)\bigr)$,
\[
\lambda_{\max}(\mathbf K_t)=\|\mathbf K_t\|_{\mathrm{op}}\le n\bigl(G_0+\varepsilon_{\mathrm{grad}}(R_T)\bigr)^2.
\]
Hence, by the step-size condition in Lemma~\ref{lem:trajectory-localization},
\[
\frac{\eta}{n}\lambda_{\max}(\mathbf K_t)\le\eta\bigl(G_0+\varepsilon_{\mathrm{grad}}(R_T)\bigr)^2\le\frac18.
\]
Since $\mathbf K_t$ is symmetric positive semidefinite, all eigenvalues of $I-\frac{\eta}{n}\mathbf K_t$ are nonnegative. 
Therefore,
\begin{equation}\label{eq:I-K}
\Big\|I-\frac{\eta}{n}\mathbf K_t\Big\|_{\mathrm{op}}
= 1-\frac{\eta}{n}\lambda_{\min}(\mathbf K_t)
\le 1-\frac{\eta\lambda_0}{2n}. 
\end{equation}

  Let $\Delta_t:=\W(t+1)-\W(t)$. Since $\W(t),\W(t+1)\in\mathcal B_{R_T}(\W(0))$, Assumption~\ref{ass:local} gives, for every $i\in[n]$,
\[
r_i(t+1)=r_i(t)+J_{\W(t)}(x_i)\Delta_t+e_{i,t},
\]
where $\|e_{i,t}\|_2\le\varepsilon_{\mathrm{lin}}(R_T)\|\Delta_t\|_{\mathrm{op},\infty}$. Stacking these identities and using the GD update yields
\begin{equation}\label{eq:r_t}
    \mathbf r(t+1)=\left(I-\frac{\eta}{n}\mathbf K_t\right)\mathbf r(t)-\eta\lambda\mathbf J_t\W(t)+\mathbf e_t, 
\end{equation}
where $\mathbf e_t:=(e_{1,t}^\top,\ldots,e_{n,t}^\top)^\top$ and $\|\mathbf e_t\|_2\le\sqrt n\,\varepsilon_{\mathrm{lin}}(R_T)\|\Delta_t\|_2$. 

By the GD update rule, \eqref{eq:grad-loss-bound}, and Lemma~\ref{lem:trajectory-localization}, we know
\begin{align*}
\|\Delta_t\|_2
&= \eta\bigl\|\nabla\mathcal L_n(\W(t))+\lambda\W(t)\bigr\|_2 \le \eta\|\nabla\mathcal L_n(\W(t))\|_2+\eta\lambda\|\W(t)\|_2\\
&\le  \eta\|\nabla\mathcal L_n(\W(t))\|_2+\eta\lambda\|\W(t)-\W(0)\|_2+\eta \lambda \|\bW(0)\|_2\\
&\le \eta\sqrt{2}\bigl(G_0+\varepsilon_{\mathrm{grad}}(R_T)\bigr)\sqrt{\mathcal L_n(\W(t))}
+\eta\lambda(M_0+R_T).
\end{align*}
Note $\|\mathbf r(t)\|_2=\sqrt{2n\mathcal L_n(\W(t))}$, we obtain
\[
\|\mathbf e_t\|_2
\le
\eta\varepsilon_{\mathrm{lin}}(R_T)\bigl(G_0+\varepsilon_{\mathrm{grad}}(R_T)\bigr)\|\mathbf r(t)\|_2
+
\eta\lambda\sqrt n\,\varepsilon_{\mathrm{lin}}(R_T)(M_0+R_T).
\]
Combining the above estimate with \eqref{eq:I-K}, \eqref{eq:r_t}  and $\|\W(t)\|_2\le M_0+R_T$ yields
\begin{align*}
\|\mathbf r(t+1)\|_2
&\le \left\|I-\frac{\eta}{n}\mathbf K_t\right\|_{\mathrm{op}}\|\mathbf r(t)\|_2
+\eta\lambda\|\mathbf J_t\|_{\mathrm{op}}\|\W(t)\|_2
+\|\mathbf e_t\|_2\\
&\le \Big(1-\frac{\eta\lambda_0}{2n}\Big)\|\mathbf r(t)\|_2
+\eta\lambda\sqrt n\bigl(G_0+\varepsilon_{\mathrm{grad}}(R_T)\bigr)(M_0+R_T)\\
&\quad +\eta\varepsilon_{\mathrm{lin}}(R_T)\bigl(G_0+\varepsilon_{\mathrm{grad}}(R_T)\bigr)\|\mathbf r(t)\|_2
+\eta\lambda\sqrt n\,\varepsilon_{\mathrm{lin}}(R_T)(M_0+R_T)\\
&= \Big(1-\frac{\eta\lambda_0}{2n}
+\eta\varepsilon_{\mathrm{lin}}(R_T)\bigl(G_0+\varepsilon_{\mathrm{grad}}(R_T)\bigr)\Big)\|\mathbf r(t)\|_2\\
&\quad
+\eta\lambda\sqrt n\bigl(G_0+\varepsilon_{\mathrm{grad}}(R_T)+\varepsilon_{\mathrm{lin}}(R_T)\bigr)(M_0+R_T).
\end{align*} 
Assume $\varepsilon_{\mathrm{lin}}(R_T)\bigl(G_0+\varepsilon_{\mathrm{grad}}(R_T)\bigr)\le\frac{\lambda_0}{4n}$, then 
\[
\|\mathbf r(t+1)\|_2
\le \Big(1-\frac{\eta\lambda_0}{4n} \Big)\|\mathbf r(t)\|_2
+ \eta\lambda\sqrt n\bigl(G_0+\varepsilon_{\mathrm{grad}}(R_T)+\varepsilon_{\mathrm{lin}}(R_T)\bigr)(M_0+R_T).
\]
Iterating this inequality gives
\begin{align*}
\|\mathbf r(t)\|_2
&\le
\Big(1\!-\!\frac{\eta\lambda_0}{4n}\Big)^t\|\mathbf r(0)\|_2
\!+\!\eta\lambda\sqrt n\bigl(G_0\!+\!\varepsilon_{\mathrm{grad}}(R_T)\!+\!\varepsilon_{\mathrm{lin}}(R_T)\bigr)(M_0\!+\!R_T)
\sum_{k=0}^{t-1}\Big(1\!-\!\frac{\eta\lambda_0}{4n}\Big)^k\\
&\le
\Big(1-\frac{\eta\lambda_0}{4n}\Big)^t\|\mathbf r(0)\|_2
+\frac{4\lambda n^{3/2}}{\lambda_0}
\bigl(G_0+\varepsilon_{\mathrm{grad}}(R_T)+\varepsilon_{\mathrm{lin}}(R_T)\bigr)(M_0+R_T),
\end{align*}
where we have used  $\sum_{k=0}^{t-1}\big(1-\frac{\eta\lambda_0}{4n}\big)^k \le \frac{4n}{\eta\lambda_0}$.

Finally, since $\mathcal L_n(\W(t))=\|\mathbf r(t)\|_2^2/  2n $, the inequality $(a+b)^2\le2a^2+2b^2$ gives
\[
\mathcal L_n(\W(t))
\le
2\Big(1-\frac{\eta\lambda_0}{4n}\Big)^{2t}\mathcal L_n(\W(0))
+
\frac{16\lambda^2n^2}{\lambda_0^2}
\bigl(G_0+\varepsilon_{\mathrm{grad}}(R_T)+\varepsilon_{\mathrm{lin}}(R_T)\bigr)^2(M_0+R_T)^2,
\]
which completes the proof.
\end{proof}

\section{Formal Guarantees for Section~\ref{sec:why}}
\label{app:why}

We next exploit the structure of the fixed output layer to characterize the initialization gradient coupling. Let
\[
H_0(x):=\frac{\partial h_{\W}^L(x)}{\partial \W}\Big|_{\W=\W(0)}\in\R^{m\times P}
\]
denote the Jacobian of the last hidden representation with respect to the trainable parameters, and define
\[
B_0(x,x'):=H_0(x)H_0(x')^\top.
\] 

To isolate the role of the fixed output layer, we first factorize the initialization coupling and identify the scalar quantity around which it concentrates. 
\begin{lemma}
\label{lem:kernel-factorization}
For any $x,x'\in\X$, it holds that
\[
J_0(x)=AH_0(x),\qquad K_0(x,x')=AB_0(x,x')A^\top.
\]
Moreover, conditional on $\W(0)$,  
\[
\mathbb E_A[K_0(x,x')]=k_0(x,x')I_s
\qquad\text{and}\qquad
k_0(x,x'):=\operatorname{tr}(B_0(x,x'))=\langle H_0(x),H_0(x')\rangle_{\mathrm F}, 
\]
where $I_s$ denotes the $s\times s$ identity matrix.
\end{lemma}

\begin{proof}
Since $\phi_{\W}(x)=Ah_{\W}^L(x)$ and $A$ is fixed, we have $J_0(x)=AH_0(x)$, and hence
\[
K_0(x,x')=AH_0(x)H_0(x')^\top A^\top=AB_0(x,x')A^\top.
\]
Let $a_j^\top$ denote the $j$-th row of $A$. Then
\[
[K_0(x,x')]_{jk}=a_j^\top B_0(x,x')a_k.
\]
For $j\neq k$, independence and zero mean imply $\mathbb E_A[a_j^\top B_0(x,x')a_k]=0$, whereas
\[
\mathbb E_A[a_j^\top B_0(x,x')a_j]
=
\operatorname{tr}\!\left(B_0(x,x')\,\mathbb E_A[a_ja_j^\top]\right)
=
\operatorname{tr}(B_0(x,x')),
\]
since $\mathbb E_A[a_ja_j^\top]=I_m$. This proves the result.
\end{proof}

To establish concentration of the random output-layer coupling around its mean, we use the following Hanson--Wright inequality. 
\begin{lemma}[Hanson--Wright inequality]
\label{lem:hanson-wright}
Let $\xi=(\xi_1,\ldots,\xi_N)^\top$ have independent Rademacher entries and let $M\in\R^{N\times N}$ be symmetric. Then, for every $t>0$,
\[
\mathbb P\left(\left|\xi^\top M\xi-\mathbb E[\xi^\top M\xi]\right|\ge C\bigl(\|M\|_{\mathrm F}\sqrt{t}+\|M\|_{\mathrm{op}}t\bigr)\right)\le 2e^{-ct},
\]
where $c,C>0$ are universal constants.
\end{lemma}

The preceding factorization identifies $k_0(z,z')I_s$ as the mean gradient coupling induced by the random output layer. We next show that the finite-width kernel concentrates around this scalar form. Define $\Gamma_{\mathrm F}:=\max_{z,z'\in\mathcal Z_x}\|B_0(z,z')\|_{\mathrm F}$ and $\Gamma_{\mathrm{op}}:=\max_{z,z'\in\mathcal Z_x}\|B_0(z,z')\|_{\mathrm{op}}$.

\begin{lemma}
\label{lem:kernel-concentration}
Conditional on $\W(0)$, with probability at least $1-\delta$ over $A$,
\[
\max_{z,z'\in\mathcal Z_x}\|K_0(z,z')-k_0(z,z')I_s\|_{\mathrm{op}}
\lesssim
\Gamma_{\mathrm F}\sqrt{s+\log\big(\frac{|\mathcal Z_x|}{\delta}\big)}
+
\Gamma_{\mathrm{op}}\Big(s+\log\big(\frac{|\mathcal Z_x|}{\delta}\big)\Big)=:\Delta_0.
\]
\end{lemma}

\begin{proof}
Fix $z,z'\in\mathcal Z_x$ and write $B=B_0(z,z')$. Let $\xi=\operatorname{vec}(A)\in\R^{sm}$, where the rows of $A$ are stacked into a single vector. For any $u,v\in\mathbb S^{s-1}$, we have
\[
u^\top A B A^\top v=\xi^\top\bigl((uv^\top)\otimes B\bigr)\xi.
\]
Since a quadratic form depends only on the symmetric part of its coefficient matrix, define $M_{u,v}:=\frac12\bigl((uv^\top)\otimes B+(vu^\top)\otimes B^\top\bigr)$. Then $u^\top A B A^\top v=\xi^\top M_{u,v}\xi$ and
\[
\mathbb E_A[\xi^\top M_{u,v}\xi]=\operatorname{tr}(M_{u,v})=\operatorname{tr}(B)u^\top v=k_0(z,z')u^\top v.
\]
Moreover, using $\|uv^\top\|_{\mathrm F}=\|uv^\top\|_{\mathrm{op}}=1$ and the corresponding product rules for Kronecker products,
\[
\|M_{u,v}\|_{\mathrm F}\le \|B\|_{\mathrm F},\qquad \|M_{u,v}\|_{\mathrm{op}}\le \|B\|_{\mathrm{op}}.
\]
Since the entries of $\xi$ are independent Rademacher random variables, Lemma~\ref{lem:hanson-wright} yields, for every $t>0$,
\[
\mathbb P_A\left(\left|u^\top\bigl(K_0(z,z')-k_0(z,z')I_s\bigr)v\right|\gtrsim \|B\|_{\mathrm F}\sqrt{t}+\|B\|_{\mathrm{op}}t\right)\le 2e^{-ct}.
\]

Let $\mathcal N$ be a $1/4$-net of $\mathbb S^{s-1}$ with $|\mathcal N|\le 9^s$. For any matrix $C\in\R^{s\times s}$, the standard net argument gives
\[
\|C\|_{\mathrm{op}}\le 2\max_{u,v\in\mathcal N}|u^\top Cv|.
\]
Applying the preceding concentration inequality to all $u,v\in\mathcal N$ and all $(z,z')\in\mathcal Z_x^2$, and then taking a union bound over at most
$|\mathcal N|^2|\mathcal Z_x|^2\le 9^{2s}|\mathcal Z_x|^2$ events, we find that choosing $t\asymp s+\log (\frac{|\mathcal Z_x|}{\delta} )$  ensures that, with probability at least $1-\delta$,
\[
\max_{z,z'\in\mathcal Z_x}\|K_0(z,z')-k_0(z,z')I_s\|_{\mathrm{op}}
\lesssim
\Gamma_{\mathrm F}\sqrt{s+\log\big(\frac{|\mathcal Z_x|}{\delta}\big)}
+
\Gamma_{\mathrm{op}}\Big(s+\log\big(\frac{|\mathcal Z_x|}{\delta}\big)\Big).
\]
This completes the proof.
\end{proof}

Lemma~\ref{lem:kernel-concentration} shows that each matrix-valued coupling $K_0(x,x_i)$ is close to $k_0(x,x_i)I_s$. Since the first-order effect $u_T(x)$ is obtained by summing these couplings against the cumulative residual terms $\beta_i(T)$, this immediately converts the matrix-valued description of training into a scalar-weighted one. 
The following corollary makes this approximation explicit.   
\begin{corollary} 
\label{cor:scalar-coupling}
Fix any $x\in\X$. Conditional on $\W(0)$, with probability at least $1-\delta$ over $A$,
\[
\Big\| u_T(x)-\sum_{i=1}^n k_0(x,x_i)\beta_i(T) \Big\|_2
\lesssim \Delta_0\sum_{i=1}^n\|\beta_i(T)\|_2.
\]
Moreover, if the conditions of Lemma~\ref{lem:trajectory-localization} hold, then
\[
\Big\| u_T(x)-\sum_{i=1}^n k_0(x,x_i)\beta_i(T) \Big\|_2
\lesssim 4\eta T\Delta_0\sqrt{\mathcal L_n(\W(0))}.
\]
\end{corollary}

\begin{proof}
By the definition of $u_T(x)$,
\[
u_T(x)-\sum_{i=1}^n k_0(x,x_i)\beta_i(T)
=
\sum_{i=1}^n
\bigl(K_0(x,x_i)-k_0(x,x_i)I_s\bigr)\beta_i(T).
\]
Therefore, on the event of Lemma~\ref{lem:kernel-concentration},
\[
\Big\| u_T(x)-\sum_{i=1}^n k_0(x,x_i)\beta_i(T)\Big\|_2
\le \sum_{i=1}^n
\|K_0(x,x_i)-k_0(x,x_i)I_s\|_{\mathrm{op}}
\|\beta_i(T)\|_2
\lesssim \Delta_0\sum_{i=1}^n\|\beta_i(T)\|_2.
\]
Moreover, by the definition of $\beta_i(T)$,
\[
\sum_{i=1}^n\|\beta_i(T)\|_2
\le \frac{\eta}{n}
\sum_{t=0}^{T-1}\sum_{i=1}^n\|r_i(t)\|_2
\le \eta\sqrt{2}
\sum_{t=0}^{T-1}\sqrt{\mathcal L_n(\W(t))}.
\]
Using Cauchy--Schwarz inequality together with $\sum_{t=0}^{T-1}\mathcal L_n(\W(t)) \le 8T\mathcal L_n(\W(0))$ from Lemma~\ref{lem:trajectory-localization}, we obtain
\[
\sum_{i=1}^n\|\beta_i(T)\|_2
\le 4\eta T\sqrt{\mathcal L_n(\W(0))}.
\]
This completes the proof.
\end{proof}

The above corollary shows that, up to the concentration error induced by the random output layer, the first-order effect of training on an unseen input is determined by the scalar similarities $k_0(x,x_i)$ and the cumulative residual terms $\beta_i(T)$.

We now prove the detection guarantee stated in Section~\ref{sec:why}.

\begin{theorem}[Restatement of Theorem~\ref{thm:detection}]
\label{thm:app-detection}
Under the conditions of Theorem~\ref{thm:apn-trajectory}, let $\tau>0$ be the decision threshold. If
\[
\|\phi_{\W(0)}(x)-\cvec\|_2-\|u_T(x)\|_2-E_T>\sqrt{\tau},
\]
then
\[
s_T(x)=\|\phi_{\W(T)}(x)-\cvec\|_2^2>\tau,
\]
and hence $x$ is detected as anomalous.
\end{theorem}

\begin{proof}
By Theorem~\ref{thm:apn-trajectory}, we know
\[
\phi_{\W(T)}(x)
= \phi_{\W(0)}(x)+u_T(x)+\rho_T(x) 
\quad \text{with} \quad 
\|\rho_T(x)\|_2\le E_T.
\]
Therefore, the triangle inequality gives
\[
\|\phi_{\W(T)}(x)-\cvec\|_2
\ge \|\phi_{\W(0)}(x)-\cvec\|_2
- \|u_T(x)\|_2 - \|\rho_T(x)\|_2
\]
and hence
\[
\|\phi_{\W(T)}(x)-\cvec\|_2
\ge \|\phi_{\W(0)}(x)-\cvec\|_2 - \|u_T(x)\|_2 - E_T.
\]
Thus, under the stated condition,
\[
\|\phi_{\W(T)}(x)-\cvec\|_2>\sqrt{\tau},
\]
which implies $s_T(x)>\tau$. This completes the proof.
\end{proof}
Finally, note Corollary~\ref{cor:scalar-coupling} gives
\[
\|u_T(x)\|_2
\le
\sum_{i=1}^n |k_0(x,x_i)|\|\beta_i(T)\|_2
+
\Delta_0\sum_{i=1}^n\|\beta_i(T)\|_2.
\]
Therefore, a sufficient condition for detection is
\[
\|\phi_{\W(0)}(x)-\cvec\|_2
-
\sum_{i=1}^n |k_0(x,x_i)|\|\beta_i(T)\|_2
-
\Delta_0\sum_{i=1}^n\|\beta_i(T)\|_2
-
E_T
>
\sqrt{\tau}.
\]

\section{Formal Guarantees for Section~\ref{sec:initialization}}
\label{app:ini}

We specialize the preceding analysis to the deep ReLU representation introduced in Section~\ref{sec:setup}. The main difference from the scalar network analyzed by \citet{zhou2026optimal} is that $\phi_{\W}$ has $s$ output coordinates. Following the common normalization used in theoretical analyses of deep ReLU networks, and in particular in \citet{zhou2026optimal}, we assume throughout this section that $\X\subseteq\mathbb S^{d-1}$.

Recall that the deep ReLU representation introduced in Section~\ref{sec:setup} is
\begin{equation}\label{eq:network}
\begin{aligned}
h^1_{\W}(x)
    &= \sqrt{\frac{2}{m}}\,\sigma(W^1x),\\
h^\ell_{\W}(x)
    &= \sqrt{\frac{2}{m}}\,
       \sigma\!\left(W^\ell h^{\ell-1}_{\W}(x)\right),
       \qquad \ell=2,\ldots,L,\\
\phi_{\W}(x)
    &= Ah^L_{\W}(x).
\end{aligned}
\end{equation}
The entries of $A\in\{-1,1\}^{s\times m}$ are drawn independently from Unif$\{-1,1\}$, independently of
$\W(0)$ and held fixed during training.

We now verify Assumption~\ref{ass:local} for \eqref{eq:network} under Gaussian initialization. The local perturbation estimates in Lemma~22 of \citet{zhou2026optimal} are stated for a symmetric initialization, whereas the hidden weights here are initialized independently. We therefore use the local perturbation estimates of \citet{zou2020gradient}, which are proved for independent Gaussian initialization. 

We first introduce some notation. For $j\in[s]$, let $A_j\in\{-1,1\}^m$ denote the $j$-th row of $A$, so that $\phi_{\W,j}(z)=A_j^\top h^L_{\W}(z)$ and $\|A_j\|_2=\sqrt m$. We set $h^0_{\W}(z):=z$, so that $h^\ell_{\W}(z)=\sqrt{2/m}\,\sigma(W^\ell h^{\ell-1}_{\W}(z))$ for every $\ell\in[L]$. For $z\in\mathcal Z_x$ and $\ell\in[L]$, define the diagonal matrix
\[
D^\ell_{\W}(z):=\operatorname{diag}\Big(\mathbb I\big\{(W^\ell h^{\ell-1}_{\W}(z))_r>0\big\}\Big)_{r=1}^m,
\]
so that $h^\ell_{\W}(z)=\sqrt{2/m}\,D^\ell_{\W}(z)W^\ell h^{\ell-1}_{\W}(z)$. For $1\le k\le b\le L$, let
\[
\Pi^{b:k}_{\W}(z):= \prod_{h=k}^b\Big(\sqrt{\tfrac2m}\,D^h_{\W}(z)W^h\Big),
\]
and use the convention $\Pi^{b:k}_{\W}(z):=I_m$ if $k>b$.
Then $h^b_{\W}(z)=\Pi^{b:k}_{\W}(z)h^{k-1}_{\W}(z)$. Finally, let
\[
b^\ell_{\W,j}(z):=D^\ell_{\W}(z)\,\Pi^{L:\ell+1}_{\W}(z)^\top A_j\in\R^m .
\]
Since $\phi_{\W,j}(z)=A_j^\top\Pi^{L:\ell+1}_{\W}(z)\,h^\ell_{\W}(z)$, the chain rule with the convention $\sigma'(0)=0$ gives
\begin{equation}\label{eq:relu-gradient}
\nabla_{W^\ell}\phi_{\W,j}(z)=\sqrt{\frac2m}\,b^\ell_{\W,j}(z)\,h^{\ell-1}_{\W}(z)^\top .
\end{equation}
In particular, $\nabla_{W^\ell}\phi_{\W,j}(z)$ is a rank-one matrix. For a vector or a diagonal matrix, $\|\cdot\|_0$ denotes the number of its nonzero entries.

We now explain how the results of \citet{zou2020gradient} apply to \eqref{eq:network}. Since $\sigma$ is positively homogeneous, $h^\ell_{\W}(z)=\sigma\big(\sqrt{2/m}\,W^\ell h^{\ell-1}_{\W}(z)\big)$. Hence the hidden layers of \eqref{eq:network} form the network studied in \citet{zou2020gradient} with weight matrices $\sqrt{2/m}\,W^\ell$ (their weight matrices are the transposes of ours). Under our initialization, the entries of $\sqrt{2/m}\,W^\ell(0)$ are i.i.d.\ $\mathcal N(0,2/m)$, which is exactly the initialization in \citet{zou2020gradient}. Moreover, $\W\in\mathcal B_R(\W(0))$ means that $\sqrt{2/m}\,\|W^\ell-W^\ell(0)\|_{\mathrm{op}}\le\sqrt{2/m}\,R$ for every $\ell\in[L]$, so the perturbation radius in their notation is $\sqrt{2/m}\,R$. With this radius, their condition on the perturbation radius reads
\[
\sqrt{\frac2m}\,R\le cL^{-11}(\log m)^{-3/2},
\]
and their bounds $L^{4/3}(\sqrt{2/m}\,R)^{2/3}m$ and $L^{5/3}(\sqrt{2/m}\,R)^{1/3}\sqrt{m\log m}$ in Theorem~5.3(iii) and (vi) of \citet{zou2020gradient} are of order $L^{4/3}R^{2/3}m^{2/3}$ and $L^{5/3}R^{1/3}m^{1/3}\sqrt{\log m}$, respectively. Theorem~5.3 in \citet{zou2020gradient} holds for any two weights in the perturbation region, and below we often take one of them to be $\W(0)$.

Let $\delta\in(0,1)$, $R\ge1$, and let $A\in\{-1,1\}^{s\times m}$ be fixed. If, in addition, $m\ge \max\big\{d,\,CL^2\log^{3/2}(nsL/\delta)\big\}$, then the width conditions in \citet{zou2020gradient} hold with $\mathcal Z_x$ in place of the training inputs, and, together with $R\ge1$, the sparsity level $CL^{4/3}R^{2/3}m^{2/3}\ge m^{2/3}$ in Theorem~5.3(vi) of \citet{zou2020gradient} is at least of order $\log(nsL/\delta)$, as required there. Here $c,C>0$ are absolute constants. Hence, with probability at least $1-\delta$ over $\W(0)$, the conclusions of Theorem~5.1(i) and Theorem~5.3(ii), (iii), (v) and (vi) in \citet{zou2020gradient} hold for all $j\in[s]$, $z\in\mathcal Z_x$, $\ell\in[L]$ and all weights in $\mathcal B_R(\W(0))$.

Although \citet{zou2020gradient} state these results for a fixed output vector $v\in\{-1,1\}^m$ and under a separation condition on the inputs, their proofs use $v$ only through $\|v\|_2=\sqrt m$ and use the separation condition only to lower bound the gradient norm. Hence the results apply here with $v=A_j$.

\begin{lemma}
\label{lem:backward-stability}
Let $\delta\in(0,1)$ and $R\ge1$, and suppose that $m\ge \max\big\{d,\,CL^2\log^{3/2}(nsL/\delta)\big\}$ and $\sqrt{2/m}\,R\le cL^{-11}(\log m)^{-3/2}$. Then, on the event that the results of \citet{zou2020gradient} listed above hold, for all $j\in[s]$, $z\in\mathcal Z_x$, $\ell\in[L]$ and $\W\in\mathcal B_R(\W(0))$,
\[
\big\|b^\ell_{\W,j}(z)-b^\ell_{\W(0),j}(z)\big\|_2\lesssim L^{11/3}R^{1/3}m^{1/3}\sqrt{\log m}.
\] 
\end{lemma} 

\begin{proof}
Fix $j$, $z$, $\ell$ and $\W$. For brevity, we drop the dependence on $z$ and write $D^r:=D^r_{\W}(z)$, $D_0^r:=D^r_{\W(0)}(z)$, $b:=b^\ell_{\W,j}(z)$ and $b_0:=b^\ell_{\W(0),j}(z)$.
Recall that $b^\top=A_j^\top\Pi^{L:\ell+1}_{\W} D^\ell$ and $b_0^\top=A_j^\top\Pi^{L:\ell+1}_{\W(0)}D_0^\ell$.
Using telescope technique and  starting from layer $\ell$, it holds that
\begin{equation}\label{eq:backward-telescoping}
b^\top-b_0^\top
=
A_j^\top\Pi^{L:\ell+1}_{\W}(D^\ell-D_0^\ell)
+\sqrt{\frac2m}\sum_{h=\ell+1}^{L}A_j^\top\Pi^{L:h+1}_{\W}\big(D^hW^h-D_0^hW^h(0)\big)\Pi^{h-1:\ell+1}_{\W(0)}D_0^\ell .
\end{equation}
For each $h$, we have
\[
D^hW^h-D_0^hW^h(0)=(D^h-D_0^h)W^h(0)+D^h\big(W^h-W^h(0)\big).
\]

We first bound the terms involving $D^h-D_0^h$. Let $h\in\{\ell,\ldots,L\}$. By Theorem~5.3(iii) in \citet{zou2020gradient}, it holds that $\lVert D^h-D_0^h\rVert_0 \le CL^{4/3}R^{2/3}m^{2/3}$ nonzero entries.
Since $D^h-D_0^h \in \{-1,0,1\}^{m\times m}$ is a diagonal matrix, we further have that for every $u\in\R^m$ with $\|u\|_2\le1$, the vector $(D^h-D_0^h)u$ satisfies $\lVert(D^h-D_0^h)u\rVert_2 \le \lVert u \rVert_2 = 1$ and $\lVert(D^h-D_0^h)u\rVert_0 \le \lVert D^h-D_0^h\rVert_0 \le CL^{4/3}R^{2/3}m^{2/3}$.
Then, for the case $h<L$, Theorem~5.3(vi) in \citet{zou2020gradient} yields that for any $h\in[L-1]$, we have
\[
\big\|A_j^\top\Pi^{L:h+1}_{\W}(D^h-D_0^h)\big\|_2
=\sup_{\|u\|_2\le1}\big|A_j^\top\Pi^{L:h+1}_{\W}(D^h-D_0^h)u\big|
\lesssim L^{5/3}R^{1/3}m^{1/3}\sqrt{\log m}.
\]
For the case $h=L$,  we have $\|A_j^\top\Pi^{L:L+1}_{\W}(D^h-D_0^h)\|_2 = \|A_j^\top(D^L-D_0^L)\|_2=\|D^L-D_0^L\|_0^{1/2}\lesssim L^{2/3}R^{1/3}m^{1/3}$, which satisfies the same bound. Furthermore, for $h=\ell+1,\ldots,L$, it holds that
\begin{align*}
    &\sqrt{\frac2m}\,\big\|A_j^\top\Pi^{L:h+1}_{\W}(D^h-D_0^h)W^h(0)\Pi^{h-1:\ell+1}_{\W(0)}D_0^\ell\big\|_2\\
    & \le \big\|A_j^\top\Pi^{L:h+1}_{\W}(D^h-D_0^h)\big\|_2 \sqrt{\frac{2}{m}}\|W^h(0)\|_{\mathrm{op}}\big\|\Pi^{h-1:\ell+1}_{\W(0)}\big\|_{\mathrm{op}} \|D_0^\ell\|_{\mathrm{op}} \\
    &\lesssim L^{5/3}R^{1/3}m^{1/3}\sqrt{\log m}\cdot L = L^{8/3}R^{1/3}m^{1/3}\sqrt{\log m},
\end{align*}
where the last inequality used Theorem~5.1(i) and Theorem~5.3(v) in \citet{zou2020gradient}, the estimates $\sqrt{2/m}\|W^h(0)\|_{\mathrm{op}} \lesssim 1$ and $\|D_0^\ell\|_{\mathrm{op}}\le1$.

We next bound the terms involving $W^h-W^h(0)$. Recall that $\|W^h-W^h(0)\|_{\mathrm{op}}\le R$, we have
\begin{align*}
    &\sqrt{\frac2m}\,\big\|A_j^\top\Pi^{L:h+1}_{\W} D^h\big(W^h-W^h(0)\big)\Pi^{h-1:\ell+1}_{\W(0)}D_0^\ell\big\|_2\\
    &\le \sqrt{\frac2m}\,\|A_j\|_2\big\|\Pi^{L:h+1}_{\W}\big\|_{\mathrm{op}} \|D^h\|_{\mathrm{op}}\|W^h-W^h(0)\|_{\mathrm{op}}\big\|\Pi^{h-1:\ell+1}_{\W(0)}\|_{\mathrm{op}}\|D_0^\ell\|_{\mathrm{op}} \\
    &\lesssim \sqrt{\frac2m}\cdot \sqrt{m} L\cdot R\cdot L
    \lesssim L^2R ,
\end{align*}
where the last-to-second inequality used Theorem~5.3(v) in \citet{zou2020gradient}.

Plugging these bounds into \eqref{eq:backward-telescoping} and summing over at most $L$ layers, we get
\[
\|b-b_0\|_2\lesssim L^{11/3}R^{1/3}m^{1/3}\sqrt{\log m}+L^3R .
\]
The condition $\sqrt{2/m}\,R\le cL^{-11}(\log m)^{-3/2}$ implies $R\le L\sqrt m$, and hence $L^3R=L^3R^{1/3}R^{2/3}\le L^{11/3}R^{1/3}m^{1/3}$. Thus the second term is dominated by the first one, which completes the proof.
\end{proof}

We are now ready to verify Assumption~\ref{ass:local}. The width requirement below is a sufficient condition inherited from the local estimates and is not expected to be tight.
\begin{proposition}[Verification of Assumption~\ref{ass:local}]
\label{prop:relu-local}
Let $\delta\in(0,1)$ and $R\ge1$. Assume $m\gtrsim\operatorname{poly}(L,d,R,\log(m {n}s/\delta))$.
Then, with probability at least $1-L\exp\bigl(\mathcal O(dL\log m)-\Omega(m^{1/3})\bigr)-\delta$ over $(A,\W(0))$ under independent Gaussian initialization, the deep ReLU representation \eqref{eq:network} satisfies Assumption~\ref{ass:local} on $\mathcal B_R(\W(0))$ with
\[
M_0\lesssim \sqrt L\,m,\qquad G_0\lesssim \sqrt s\,L^{3/2},
\]
and
\[
\varepsilon_{\mathrm{grad}}(R)\lesssim \sqrt s\,L^{ {25/6}}R^{1/3}m^{-1/6} {\sqrt{\log m}},\qquad \varepsilon_{\mathrm{lin}}(R)\lesssim \sqrt s\,L^{ {14/3}}R^{1/3}m^{-1/6} {\sqrt{\log m}}.
\]
\end{proposition}

\begin{proof}
We take the width condition to be $m\gtrsim dL^3\log(m/\delta)+L^2\log^{3/2}(nsL/\delta)$ and $m\gtrsim L^{22}R^2\log^3 m$, which implies the conditions of Lemma~\ref{lem:backward-stability}. The event that the results of \citet{zou2020gradient} listed above hold has probability at least $1-\delta$ over $\W(0)$ for every fixed $A$. Since $A$ is independent of $\W(0)$, this event also has probability at least $1-\delta$ over $(A,\W(0))$. Throughout the proof, we work on this event. 

For each $j\in[s]$, the coordinate $\phi_{\W,j}(x)=A_j^\top h^L_{\W}(x)$ has the form of the scalar network analyzed by \citet{zhou2026optimal}, with $A_j$ playing the role of the fixed readout vector.

By part~(c) of Lemma~31 in \citet{zhou2026optimal}, for every $\ell\in[L]$,
\[
\sup_{z\in\mathcal Z_x}\left\|\nabla_{W^\ell}\phi_{\W(0),j}(z)\right\|_{\mathrm F}\lesssim L.
\]
The event underlying this bound depends only on $\W(0)$. Indeed, the proof of Lemma~31(c) uses $\|V^\ell_{L,0}(z)A_j\|_2\le\|V^\ell_{L,0}(z)\|_{\mathrm{op}}\|A_j\|_2$, while every Rademacher readout satisfies $\|A_j\|_2=\sqrt m$. Hence, the same event gives the bound simultaneously for all $j\in[s]$, without an additional union bound. Since the parameter blocks $W^1,\ldots,W^L$ are disjoint,
\[
\|\nabla_{\W}\phi_{\W(0),j}(z)\|_2^2=\sum_{\ell=1}^L\left\|\nabla_{W^\ell}\phi_{\W(0),j}(z)\right\|_{\mathrm F}^2 \lesssim L^3.
\]
Therefore, it holds for all $z\in\Z_x$ that
\begin{align*}
    \big\|J_0(z)\big\|_{\mathrm{op}}^2 \le \big\|J_0(z)\big\|_{\mathrm{F}}^2 = \sum_{j=1}^s\|\nabla_{\W}\phi_{\W(0),j}(z)\|_2^2 \le sL^3.
\end{align*}
This implies that $G_0\lesssim \sqrt{s}L^{3/2}$.

Next, we bound the change of the gradients on $\mathcal B_R(\W(0))$. Fix $j\in[s]$, $z\in\mathcal Z_x$ and $\ell\in[L]$, and let $\W,\W'\in\mathcal B_R(\W(0))$. By \eqref{eq:relu-gradient},
\begin{align*}
&\nabla_{W^\ell}\phi_{\W,j}(z)-\nabla_{W^\ell}\phi_{\W',j}(z)\\
&\qquad=\sqrt{\frac2m}\Big(\big(b^\ell_{\W,j}(z)-b^\ell_{\W',j}(z)\big)h^{\ell-1}_{\W}(z)^\top
+b^\ell_{\W',j}(z)\big(h^{\ell-1}_{\W}(z)-h^{\ell-1}_{\W'}(z)\big)^\top\Big).
\end{align*}
Both terms on the right-hand side are rank-one matrices. For vectors $u$ and $v$, we have $\|uv^\top\|_{\mathrm F}=\|u\|_2\|v\|_2$ and $|\langle uv^\top,M\rangle|=|u^\top Mv|\le\|u\|_2\|v\|_2\|M\|_{\mathrm{op}}$ for every matrix $M$ of the same size. We now bound the four norms that appear. By Lemma~\ref{lem:backward-stability} and the triangle inequality,
\[
\big\|b^\ell_{\W,j}(z)-b^\ell_{\W',j}(z)\big\|_2\lesssim L^{11/3}R^{1/3}m^{1/3}\sqrt{\log m}.
\]
By Theorem~5.3(v) in \citet{zou2020gradient}, $\|b^\ell_{\W',j}(z)\|_2\le\|\Pi^{L:\ell+1}_{\W'}(z)\|_{\mathrm{op}}\|A_j\|_2\lesssim L\sqrt m$. By Theorem~5.3(ii) in \citet{zou2020gradient},
\[
\big\|h^{\ell-1}_{\W}(z)-h^{\ell-1}_{\W'}(z)\big\|_2\lesssim L\cdot L\sqrt{\frac2m}\,\|\W-\W'\|_{\mathrm{op},\infty}\lesssim L^2Rm^{-1/2}.
\]
Since $L^2R\le\sqrt m$, this bound and Theorem~5.1(i) in \citet{zou2020gradient} also give $\|h^{\ell-1}_{\W}(z)\|_2\lesssim1$. Combining these bounds, we obtain
\begin{align}\label{eq:stability_grad}
\big\|\nabla_{W^\ell}\phi_{\W,j}(z)-\nabla_{W^\ell}\phi_{\W',j}(z)\big\|_{\mathrm F}
&\lesssim\sqrt{\frac2m}\Big(L^{11/3}R^{1/3}m^{1/3}\sqrt{\log m}+L\sqrt m\cdot L^2Rm^{-1/2}\Big)\nonumber\\
&\lesssim L^{11/3}R^{1/3}m^{-1/6}\sqrt{\log m},
\end{align}
where in the last step we have used $L^3R\le L^{11/3}R^{1/3}m^{1/3}$ as in the proof of Lemma~\ref{lem:backward-stability}.
Taking $\W'=\W(0)$ in the Frobenius bound and summing the squared bounds over the $L$ parameter blocks yields
\begin{align*}
    \|J_{\W}(z) - J_0(z)\|_{\mathrm{op}} &\le \Big(\sum_{j=1}^s \sum_{\ell=1}^L\big\|\nabla_{W^\ell}\phi_{\W,j}(z)-\nabla_{W^\ell}\phi_{\W(0),j}(z)\big\|_{\mathrm F}^2\Big)^{1/2}\\
    &\lesssim \sqrt{s}L^{25/6}R^{1/3}m^{-1/6}\sqrt{\log m}.
\end{align*}
This proves the upper bound for $\varepsilon_{\mathrm{grad}}(R)$.

We next consider the local linearity. Fix $\W,\widetilde\W\in\mathcal B_R(\W(0))$, and let $\W_\theta:=\W+\theta(\widetilde\W-\W)$ for $\theta\in[0,1]$. Since $\mathcal B_R(\W(0))$ is convex, $\W_\theta\in\mathcal B_R(\W(0))$ for all $\theta\in[0,1]$. 
Note that by chain rule, the derivative of the continuous function $\theta\mapsto\phi_{\W_\theta,j}(z)$ equals $\langle\nabla_{\W}\phi_{\W_\theta,j}(z),\widetilde \W-\W\rangle$. Therefore, from the fundamental theorem of calculus, it holds that
\[
\phi_{\widetilde\W\!,j}(z)-\phi_{\W\!,j}(z)-\langle\nabla_{\W}\phi_{\W\!,j}(z),\widetilde\W-\W\rangle
\!=\!\!\int_0^1\!\!\sum_{\ell=1}^L\!\big\langle\nabla_{W^\ell}\phi_{\W_\theta,j}(z)-\nabla_{W^\ell}\phi_{\W\!,j}(z),\widetilde W^\ell-W^\ell\big\rangle\,d\theta .
\]
For each $\ell\in[L]$, the difference $\nabla_{W^\ell}\phi_{\W_\theta,j}(z)-\nabla_{W^\ell}\phi_{\W,j}(z)$ is the sum of the two rank-one matrices displayed above, with $\W_\theta$ and $\W$ in place of $\W$ and $\W'$. Applying $|\langle uv^\top,M\rangle|\le\|u\|_2\|v\|_2\|M\|_{\mathrm{op}}$ to each of them with $M=\widetilde W^\ell-W^\ell$, and using the same bounds on the four norms as in the proof of \eqref{eq:stability_grad}, we obtain
\[
\big|\big\langle\nabla_{W^\ell}\phi_{\W_\theta,j}(z)-\nabla_{W^\ell}\phi_{\W,j}(z),\widetilde W^\ell-W^\ell\big\rangle\big|
\lesssim L^{11/3}R^{1/3}m^{-1/6}\sqrt{\log m}\,\|\widetilde W^\ell-W^\ell\|_{\mathrm{op}}.
\]
Summing over $\ell\in[L]$ and integrating over $\theta\in[0,1]$, we get
\[
\big|\phi_{\widetilde\W,j}(z)-\phi_{\W,j}(z)-\langle\nabla_{\W}\phi_{\W,j}(z),\widetilde\W-\W\rangle\big|
\lesssim L\cdot L^{11/3}R^{1/3}m^{-1/6}\sqrt{\log m}\,\|\widetilde\W-\W\|_{\mathrm{op},\infty}.
\]
Hence,
\begin{align*}
        &\|\phi_{\widetilde{\W}}(z)-\phi_{\W}(z)-J_{\W}(z)(\widetilde{\W}-\W)\|_2 \\&\le \Big(\sum_{j=1}^s\big|\phi_{\widetilde\W,j}(z)-\phi_{\W,j}(z)-\langle\nabla_{\W}\phi_{\W,j}(z),\widetilde\W-\W\rangle\big|^2\Big)^{\frac{1}{2}}\\
        &\lesssim \sqrt{s}L^{14/3}R^{1/3}m^{-1/6}\sqrt{\log m}\|\widetilde\W-\W\|_{\mathrm{op},\infty}.
\end{align*}
This proves the bound for $\varepsilon_{\mathrm{lin}}(R)$.

It remains to control the initialization norm.
The vector $\W(0)$ has $p:=md+(L-1)m^2$ independent $\mathcal N(0,1)$ entries, and $p\le Lm^2$ since $d\le m$.
From Theorem~3.1.1 in \cite{vershynin2018high} with $t=\sqrt p$, it holds that $\|\W(0)\|_2=(\sum_{\ell=1}^L\|W^\ell(0)\|_{\mathrm F}^2)^{1/2}\le 2\sqrt p\le 2\sqrt{L}\,m$ with probability at least $1-2\exp(-\Omega(p))$.
The failure probability is negligible compared with $L\exp\bigl(\mathcal O(dL\log m)-\Omega(m^{1/3})\bigr)$ and can be absorbed into the latter term.
This completes the proof of the proposition.
\end{proof}
\begin{proposition}[Trajectory error under Gaussian initialization]
\label{prop:gaussian-error}
Let $\mathcal L_0:=\mathcal L_n(\W(0))$ and $R_T:=\sqrt{8\eta T\mathcal L_0}$. Suppose that $R_T\ge1$, the conditions of Theorem~\ref{thm:apn-trajectory} hold, and the width condition in Proposition~\ref{prop:relu-local} holds with $R=R_T$. Then, with the same high probability as in Proposition~\ref{prop:relu-local},
\begin{align*}
E_T \lesssim & \sqrt{s}L^{ {14/3}}(\eta T)^{2/3}\mathcal L_0^{2/3}m^{-1/6} {\sqrt{\log m}}
+sL^{ {17/3}}(\eta T)^{7/6}\mathcal L_0^{2/3}m^{-1/6} {\sqrt{\log m}} \nonumber\\
&+\eta\lambda T\sqrt{s}L^{3/2}\left(\sqrt{L}\,m+\sqrt{\eta T\mathcal L_0}\right).
\end{align*}
In particular, when $\lambda=0$ and the remaining parameters are fixed, $E_T=\mathcal O(m^{-1/6} {\sqrt{\log m}})$ as $m\to\infty$.
\end{proposition} 

\begin{proof}
By Proposition~\ref{prop:relu-local}, $G_0\lesssim\sqrt{s}L^{3/2}$, $M_0\lesssim\sqrt{L}\,m$, $\varepsilon_{\mathrm{grad}}(R_T)\lesssim\sqrt{s}L^{25/6}R_T^{1/3}m^{-1/6}\sqrt{\log m}$, and $\varepsilon_{\mathrm{lin}}(R_T)\lesssim\sqrt{s}L^{14/3}R_T^{1/3}m^{-1/6}\sqrt{\log m}$. Therefore,
\[
E_T^{\mathrm{nl}}=\varepsilon_{\mathrm{lin}}(R_T)R_T\lesssim\sqrt{s}L^{14/3}R_T^{4/3}m^{-1/6}\sqrt{\log m},
\]
\[
E_T^{\mathrm{drift}}=4\eta T G_0\varepsilon_{\mathrm{grad}}(R_T)\sqrt{\mathcal L_0}\lesssim \eta T\,sL^{17/3}R_T^{1/3}m^{-1/6}\sqrt{\log m}\sqrt{\mathcal L_0},
\]
and
\[
E_T^{\mathrm{wd}}=\eta\lambda T G_0(M_0+R_T)\lesssim\eta\lambda T\sqrt{s}L^{3/2}\bigl(\sqrt{L}\,m+R_T\bigr).
\]
Substituting $R_T=\sqrt{8\eta T\mathcal L_0}$ into these three bounds and using $E_T=E_T^{\mathrm{nl}}+E_T^{\mathrm{drift}}+E_T^{\mathrm{wd}}$ completes the proof.
\end{proof}

For the contraction result in Theorem~\ref{thm:app-optimitzaion}, the additional
Gram-stability and local-linearity conditions are satisfied under Gaussian
initialization when $m^{1/6}\gtrsim \frac{nsL^{ {37/6}}R_T^{1/3} {\sqrt{\log m}}}{\lambda_0}$,
which is the stronger of the two corresponding width requirements.

Now, we characterize the initialization coupling $k_0$ under Gaussian initialization. For $\rho\in[-1,1]$, define
\[
C(\rho)=\frac{1}{\pi}\left(\sqrt{1-\rho^2}+(\pi-\arccos\rho)\rho\right)
\quad \text{ and } \quad
\dot C(\rho):=C'(\rho)=\frac{\pi-\arccos\rho}{\pi}.
\]
Set $c_0(\rho)=\rho$, $c_\ell(\rho)=C(c_{\ell-1}(\rho))$, and $q_\ell(\rho)=\dot C(c_{\ell-1}(\rho))$ for $\ell\in[L]$. We further define
\[
\kappa_L(\rho)=\sum_{\ell=1}^L c_{\ell-1}(\rho)\prod_{h=\ell}^L q_h(\rho).
\]

\begin{theorem}[Restatement of Theorem~\ref{thm:gaussian-coupling}]
\label{thm:app-gaussian-coupling}
Suppose that $\X\subseteq\mathbb S^{d-1}$ and that the hidden weights are initialized independently according to $w_r^1(0)\sim\mathcal N(0,I_d)$ and $w_r^\ell(0)\sim\mathcal N(0,I_m)$ for $\ell=2,\ldots,L$. Then $\kappa_L$ is a deterministic kernel depending only on the network depth $L$ and is nondecreasing on $[0,1]$. Moreover, for any $\delta\in(0,1)$, if $m\gtrsim dL^3\log(m/\delta)$, then, with probability at least $1-L\exp\big(\O(dL\log m)-\Omega(m^{1/3})\big)-\delta$, we have
\[
\sup_{x,x'\in\X}
\left| k_0(x,x')-\kappa_L(\langle x,x'\rangle) \right|
\lesssim
L^{3/2}m^{-1/6}
+
L\sqrt{\frac{dL\log m}{m}}
+
L^4m^{-1/3}.
\]
In particular, for fixed $d$ and $L$, the right-hand side converges to zero as $m\to\infty$.
\end{theorem}

\begin{proof}
The argument follows the proof of Lemma~32 in \citet{zhou2026optimal}, with two modifications. First, the backward contribution appears as a trace rather than as a random quadratic form in the readout vector, which removes one of their error terms. Second, for unit-norm inputs, we identify the resulting deterministic kernel as a univariate function of $\langle x,x'\rangle$. We indicate these two points below and refer to \citet{zhou2026optimal} for the remaining estimates.

For each $\ell\in[L]$, let $H_0^\ell(x)$ denote the derivative of $h_{\W}^L(x)$ with respect to $W^\ell$ at initialization, and define $k_0^\ell(x,x')=\langle H_0^\ell(x),H_0^\ell(x')\rangle_{\mathrm F}$. Since the parameter blocks $W^1,\ldots,W^L$ are disjoint, we have $k_0(x,x')=\sum_{\ell=1}^L k_0^\ell(x,x')$.

Following the notation of \citet{zhou2026optimal}, let $o_0^{\ell-1}(x)$ denote the representation entering layer $\ell$ at initialization and let $V_{L,0}^\ell(x)$ denote the corresponding backward propagation matrix. By the chain rule,
\[
k_0^\ell(x,x')
=
\langle o_0^{\ell-1}(x),o_0^{\ell-1}(x')\rangle
\operatorname{tr}\!\left(V_{L,0}^\ell(x)^\top V_{L,0}^\ell(x')\right).
\]

In the proof of Lemma~32 in \citet{zhou2026optimal}, the corresponding scalar-output kernel contains the random quadratic form $(V_{L,0}^\ell(x)a)^\top V_{L,0}^\ell(x')a$. Their error decomposition consists of a forward-covariance term, a term controlling the deviation of this quadratic form from its trace, and a backward-trace term. For $k_0^\ell$, the second term is absent because the backward contribution is already given by the trace. Since this term is of order $L^2m^{-1/3}$ and is dominated by the forward-covariance term of order $L^3m^{-1/3}$, its absence does not improve the resulting rate.

Moreover, Lemma~31 of \citet{zhou2026optimal} gives $\sup_x\|V_{L,0}^\ell(x)\|_{\mathrm{op}}\lesssim L/\sqrt m$. Therefore,
\[
\left|
\operatorname{tr}\!\left(V_{L,0}^\ell(x)^\top V_{L,0}^\ell(x')\right)
\right|
\le
m\|V_{L,0}^\ell(x)\|_{\mathrm{op}}
\|V_{L,0}^\ell(x')\|_{\mathrm{op}}
\lesssim L^2.
\]
Hence, the estimates for the forward-covariance and backward-trace terms in the proof of Lemma~32 apply directly and yield, simultaneously for all $\ell\in[L]$,
\[
\sup_{x,x'\in\X}
\left| k_0^\ell(x,x')-K^\ell(x,x') \right|
\lesssim
\sqrt L\,m^{-1/6}
+
\sqrt{\frac{dL\log m}{m}}
+
L^3m^{-1/3},
\]
where $K^\ell$ denotes the corresponding deterministic layerwise kernel.

It remains to identify $K^\ell$. Write $\rho=\langle x,x'\rangle$. By the Gaussian ReLU derivative recursion, we have $q^h(x,x')=q_h(\rho)$ for every $h\in[L]$. For $\ell=1$, the forward factor is simply $\langle x,x'\rangle=c_0(\rho)$. For $\ell\ge2$, the Gaussian ReLU covariance recursion gives
\[
2\mathbb E\left[\sigma(U^{\ell-1}(x))\sigma(U^{\ell-1}(x'))\right]
=
c_{\ell-1}(\rho).
\]
Therefore,
\[
K^\ell(x,x')
=
c_{\ell-1}(\rho)\prod_{h=\ell}^L q_h(\rho).
\]
Summing over $\ell$ gives $\sum_{\ell=1}^L K^\ell(x,x')=\kappa_L(\langle x,x'\rangle)$.

Combining this identity with $k_0(x,x')=\sum_{\ell=1}^L k_0^\ell(x,x')$ and summing the preceding layerwise bound over $\ell$ yields
\[
\sup_{x,x'\in\X}
\left| k_0(x,x')-\kappa_L(\langle x,x'\rangle) \right|
\lesssim
L^{3/2}m^{-1/6}
+
L\sqrt{\frac{dL\log m}{m}}
+
L^4m^{-1/3}.
\]
For fixed $d$ and $L$, the right-hand side converges to zero as $m\to\infty$.

It remains to verify the monotonicity of $\kappa_L$. On $[0,1]$, both $C$ and $\dot C$ are nonnegative and nondecreasing, and $C$ maps $[0,1]$ into $[0,1]$. Since $c_0(\rho)=\rho$, it follows recursively that $c_\ell$ and $q_\ell$ are nonnegative and nondecreasing on $[0,1]$. Hence, for every $\ell\in[L]$, the function
\[
c_{\ell-1}(\rho)\prod_{h=\ell}^L q_h(\rho)
\]
is nondecreasing on $[0,1]$. Summing over $\ell$ shows that $\kappa_L$ is nondecreasing on $[0,1]$, which completes the proof.
\end{proof}

\section{Proofs of Section~\ref{sec:anomaly}}

Finally, we give the proof of Lemma~\ref{lem:corrct}. 
\begin{proof}[Proof of Lemma~\ref{lem:corrct}]
It follows directly from
\[
\|q_T^{\rm nor}(x)+u_T^{\rm ano}(x)\|_2^2
=
\|q_T^{\rm nor}(x)\|_2^2
+
2\langle q_T^{\rm nor}(x),u_T^{\rm ano}(x)\rangle
+
\|u_T^{\rm ano}(x)\|_2^2.
\]
\end{proof}

\section{Experiments}
\label{app:experiment}

\subsection{Setup}
\label{app:setup}

\paragraph{Dataset.}
Following \citet{ruff2018deep}, we construct ten anomaly-detection setups from MNIST~\citep{mnist}. In each setup, one digit is treated as the normal class and the remaining nine digits as anomalies. We use the original training and test splits and train only on normal samples from the training split. For each setup, we randomly select $n=1000$ training normals from the training split, and up to $1000$ held-out normals and $1000$ anomalies from the test split. These subsets are drawn once and shared across all runs. Each image is flattened to $x\in\R^{784}$, rescaled to $[0,1]$, and normalized so that $\|x\|_2=1$, as assumed in Sec.~\ref{app:ini}.  For the additional experiments in Sec.~\ref{app:extended}, we construct ten setups from Fashion-MNIST~\citep{xiao2017fashion} in the same way. 

\paragraph{Architecture.}
We use the bias-free fully connected ReLU network in Sec.~\ref{sec:setup} with depth $L=3$, output dimension $s=16$, and width $m\in\{128,256,\ldots,8192\}$, unless stated otherwise.

\paragraph{Initialization.}
The hidden weights $\W(0)$ are Gaussian initialized as in Sec.~\ref{sec:initialization}, and the fixed output matrix $A$ is drawn as in Sec.~\ref{sec:setup}. Following \citet{ruff2018deep}, the center $\cvec$ is initialized as the mean network output over the normal training samples. Coordinates satisfying $|c_k|<0.1$ are set to $\pm0.1$, preserving their signs. The center is then fixed throughout training. Each configuration is run with three random seeds, which change $\W(0)$ and $A$. The data subsets are the same for all seeds.

\paragraph{Optimization.}
We minimize \eqref{eq:objective} by full-batch GD in double precision with step size $\eta=2\times10^{-3}$ for $T=200$k steps and $\lambda\in\{0,10^{-4}\}$.  Unlike \citet{ruff2018deep,ruff2020deep}, we use no autoencoder pretraining and train with full-batch GD instead of mini-batch Adam, as required by the analysis.

\paragraph{Evaluation.}
The anomaly score at iteration $t$ is
$s_t(x)=\|\phi_{\W(t)}(x)-\cvec\|_2^2$,
and its first-order prediction is
$\widehat{s}_t(x)=\|\phi_{\W(0)}(x)+u_t(x)-\cvec\|_2^2$.
The first-order term $u_t(x)=\sum_{i=1}^n K_0(x,x_i)\beta_i(t)$ is computed exactly from one vector--Jacobian and one Jacobian--vector product at $\W(0)$, without forming $K_0$, at logarithmically spaced steps and every $400$ steps. The remainder is $\rho_t(x)=\phi_{\W(t)}(x)-\phi_{\W(0)}(x)-u_t(x)$. For $\lambda>0$, the weight-decay contribution is part of $\rho_t$, as in Theorem~\ref{thm:trajectory}.
We report AUROC with anomalies as the positive class. When a detection threshold is required, we set $\tau$ to the $95$th percentile of the held-out normal scores, corresponding to a $5\%$ false-positive rate. Reported curves are averaged over the three seeds. Scatter plots show seed~0. In the scatter plots, the step shown for each width is the last recorded step before the first-order AUROC of DOCC, averaged over seeds, differs from the actual AUROC by more than $0.01$.

\paragraph{Gaussian-coupling experiment.}
For the experiment corresponding to Theorem~\ref{thm:gaussian-coupling}, we compare the empirical scalar coupling $k_0(x,x')$ with the deterministic kernel $\kappa_L(\langle x,x'\rangle)$. To examine the effect of depth, we fix $m=512$ and vary $L\in\{2,4,8,12,20\}$. To examine the effect of width, we fix $L=3$ and vary $m\in\{128,256,512,1024,2048\}$. All inputs are normalized to unit Euclidean norm.

\paragraph{Deep SAD experiment.}
For the Deep SAD comparison in Fig.~\ref{fig:distance_before}, we use $\tilde n=50$ labeled anomalies sampled from the training split of the remaining MNIST digits and set $\nu=100$. We chose $\nu$ in a pilot over $\nu\in\{1,10,100,1000\}$ (seed~0, $m\in\{128,1024\}$) as the smallest value with a clear effect at the displayed steps while the normal representations still contract. At $\nu=1$, the anomaly term is negligible, since the inputs start at a distance of about $2$ from $\cvec$. We use $\lambda=0$ and train Deep SAD from the same initialization as the corresponding DOCC model. The same held-out samples and training steps are used for the comparison. Each method uses its own detection threshold $\sqrt{\tau}$, defined from the $95$th percentile of its held-out normal scores. In Fig.~\ref{fig:distance_before}, the displayed step for each width is the last step before the first-order DOCC AUROC differs from the actual AUROC by more than $0.01$.

 For digit~3 at the displayed steps,  across three seeds, Deep SAD recovers $14\%$, $44\%$, $58\%$, and $76\%$ of the anomalies missed by DOCC at $m=128$, $512$, $2048$, and $8192$, respectively, while losing at most $4\%$ of the anomalies detected by DOCC. The corresponding AUROC improves from $0.79$, $0.84$, $0.86$, and $0.88$ under DOCC to $0.83$, $0.92$, $0.95$, and $0.97$ under Deep SAD.  The results for all ten tasks are reported in Section~\ref{app:ext-tasks}. 

\paragraph{Implementation.}
Experiments use PyTorch~2.6 on NVIDIA A100 GPUs. The width sweep of one setup ($7$ widths $\times$ $3$ seeds) takes about $14$ GPU-hours for DOCC and $18$ GPU-hours for Deep SAD.

\subsection{Scaling of the Trajectory Remainder with Width}\label{app:scalig}

\begin{figure}[t]
    \centering
    \begin{subfigure}[b]{0.3\textwidth}
        \centering
        \includegraphics[width=\textwidth]{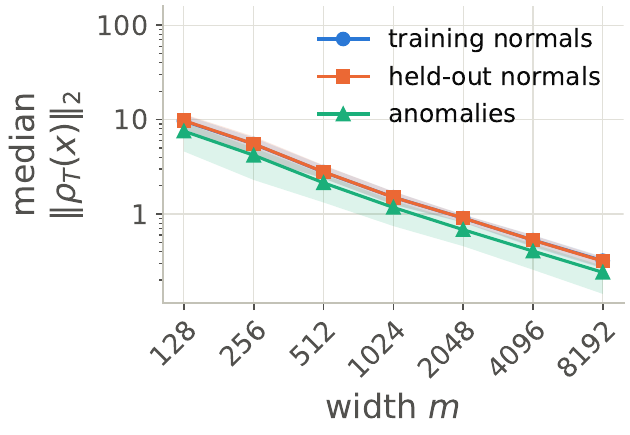}
        \caption{Median.}
    \end{subfigure}
    \hfill
    \begin{subfigure}[b]{0.3\textwidth}
        \centering
        \includegraphics[width=\textwidth]{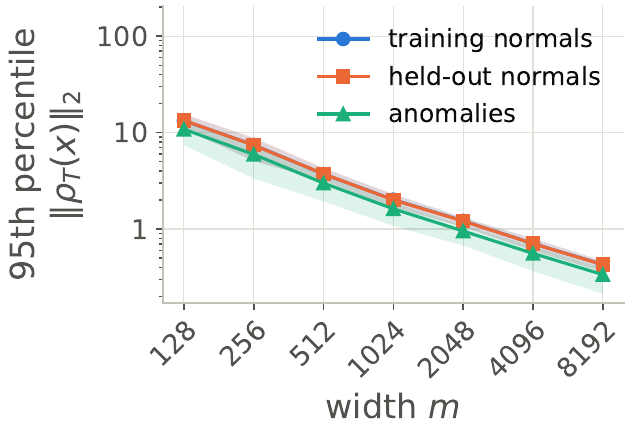}
        \caption{95th percentile.}
    \end{subfigure}
    \hfill
    \begin{subfigure}[b]{0.3\textwidth}
        \centering
        \includegraphics[width=\textwidth]{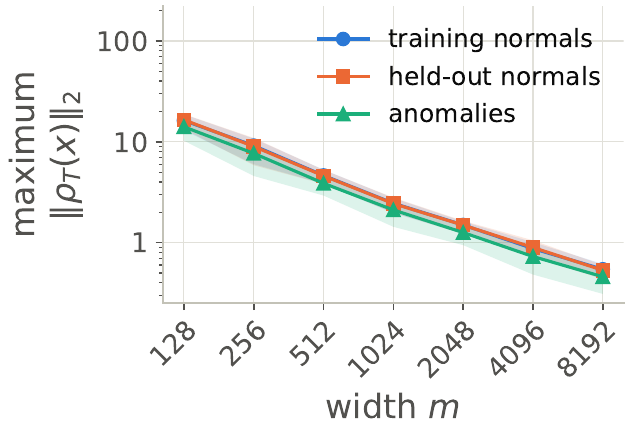}
        \caption{Maximum.}
    \end{subfigure}
    \caption{
    Scaling of the trajectory remainder with network width ($\lambda=0$, $T=200$k). The median, $95$th percentile, and maximum of $\|\rho_T(x)\|_2$ are shown for training normals, held-out normals, and anomalies, averaged over the ten anomaly-detection setups. Bands indicate the range across setups. The remainder decreases with width across all three groups, with empirical slopes around $-0.8$.
    }
    \label{fig:remainder-width}
\end{figure}

Figure~\ref{fig:remainder-width} further examines the dependence of the trajectory remainder on network width. Across training normals, held-out normals, and anomalies, the median, $95$th percentile, and maximum of $\|\rho_T(x)\|_2$ consistently decrease as $m$ increases, with empirical slopes around $-0.8$. For comparison, the finite-width term in the Gaussian-initialization bound scales as $m^{-1/6}$.

\providecommand{\norm}[1]{\lVert #1 \rVert_2}
\providecommand{\kbar}{\bar\kappa}
\providecommand{\clab}{\bar\kappa_{\mathrm{lab}}}
\providecommand{\stau}{\sqrt{\tau}}

\subsection{{Additional Experiments on MNIST and Fashion-MNIST}}
\label{app:extended}

Section~\ref{app:ext-tasks} covers all ten MNIST tasks and Fashion-MNIST. Section~\ref{app:ext-init} separates the effect of initialization from that of training and reports how often the sufficient detection conditions hold. Section~\ref{app:ext-groups} compares held-out normals and anomalies at the same initial distance. Section~\ref{app:ext-bound} evaluates the bound $E_T$ numerically. Section~\ref{app:ext-sad} relates anomaly supervision to gradient coupling. 

\paragraph{Protocol.}
All runs in this section use $\lambda=10^{-4}$ and the setup of Section~\ref{app:setup}. Fashion-MNIST uses the same protocol with its ten classes and widths $m\in\{128,512,2048,8192\}$, with three seeds for DOCC and one seed for Deep SAD. Deep SAD is trained with $\tilde n=50$ labeled anomalies, $\nu=100$ and $\lambda=10^{-4}$, from the same initialization and center as DOCC. The threshold $\tau$ is the $95$th percentile of the held-out normal scores, and an anomaly is \emph{missed} if its score does not exceed $\tau$.

We report results at two training steps. The \emph{final step} is $T=200$k. The \emph{Figure~\ref{fig:distance_before} step} of a run is the last recorded step before the first-order AUROC differs from the actual AUROC by more than $0.01$, as in Figure~\ref{fig:distance_before}. Each table and figure states which of the two steps it uses.

Distances $d_t(x)=\norm{\phi_{\W(t)}(x)-\cvec}$ are reported in units of each run's $\stau$, so that runs can be pooled. Initial-distance bins are the ten quantile bins of $d_0$ within each run, computed over held-out normals and anomalies together. Conditional AUROCs are within-bin AUROCs, weighted by the number of normal--anomaly pairs in the bin. Unless stated otherwise, numbers are mean $\pm$ std over the runs of a width, that is, $30$ runs ($10$ tasks $\times$ $3$ seeds), or $10$ runs for Deep SAD on Fashion-MNIST.

The coupling of an input to the training normals is measured by the kernel average $\kbar(x)=\frac1n\sum_{i=1}^n\kappa_L(\langle x,x_i\rangle)$, with $\kappa_L$ the kernel of Theorem~\ref{thm:gaussian-coupling}. It is computed directly from the inputs. Similarly, the coupling to the $\tilde n$ labeled anomalies $\tilde x_j$ is $\clab(x)=\frac1{\tilde n}\sum_{j}\kappa_L(\langle x,\tilde x_j\rangle)$.

\subsubsection{All Ten MNIST Tasks and Fashion-MNIST}
\label{app:ext-tasks}

The qualitative picture observed for digit~3 in Section~\ref{sec:experiments} holds across both datasets. Table~\ref{tab:ten-tasks} reports, for all ten tasks of MNIST and of Fashion-MNIST, the AUROC at initialization, of DOCC, of its first-order prediction and of Deep SAD at the Figure~\ref{fig:distance_before} step. It also reports the fraction of anomalies missed at a $5\%$ false-alarm rate, the fraction of anomalies missed by DOCC that Deep SAD recovers, and the fraction of anomalies detected by DOCC that Deep SAD loses.

First, DOCC improves on the initialization for every MNIST digit and for nine of the ten Fashion-MNIST classes, where the dress class stays within $0.01$ of its initialization at $m=8192$. Second, the first-order prediction stays within $0.01$ of DOCC up to a step that grows with the width ($2$k--$5$k steps at $m=128$ and $78$k--$200$k at $m=8192$ on both datasets). Third, Deep SAD recovers most of the anomalies missed by DOCC, increasingly so as the width grows, while losing at most a few percent of the anomalies detected by DOCC.

The tasks differ in difficulty. On MNIST, digit~1 is detected almost perfectly (AUROC $0.995$ at $m=8192$), whereas digits $2$, $5$ and $8$ are the hardest (AUROC $0.83$--$0.85$, with about $60\%$ of the anomalies missed). On Fashion-MNIST, sandal is the hardest class (AUROC $0.43$ at initialization and $0.70$ for DOCC), followed by shirt ($0.77$), while trouser, sneaker and ankle boot reach $0.96$--$0.98$.

\begin{table}[htbp]
\centering\small
\caption{Results on all ten tasks of MNIST (top, three seeds) and Fashion-MNIST (bottom, three seeds for DOCC and one seed for Deep SAD) with $\lambda=10^{-4}$, at each task's Figure~\ref{fig:distance_before} step. Mean $\pm$ std over the ten tasks, where the value of each task is first averaged over its seeds. The columns show the AUROC at initialization, of DOCC, of its first-order prediction and of Deep SAD, the fraction of anomalies missed at a $5\%$ false-alarm rate, and the fractions recovered and lost by Deep SAD relative to DOCC.}
\label{tab:ten-tasks}
\setlength{\tabcolsep}{4pt}
\resizebox{\linewidth}{!}{%
\begin{tabular}{rcccccccc}
\toprule
$m$ & init. & DOCC & predicted & Deep SAD & missed, DOCC & missed, Deep SAD & recovered & lost \\
\midrule
\multicolumn{9}{l}{\emph{MNIST}} \\
128 & $0.67 \pm 0.06$ & $0.78 \pm 0.08$ & $0.77 \pm 0.08$ & $0.84 \pm 0.06$ & $68 \pm 17\%$ & $56 \pm 18\%$ & $22 \pm 14\%$ & $4 \pm 2\%$ \\
512 & $0.71 \pm 0.07$ & $0.86 \pm 0.06$ & $0.85 \pm 0.06$ & $0.93 \pm 0.04$ & $54 \pm 20\%$ & $31 \pm 16\%$ & $52 \pm 21\%$ & $3 \pm 2\%$ \\
2048 & $0.72 \pm 0.07$ & $0.89 \pm 0.06$ & $0.88 \pm 0.06$ & $0.96 \pm 0.03$ & $44 \pm 19\%$ & $17 \pm 11\%$ & $70 \pm 17\%$ & $2 \pm 2\%$ \\
8192 & $0.72 \pm 0.05$ & $0.90 \pm 0.05$ & $0.89 \pm 0.05$ & $0.98 \pm 0.02$ & $43 \pm 18\%$ & $12 \pm 9\%$ & $78 \pm 15\%$ & $1 \pm 1\%$ \\
\midrule
\multicolumn{9}{l}{\emph{Fashion-MNIST}} \\
128 & $0.81 \pm 0.10$ & $0.84 \pm 0.10$ & $0.83 \pm 0.10$ & $0.91 \pm 0.05$ & $51 \pm 19\%$ & $32 \pm 16\%$ & $44 \pm 19\%$ & $3 \pm 2\%$ \\
512 & $0.83 \pm 0.12$ & $0.86 \pm 0.10$ & $0.85 \pm 0.10$ & $0.95 \pm 0.04$ & $45 \pm 20\%$ & $18 \pm 10\%$ & $65 \pm 14\%$ & $1 \pm 1\%$ \\
2048 & $0.83 \pm 0.11$ & $0.87 \pm 0.08$ & $0.87 \pm 0.08$ & $0.95 \pm 0.04$ & $43 \pm 20\%$ & $15 \pm 11\%$ & $68 \pm 18\%$ & $1 \pm 1\%$ \\
8192 & $0.81 \pm 0.14$ & $0.87 \pm 0.08$ & $0.86 \pm 0.08$ & $0.96 \pm 0.04$ & $46 \pm 22\%$ & $13 \pm 10\%$ & $72 \pm 15\%$ & $1 \pm 1\%$ \\
\bottomrule
\end{tabular}}
\end{table}

\subsubsection{Initialization Versus Training}
\label{app:ext-init}

\begin{figure}[!t]
\centering
\includegraphics[width=\linewidth]{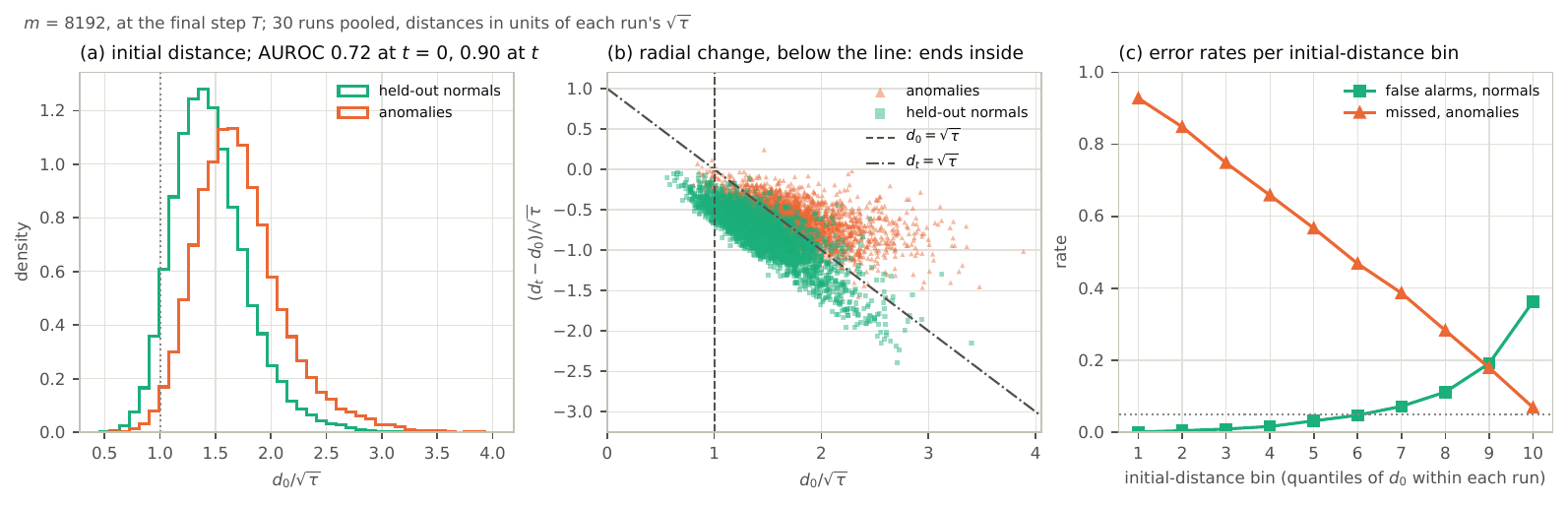}\\[2pt]
\includegraphics[width=\linewidth]{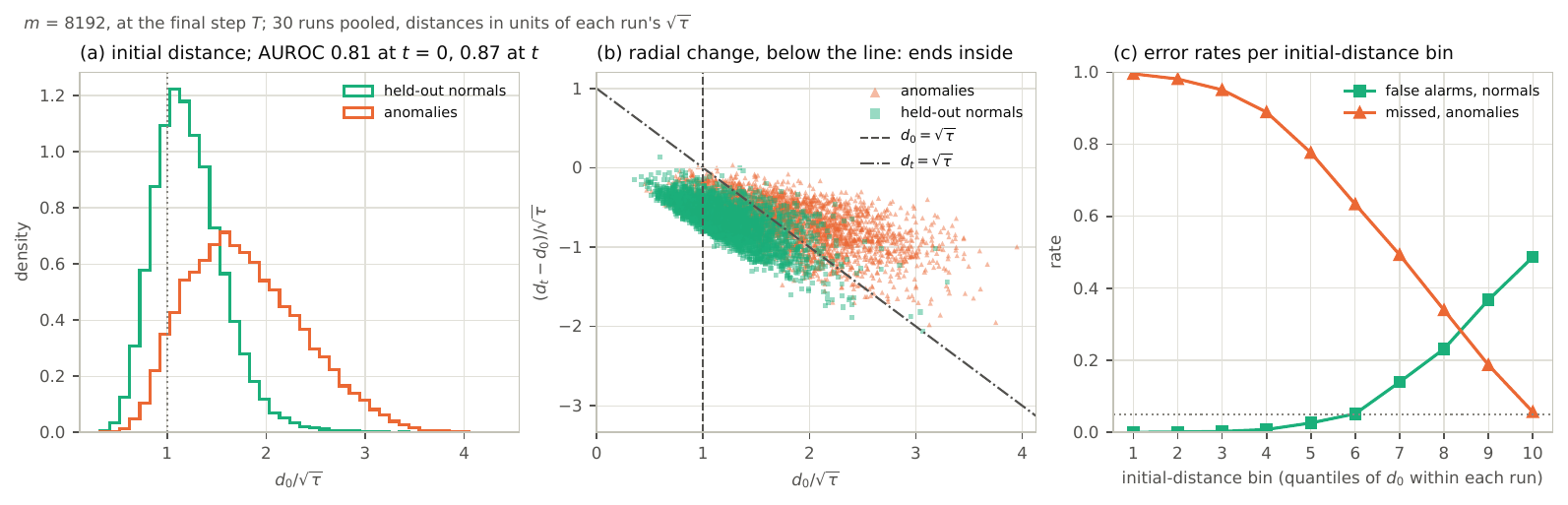}
\caption{Initialization versus training on MNIST (top) and Fashion-MNIST (bottom) at $m=8192$ and the final step $T$, pooled over ten tasks and three seeds. (a)~Distributions of the initial distance $d_0/\stau$ of held-out normals and anomalies, with the AUROC at initialization and at $T$. (b)~Radial change $d_T-d_0$ against $d_0$, in units of $\stau$. The lines mark $d_0=\stau$ and $d_T=\stau$, where $\tau$ is the threshold after training. (c)~Miss rate of the anomalies and false-alarm rate of the normals in each initial-distance bin.}
\label{fig:init-vs-training}
\end{figure}

Figure~\ref{fig:init-vs-training} separates the contributions of initialization and training to the separation between held-out normals and anomalies, at $m=8192$ and the final step. On MNIST, the initial separation is modest (AUROC $0.72$) and the two distributions of $d_0$ overlap heavily. Training raises the AUROC to $0.90$. On Fashion-MNIST, the initial separation is larger (AUROC $0.81$), and training raises it to $0.87$.

Table~\ref{tab:bins} quantifies the displacement and the error rates in each initial-distance bin on MNIST. At the same initial distance, held-out normals are pulled toward $\cvec$ more than anomalies in every bin. This holds in absolute terms ($-0.50$ versus $-0.28$ in units of $\stau$ in the nearest bin, and $-1.18$ versus $-0.84$ in the farthest) and relative to the initial distance, of which normals lose $47$--$56\%$ and anomalies $27$--$38\%$. The miss rate decreases from $93\%$ in the nearest bin to $7\%$ in the farthest, while the false-alarm rate increases from $0\%$ to $36\%$, which corresponds to the N3 case of Figure~\ref{fig:detvs.fail}. On Fashion-MNIST, normals lose $48$--$57\%$ of their initial distance and anomalies $35$--$41\%$, the miss rate decreases from $100\%$ to $6\%$, and the false-alarm rate increases from $0\%$ to $49\%$ over the bins.

\begin{table}[htbp]
\centering\small
\caption{Displacement and error rates in each initial-distance bin on MNIST at $m=8192$ and the final step $T$, pooled over the $30$ runs. The columns show the number of held-out normals and anomalies, the median $d_0$, the mean radial change $d_T-d_0$ of each group (both in units of $\stau$, negative values are toward $\cvec$), the mean relative change $(d_T-d_0)/d_0$, the false-alarm rate of the normals and the miss rate of the anomalies.}
\label{tab:bins}
\resizebox{\linewidth}{!}{%
\begin{tabular}{rrrrrrrrrr}
\toprule
bin & normals & anomalies & med.\ $d_0$ & \multicolumn{2}{c}{radial change} & \multicolumn{2}{c}{relative change} & false alarms & missed \\
\cmidrule(lr){5-6}\cmidrule(lr){7-8}
& & & & normals & anomalies & normals & anomalies & & \\
\midrule
1 & 4771 & 1172 & 1.04 & $-0.50$ & $-0.28$ & $-47\%$ & $-27\%$ & 0\% & 93\% \\
2 & 4269 & 1665 & 1.20 & $-0.65$ & $-0.38$ & $-52\%$ & $-31\%$ & 0\% & 85\% \\
3 & 3814 & 2120 & 1.30 & $-0.73$ & $-0.44$ & $-54\%$ & $-33\%$ & 1\% & 75\% \\
4 & 3402 & 2532 & 1.39 & $-0.80$ & $-0.49$ & $-55\%$ & $-34\%$ & 2\% & 66\% \\
5 & 3145 & 2789 & 1.47 & $-0.86$ & $-0.53$ & $-55\%$ & $-35\%$ & 3\% & 57\% \\
6 & 2762 & 3172 & 1.55 & $-0.92$ & $-0.57$ & $-56\%$ & $-35\%$ & 5\% & 47\% \\
7 & 2342 & 3592 & 1.64 & $-0.97$ & $-0.62$ & $-56\%$ & $-36\%$ & 7\% & 39\% \\
8 & 2039 & 3895 & 1.74 & $-1.03$ & $-0.66$ & $-56\%$ & $-37\%$ & 11\% & 28\% \\
9 & 1688 & 4246 & 1.87 & $-1.09$ & $-0.72$ & $-56\%$ & $-37\%$ & 19\% & 18\% \\
10 & 1126 & 4817 & 2.12 & $-1.18$ & $-0.84$ & $-55\%$ & $-38\%$ & 36\% & 7\% \\
\bottomrule
\end{tabular}}
\end{table}

\paragraph{Coverage of the sufficient conditions.}
We next examine how often the sufficient conditions for detection hold. Since $E_T$ contains unspecified absolute constants (see Section~\ref{app:ext-bound}), we use an empirical diagnostic in which $E_T$ is replaced by the measured remainder $\norm{\rho_T(x)}$, the quantity that $E_T$ bounds. Table~\ref{tab:coverage} reports the fraction of test anomalies that satisfy the direction-free condition of Theorem~\ref{thm:detection}, $d_0-\norm{u_T(x)}-\norm{\rho_T(x)}>\stau$, and the direction-aware condition of Corollary~\ref{cor:detection-direction}, $\norm{\phi_{\W(0)}(x)+u_T(x)-\cvec}-\norm{\rho_T(x)}>\stau$.

Retaining the direction of $u_T(x)$ makes a substantial difference. On MNIST at the final step and $m=8192$, the direction-free condition is satisfied by only $3\%$ of the anomalies. The triangle inequality treats the displacement as if it pointed straight toward $\cvec$, whereas the measured displacement of the anomalies is only partially center-directed (Figure~\ref{fig:groups}(b)). The direction-aware condition is satisfied by $2\%$, $5\%$, $19\%$ and $31\%$ of all anomalies at $m=128$, $512$, $2048$ and $8192$, which at $m=8192$ corresponds to $49\%$ of the detected anomalies. On Fashion-MNIST at $m=8192$, the two conditions are satisfied by $7\%$ and $33\%$ of the anomalies, the latter corresponding to $56\%$ of the detected ones. The coverage at the final step increases with the width, in line with the decrease of the measured remainder (Table~\ref{tab:bound}).

\begin{table}[htbp]
\centering\small
\caption{Empirical coverage of the sufficient conditions, with the measured $\norm{\rho_T}$ in place of $E_T$, on MNIST (top) and Fashion-MNIST (bottom). The columns show the fraction of anomalies missed, and the fraction of test anomalies satisfying the direction-free (triangle) condition of Theorem~\ref{thm:detection} and the direction-aware condition of Corollary~\ref{cor:detection-direction}, over all anomalies and among the detected ones. Results are given at the final step and at the Figure~\ref{fig:distance_before} step. Mean $\pm$ std over the $30$ runs of each width.}
\label{tab:coverage}
\setlength{\tabcolsep}{3pt}
\resizebox{\linewidth}{!}{%
\begin{tabular}{llccccc}
\toprule
\multicolumn{7}{l}{\emph{MNIST}} \\
step & $m$ & missed & triangle & direction & triangle, of detected & direction, of detected \\
\midrule
final $T$ & 128 & $50 \pm 19\%$ & $0 \pm 0\%$ & $2 \pm 6\%$ & $0 \pm 0\%$ & $3 \pm 6\%$ \\
 & 512 & $43 \pm 19\%$ & $0 \pm 1\%$ & $5 \pm 11\%$ & $0 \pm 1\%$ & $6 \pm 11\%$ \\
 & 2048 & $40 \pm 19\%$ & $1 \pm 4\%$ & $19 \pm 19\%$ & $2 \pm 4\%$ & $27 \pm 18\%$ \\
 & 8192 & $41 \pm 18\%$ & $3 \pm 7\%$ & $31 \pm 21\%$ & $4 \pm 7\%$ & $49 \pm 17\%$ \\
Figure~\ref{fig:distance_before} & 128 & $68 \pm 18\%$ & $11 \pm 10\%$ & $20 \pm 16\%$ & $30 \pm 14\%$ & $57 \pm 16\%$ \\
 & 512 & $54 \pm 21\%$ & $10 \pm 12\%$ & $27 \pm 20\%$ & $18 \pm 11\%$ & $54 \pm 13\%$ \\
 & 2048 & $44 \pm 19\%$ & $8 \pm 7\%$ & $37 \pm 18\%$ & $12 \pm 7\%$ & $64 \pm 9\%$ \\
 & 8192 & $43 \pm 18\%$ & $5 \pm 6\%$ & $38 \pm 19\%$ & $7 \pm 6\%$ & $63 \pm 12\%$ \\
\midrule
\multicolumn{7}{l}{\emph{Fashion-MNIST}} \\
final $T$ & 128 & $46 \pm 23\%$ & $0 \pm 0\%$ & $7 \pm 6\%$ & $0 \pm 0\%$ & $12 \pm 10\%$ \\
 & 512 & $43 \pm 21\%$ & $0 \pm 1\%$ & $10 \pm 9\%$ & $0 \pm 1\%$ & $15 \pm 11\%$ \\
 & 2048 & $42 \pm 20\%$ & $6 \pm 7\%$ & $28 \pm 20\%$ & $8 \pm 8\%$ & $44 \pm 18\%$ \\
 & 8192 & $45 \pm 22\%$ & $7 \pm 6\%$ & $33 \pm 20\%$ & $11 \pm 7\%$ & $56 \pm 15\%$ \\
Figure~\ref{fig:distance_before} & 128 & $51 \pm 20\%$ & $26 \pm 14\%$ & $37 \pm 17\%$ & $50 \pm 20\%$ & $71 \pm 19\%$ \\
 & 512 & $45 \pm 20\%$ & $20 \pm 12\%$ & $38 \pm 18\%$ & $33 \pm 15\%$ & $66 \pm 15\%$ \\
 & 2048 & $43 \pm 20\%$ & $19 \pm 12\%$ & $42 \pm 20\%$ & $30 \pm 15\%$ & $70 \pm 13\%$ \\
 & 8192 & $46 \pm 22\%$ & $12 \pm 10\%$ & $38 \pm 20\%$ & $19 \pm 12\%$ & $67 \pm 15\%$ \\
\bottomrule
\end{tabular}}
\end{table}

\subsubsection{Normals Versus Anomalies at Equal Initial Distance}
\label{app:ext-groups}

\begin{figure}[htbp]
\centering
\includegraphics[width=\linewidth]{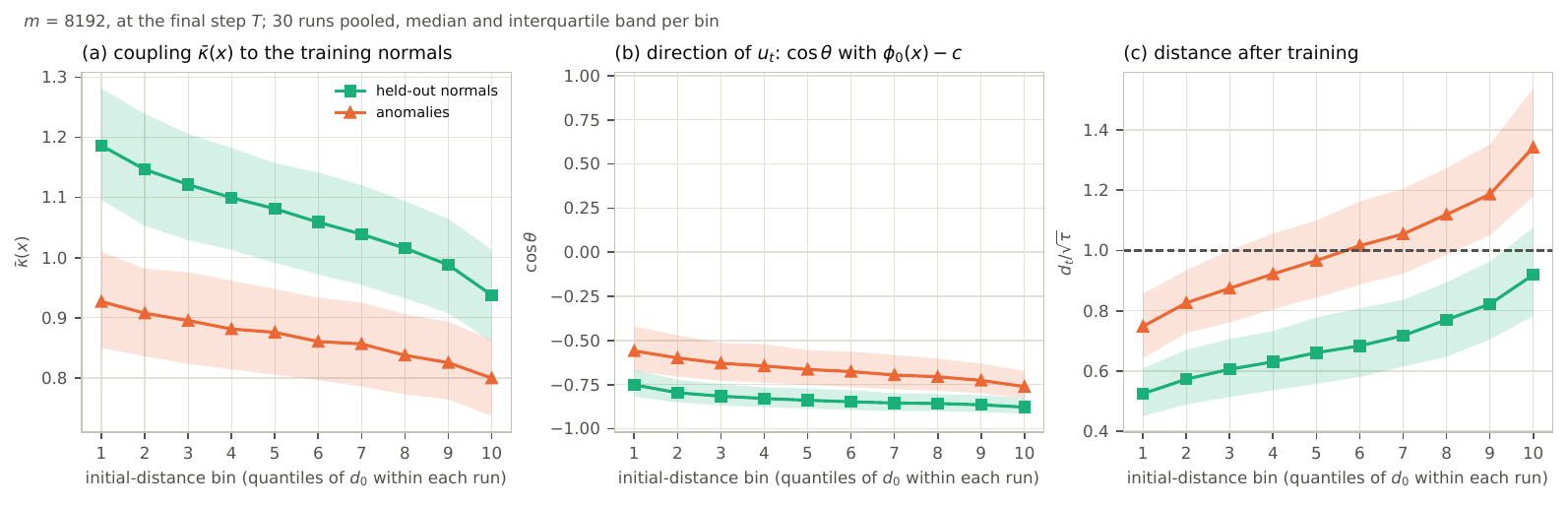}\\[2pt]
\includegraphics[width=\linewidth]{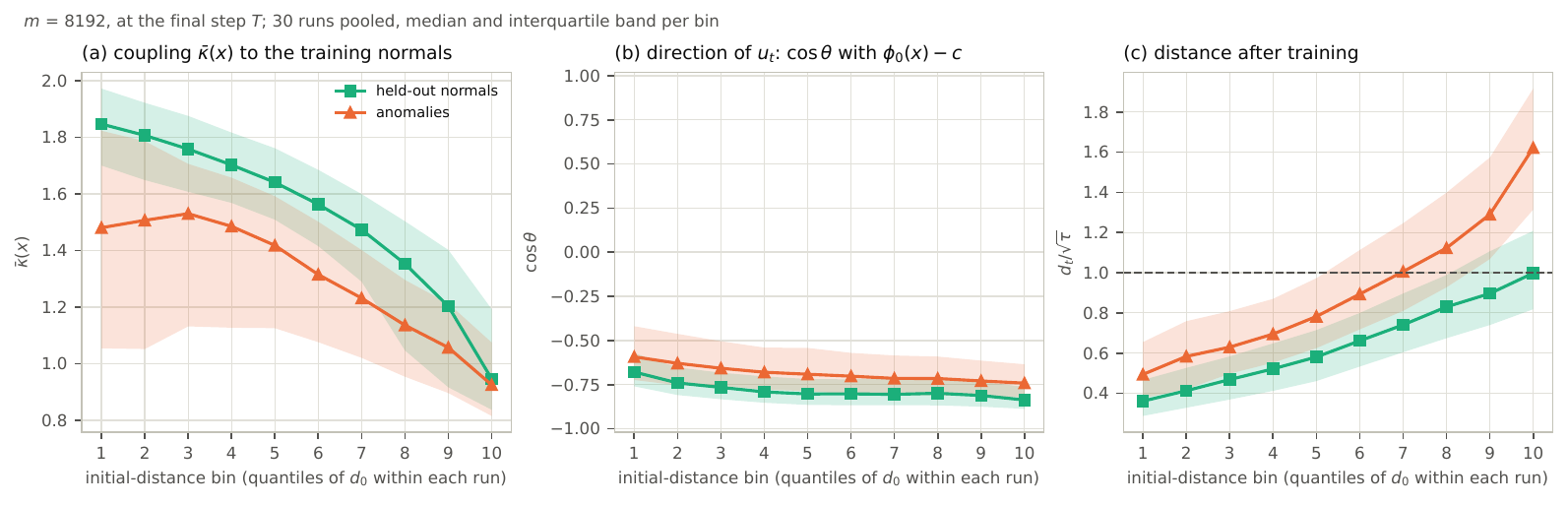}
\caption{Held-out normals and anomalies at the same initial distance on MNIST (top) and Fashion-MNIST (bottom) at $m=8192$ and the final step $T$, pooled over $30$ runs. Each panel shows the median and interquartile band in each initial-distance bin. (a)~Coupling $\kbar(x)$ to the training normals. (b)~$\cos\theta$ between $u_T(x)$ and $\phi_{\W(0)}(x)-\cvec$, where $-1$ means straight toward $\cvec$. (c)~Final distance $d_T/\stau$.}
\label{fig:groups}
\end{figure}

\begin{figure}[htbp]
\centering
\includegraphics[width=0.9\linewidth]{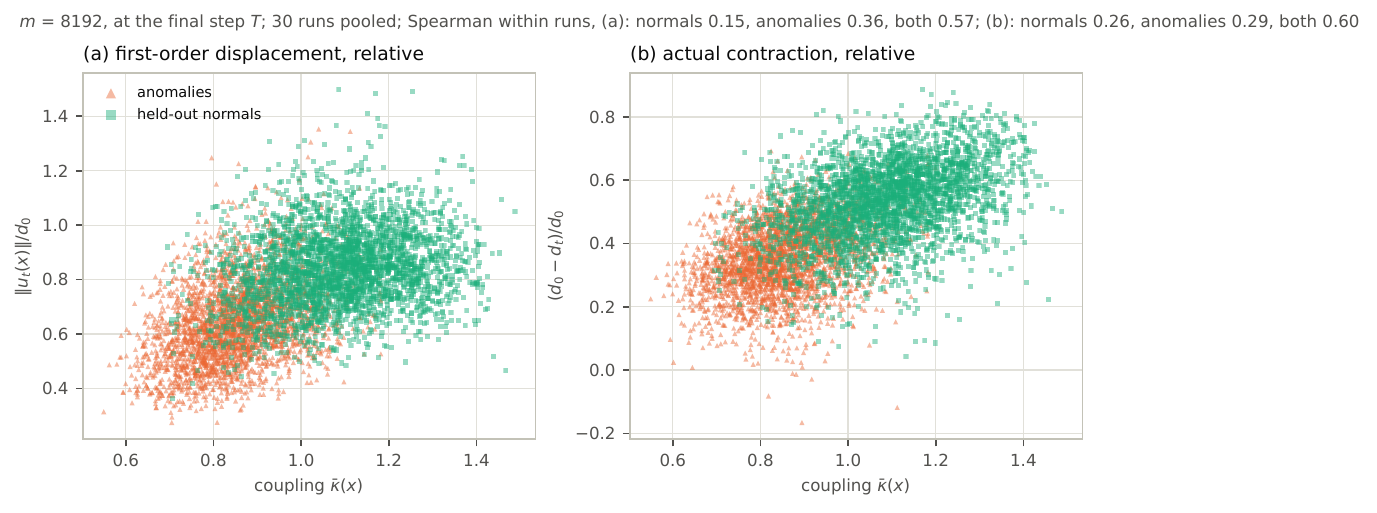}
\caption{Relative pull against the coupling to the training normals on MNIST at $m=8192$ and the final step $T$, pooled over $30$ runs. (a)~Relative first-order displacement $\norm{u_T(x)}/d_0$ and (b)~relative contraction $(d_0-d_T)/d_0$ against $\kbar(x)$, for held-out normals and anomalies. Both groups follow a common trend, with anomalies at its low-coupling end.}
\label{fig:coupling}
\end{figure}

At the same initial distance, anomalies are more weakly coupled to the training normals, are displaced less toward the center, and end farther from it. Figure~\ref{fig:groups} compares held-out normals and anomalies within initial-distance bins, and Table~\ref{tab:conditional} reports the AUROC of each quantity, with anomalies as the positive class, marginally and conditionally on the initial-distance bin, on the coupling bin, and on both. The initial distance serves as a control. Its conditional AUROC is close to $0.5$, which shows that the binning largely controls for it. We make three observations.

(i)~\emph{Coupling.} Anomalies are much more weakly coupled to the training normals than held-out normals. The AUROC of $\kbar(x)$ is $0.10$ on MNIST and $0.12$ on Fashion-MNIST, which means that an anomaly has a larger coupling than a held-out normal in only about $10\%$ of the pairs. This difference persists at the same initial distance (conditional AUROC $0.12$ and $0.21$). On MNIST the gap is similar in every bin, while on Fashion-MNIST it narrows in the farthest bins (Figure~\ref{fig:groups}(a)). Since $\kbar(x)$ depends only on the inputs, it is the same at every width.

(ii)~\emph{Direction.} The displacement of the anomalies is less center-directed. On MNIST, the conditional AUROC of $\cos\theta$ is $0.85$ for $u_T(x)$ and $0.86$ for the actual displacement $\phi_{\W(T)}(x)-\phi_{\W(0)}(x)$. On Fashion-MNIST, the corresponding values are $0.70$ and $0.76$.

(iii)~\emph{Final distance.} The final distance still separates the two groups at the same initial distance. Its conditional AUROC is $0.89$ on MNIST, compared with $0.90$ marginally, and $0.76$ on Fashion-MNIST, compared with $0.87$ marginally, where the initial distance already separates the groups more. Hence, the separation after training is not explained by the initial distance alone.

\begin{table}[htbp]
\centering\small
\caption{AUROC of each quantity, with anomalies as the positive class, at $m=8192$ and the final step $T$. Values below $0.5$ for $\kbar(x)$ mean that anomalies are more weakly coupled. The columns show the marginal AUROC and the AUROC conditional on the initial-distance bin ($10$ quantile bins per run), on the coupling bin, and on both ($10\times10$ cells per run). Mean over the $30$ runs of each dataset (std up to $0.10$ on MNIST and $0.14$ on Fashion-MNIST). The conditional AUROC of $d_0$ is close to $0.5$, which shows that the bins control for it. The conditional AUROC of $\kbar(x)$ in its own bins shows how far the coupling can be controlled for, since the couplings of the two groups barely overlap.}
\label{tab:conditional}
\resizebox{\linewidth}{!}{%
\begin{tabular}{lcccc@{\hspace{2em}}cccc}
\toprule
& \multicolumn{4}{c}{MNIST} & \multicolumn{4}{c}{Fashion-MNIST} \\
\cmidrule(lr){2-5}\cmidrule(lr){6-9}
quantity & marginal & $\mid d_0$ bin & $\mid \kbar(x)$ bin & $\mid$ both & marginal & $\mid d_0$ bin & $\mid \kbar(x)$ bin & $\mid$ both \\
\midrule
$d_0$ (control) & 0.72 & 0.53 & 0.49 & 0.49 & 0.81 & 0.55 & 0.49 & 0.51 \\
coupling $\kbar(x)$ & 0.10 & 0.12 & 0.42 & 0.41 & 0.12 & 0.21 & 0.41 & 0.41 \\
$\cos\theta$ of $u_T(x)$ & 0.78 & 0.85 & 0.72 & 0.74 & 0.61 & 0.70 & 0.59 & 0.60 \\
$\cos\theta$ of $\phi_{\W(T)}(x)-\phi_{\W(0)}(x)$ & 0.79 & 0.86 & 0.70 & 0.73 & 0.75 & 0.76 & 0.61 & 0.62 \\
final distance $d_T$ & 0.90 & 0.89 & 0.75 & 0.78 & 0.87 & 0.76 & 0.61 & 0.62 \\
\bottomrule
\end{tabular}}
\end{table}

\paragraph{The coupling is associated with the relative pull.}
Since $\cvec$ is the mean initial output of the training normals, an input that is similar to them starts close to $\cvec$. Accordingly, $\kbar(x)$ and $d_0$ are negatively correlated, with Spearman's $\rho$ within runs of about $-0.5$ for normals and $-0.3$ for anomalies on MNIST, and about $-0.7$ for both on Fashion-MNIST. The absolute displacement is therefore smaller for strongly coupled inputs, and the pull should be measured relative to the initial distance.

Figure~\ref{fig:coupling} plots $\norm{u_T(x)}/d_0$ and $(d_0-d_T)/d_0$ against $\kbar(x)$. The fraction of the initial distance that training removes increases with the coupling. Both groups follow a common trend, with anomalies at its low-coupling end. Over both groups together, Spearman's $\rho$ within runs is $0.57$ for the first-order displacement and $0.60$ for the actual contraction on MNIST at $m=8192$, and $0.63$ for both on Fashion-MNIST.

Finally, conditioning the final-distance AUROC on both the initial-distance bin and the coupling bin (last column of Table~\ref{tab:conditional}) lowers it from $0.89$ to $0.78$ on MNIST and from $0.76$ to $0.62$ on Fashion-MNIST. Thus, the coupling accounts for a substantial part, though not all, of the separation that remains after controlling for the initial distance. This control is necessarily partial, since the couplings of the two groups barely overlap: within a cell, anomalies are still more weakly coupled (AUROC $0.41$). The remaining separation is consistent with the difference in the direction of $u_T(x)$ between the two groups, which persists at the same coupling and initial distance (Table~\ref{tab:conditional}).

\subsubsection{Numerical Instantiation of $E_T$}
\label{app:ext-bound}

The bound $E_T$ gives the correct qualitative dependence on the width, but is highly conservative in magnitude. To show this, we evaluate $E_T$ in the explicit form of Proposition~\ref{prop:gaussian-error},
\[
E_T=\varepsilon_{\mathrm{lin}}(R_T)R_T+4\eta T\,G_0\,\varepsilon_{\mathrm{grad}}(R_T)\sqrt{\mathcal L_0}+\eta\lambda T\,G_0(M_0+R_T),
\qquad R_T=\sqrt{8\eta T\mathcal L_0},
\]
using the bounds of Proposition~\ref{prop:relu-local} on $M_0$, $G_0$, $\varepsilon_{\mathrm{grad}}$ and $\varepsilon_{\mathrm{lin}}$ with every hidden constant set to $1$, and with $\mathcal L_0=\mathcal L_n(\W(0))$ measured in each run. The three terms correspond to the three parts of the remainder that we record for each held-out input: the local nonlinearity $\norm{\phi_{\W(T)}(x)-\phi_{\W(0)}(x)-J_0(x)\Delta\W}$, the Jacobian drift, and the weight-decay displacement $\norm{J_0(x)w_T}$. Their sum is $\rho_T(x)$.

Table~\ref{tab:bound} compares the measured quantities with the bound at the final step. With the hidden constants set to $1$, $E_T$ is $10^7$--$10^8$ times the measured median $\norm{\rho_T}$ on both datasets. The drift term accounts for more than $99\%$ of $E_T$, since it grows as $(\eta T)^{7/6}$ with $\eta T=400$ and carries the factor $sL^{17/3}$. Consequently, the sufficient conditions with this value of $E_T$ are satisfied by $0\%$ of the anomalies at every width, both at the final step and at the Figure~\ref{fig:distance_before} step.

The dependence on the width, in contrast, is qualitatively as predicted. The measured remainder decreases as $m^{-0.69}$ on MNIST and $m^{-0.64}$ on Fashion-MNIST, with $m^{-0.57}$ and $m^{-0.54}$ for the nonlinearity part and $m^{-0.91}$ and $m^{-0.84}$ for the drift part. These exponents are least-squares slopes of the logarithm of the mean over runs against $\log m$. The bound scales as $m^{-1/6}\sqrt{\log m}$, whose fitted slope over the same widths is about $-0.09$. The slopes of the measured remainder are smaller in magnitude than the slope of about $-0.8$ in Figure~\ref{fig:remainder-width}, which is obtained with $\lambda=0$. This is consistent with the weight-decay part of the remainder, which is absent at $\lambda=0$ and does not decrease with the width.

The weight-decay part of the measured remainder is nearly constant in $m$, whereas the corresponding term of $E_T$ grows linearly in $m$. The reason is that $M_0\lesssim\sqrt L\,m$ bounds the norm of the initial weights, whose effect on the output is scaled down by the $\sqrt{2/m}$ factors in the network. This is where the weight-decay term of the bound is loose. For these reasons, the coverage of the sufficient conditions in Table~\ref{tab:coverage} is reported with the measured remainder.

\begin{table}[htbp]
\centering\small
\caption{Measured remainder and its parts (median over the held-out inputs) against the terms of $E_T$ with hidden constants set to $1$, on MNIST (top) and Fashion-MNIST (bottom) at the final step $T$. All quantities are in units of $\stau$ and averaged over the $30$ runs of each width. The last columns show the ratio of $E_T$ to the measured median, and the fraction of test anomalies satisfying the sufficient condition with $E_T$ (identical for the direction-free and the direction-aware form) and, for reference, with the measured $\norm{\rho_T}$ in its place (direction-aware form).}
\label{tab:bound}
\setlength{\tabcolsep}{3.5pt}
\resizebox{\linewidth}{!}{%
\begin{tabular}{rrrrrrrrrrr}
\toprule
& \multicolumn{4}{c}{measured, median} & \multicolumn{3}{c}{terms of $E_T$} & & \multicolumn{2}{c}{condition satisfied} \\
\cmidrule(lr){2-5}\cmidrule(lr){6-8}\cmidrule(lr){10-11}
$m$ & $\norm{\rho_T}$ & nonlin. & drift & w.\ decay & $E_T^{\mathrm{nl}}$ & $E_T^{\mathrm{drift}}$ & $E_T^{\mathrm{wd}}$ & $E_T / \norm{\rho_T}$ & with $E_T$ & with $\norm{\rho_T}$ \\
\midrule
\multicolumn{11}{l}{\emph{MNIST}} \\
128 & 11.82 & 2.92 & 13.13 & 0.721 & $3.2\cdot10^{5}$ & $1.1\cdot10^{8}$ & 359 & $9.6\cdot10^{6}$ & $0 \pm 0\%$ & $2 \pm 6\%$ \\
256 & 5.78 & 2.02 & 6.47 & 0.517 & $2.6\cdot10^{5}$ & $8.8\cdot10^{7}$ & 540 & $1.6\cdot10^{7}$ & $0 \pm 0\%$ & $1 \pm 4\%$ \\
512 & 2.44 & 1.06 & 2.56 & 0.463 & $2.0\cdot10^{5}$ & $6.9\cdot10^{7}$ & 827 & $2.9\cdot10^{7}$ & $0 \pm 0\%$ & $5 \pm 11\%$ \\
1024 & 1.15 & 0.61 & 1.12 & 0.382 & $1.7\cdot10^{5}$ & $5.7\cdot10^{7}$ & 1374 & $5.0\cdot10^{7}$ & $0 \pm 0\%$ & $11 \pm 19\%$ \\
2048 & 0.68 & 0.36 & 0.56 & 0.342 & $1.5\cdot10^{5}$ & $4.9\cdot10^{7}$ & 2474 & $7.4\cdot10^{7}$ & $0 \pm 0\%$ & $19 \pm 19\%$ \\
4096 & 0.49 & 0.23 & 0.30 & 0.363 & $1.3\cdot10^{5}$ & $4.4\cdot10^{7}$ & 4666 & $9.1\cdot10^{7}$ & $0 \pm 0\%$ & $25 \pm 23\%$ \\
8192 & 0.39 & 0.16 & 0.17 & 0.335 & $1.2\cdot10^{5}$ & $4.0\cdot10^{7}$ & 8960 & $1.0\cdot10^{8}$ & $0 \pm 0\%$ & $31 \pm 21\%$ \\
\midrule
\multicolumn{11}{l}{\emph{Fashion-MNIST}} \\
128 & 12.37 & 3.03 & 13.45 & 0.808 & $2.4\cdot10^{5}$ & $8.2\cdot10^{7}$ & 369 & $6.8\cdot10^{6}$ & $0 \pm 0\%$ & $7 \pm 6\%$ \\
512 & 2.84 & 1.18 & 3.01 & 0.556 & $1.6\cdot10^{5}$ & $5.3\cdot10^{7}$ & 897 & $1.9\cdot10^{7}$ & $0 \pm 0\%$ & $10 \pm 9\%$ \\
2048 & 0.88 & 0.43 & 0.74 & 0.396 & $1.2\cdot10^{5}$ & $3.9\cdot10^{7}$ & 2767 & $4.7\cdot10^{7}$ & $0 \pm 0\%$ & $28 \pm 20\%$ \\
8192 & 0.47 & 0.18 & 0.23 & 0.376 & $9.0\cdot10^{4}$ & $3.1\cdot10^{7}$ & $1.0\cdot10^{4}$ & $6.7\cdot10^{7}$ & $0 \pm 0\%$ & $33 \pm 20\%$ \\
\bottomrule
\end{tabular}}
\end{table}

\subsubsection{Anomaly Supervision and Gradient Coupling}
\label{app:ext-sad}

\begin{figure}[htbp]
\centering
\includegraphics[width=\linewidth]{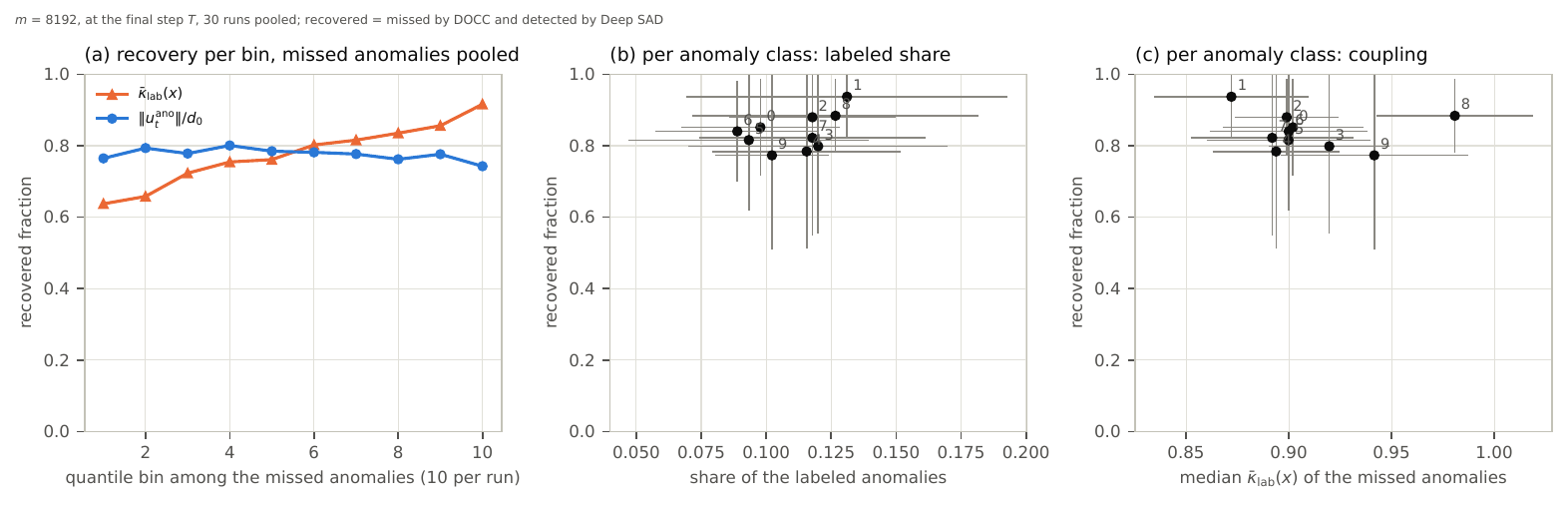}
\caption{Deep SAD recovery against the coupling to the labeled anomalies on MNIST at $m=8192$ and the final step $T$, pooled over $30$ runs, with the uniform labeled set. (a)~Recovery rate in each decile (within each run) of $\clab(x)$ and of the norm of the labeled-anomaly part of $u_T(x)$ relative to $d_0$, among the anomalies missed by DOCC. (b)~Recovery rate of each anomaly class against its share of the labeled anomalies (bars show the std over the runs). Since the labeled set is drawn uniformly from the training anomalies, the shares are nearly equal. (c)~Recovery rate of each anomaly class against its median $\clab(x)$ among the missed anomalies.}
\label{fig:recovery}
\end{figure}

Lemma~\ref{lem:corrct} predicts that the outward displacement generated by the labeled anomalies is transferred to an unseen anomaly through its coupling to them. To test this, we pair each Deep SAD run with the DOCC run that shares its initialization, center and held-out inputs. We split the anomalies missed by DOCC at a $5\%$ false-alarm rate into those that Deep SAD \emph{recovers}, that is, detects at its own threshold, and those that remain missed. We then ask whether the recovered anomalies are more strongly coupled to the labeled anomalies. This is measured by the AUROC of $\clab(x)$ for recovered versus still missed anomalies, where $0.5$ means no separation. Table~\ref{tab:recovery} reports this AUROC at the final step, together with two controls, namely the AUROC of $\clab$ within quantile bins of $d_0$ and within quantile bins of $\kbar(x)$. Figure~\ref{fig:recovery} shows the recovery rate in each decile of $\clab$.

Deep SAD recovers $81$--$83\%$ of the missed anomalies on MNIST and $71$--$75\%$ on Fashion-MNIST across widths, while losing at most $4\%$ of the anomalies detected by DOCC. The recovered anomalies are more strongly coupled to the labeled ones. The AUROC of $\clab$ is $0.67$--$0.71$ on MNIST and $0.59$--$0.62$ on Fashion-MNIST, and the recovery rate increases monotonically over the deciles of $\clab$, from $0.63$ to $0.92$ on MNIST at $m=8192$.

The effect is clearer at a comparable coupling to the training normals. Within bins of $\kbar(x)$, the AUROC of $\clab$ is $0.81$--$0.86$ on MNIST and $0.77$--$0.81$ on Fashion-MNIST. The reason is that $\kbar(x)$ acts in the opposite direction. Anomalies that are strongly coupled to the training normals tend to remain missed (the AUROC of $\kbar(x)$ is $0.28$--$0.32$ on MNIST and $0.13$ on Fashion-MNIST), and $\kbar(x)$ and $\clab(x)$ share a component that depends on the overall intensity of the image. On Fashion-MNIST, this lowers the unconditional AUROC for the three upper-body classes (pullover, coat and shirt), for each of which the anomalies include the other two.

The coupling is also associated with the realized outward push. Among the missed anomalies, Spearman's $\rho$ between $\clab$ and $(d_T^{\mathrm{SAD}}-d_T^{\mathrm{DOCC}})/d_0$ is $0.43$--$0.45$ on MNIST. In contrast, with the uniform labeled set, the norm of the labeled-anomaly part of $u_T(x)$ alone does not predict the recovery (AUROC $0.47$--$0.56$ on MNIST and $0.27$--$0.36$ on Fashion-MNIST). As for $u_T(x)$ in Corollary~\ref{cor:detection-direction}, its direction relative to $\phi_{\W(0)}(x)-\cvec$ matters.

\begin{table}[htbp]
\centering\small
\caption{Deep SAD against DOCC at the final step $T$ on MNIST (top) and Fashion-MNIST (bottom). Mean $\pm$ std over the runs of each width ($30$ on MNIST, $10$ on Fashion-MNIST). The columns show the fraction of anomalies missed by DOCC, the fraction of them that Deep SAD recovers, and the fraction of anomalies detected by DOCC that Deep SAD loses. The last three columns show, among the missed anomalies, the AUROC of the coupling $\clab(x)$ to the labeled anomalies for recovered versus still missed anomalies, unconditionally and within five quantile bins of $d_0$ and of $\kbar(x)$.}
\label{tab:recovery}
\resizebox{\linewidth}{!}{%
\begin{tabular}{rrrrrrr}
\toprule
$m$ & missed & recovered & lost & AUROC $\clab$ & $\clab$ given $d_0$ & $\clab$ given $\kbar(x)$ \\
\midrule
\multicolumn{7}{l}{\emph{MNIST}} \\
128 & $50 \pm 19\%$ & $83 \pm 8\%$ & $4 \pm 3\%$ & $0.69 \pm 0.13$ & $0.70 \pm 0.12$ & $0.84 \pm 0.08$ \\
256 & $46 \pm 19\%$ & $83 \pm 10\%$ & $3 \pm 2\%$ & $0.71 \pm 0.12$ & $0.72 \pm 0.12$ & $0.86 \pm 0.06$ \\
512 & $43 \pm 19\%$ & $83 \pm 10\%$ & $3 \pm 2\%$ & $0.67 \pm 0.11$ & $0.67 \pm 0.12$ & $0.81 \pm 0.17$ \\
1024 & $41 \pm 19\%$ & $81 \pm 12\%$ & $1 \pm 1\%$ & $0.68 \pm 0.12$ & $0.68 \pm 0.12$ & $0.84 \pm 0.08$ \\
2048 & $40 \pm 19\%$ & $82 \pm 12\%$ & $1 \pm 1\%$ & $0.67 \pm 0.11$ & $0.69 \pm 0.11$ & $0.84 \pm 0.06$ \\
4096 & $41 \pm 19\%$ & $81 \pm 12\%$ & $2 \pm 1\%$ & $0.68 \pm 0.13$ & $0.70 \pm 0.12$ & $0.84 \pm 0.08$ \\
8192 & $41 \pm 18\%$ & $81 \pm 13\%$ & $1 \pm 1\%$ & $0.70 \pm 0.13$ & $0.70 \pm 0.13$ & $0.85 \pm 0.08$ \\
\midrule
\multicolumn{7}{l}{\emph{Fashion-MNIST}} \\
128 & $48 \pm 22\%$ & $75 \pm 17\%$ & $1 \pm 1\%$ & $0.61 \pm 0.25$ & $0.65 \pm 0.21$ & $0.77 \pm 0.10$ \\
512 & $44 \pm 21\%$ & $73 \pm 16\%$ & $1 \pm 1\%$ & $0.62 \pm 0.26$ & $0.69 \pm 0.17$ & $0.81 \pm 0.10$ \\
2048 & $43 \pm 20\%$ & $71 \pm 18\%$ & $1 \pm 1\%$ & $0.61 \pm 0.25$ & $0.66 \pm 0.18$ & $0.81 \pm 0.09$ \\
8192 & $45 \pm 21\%$ & $72 \pm 15\%$ & $1 \pm 1\%$ & $0.59 \pm 0.27$ & $0.64 \pm 0.23$ & $0.79 \pm 0.10$ \\
\bottomrule
\end{tabular}}
\end{table}

\begin{figure}[htbp]
\centering\color{blue}
\includegraphics[width=\linewidth]{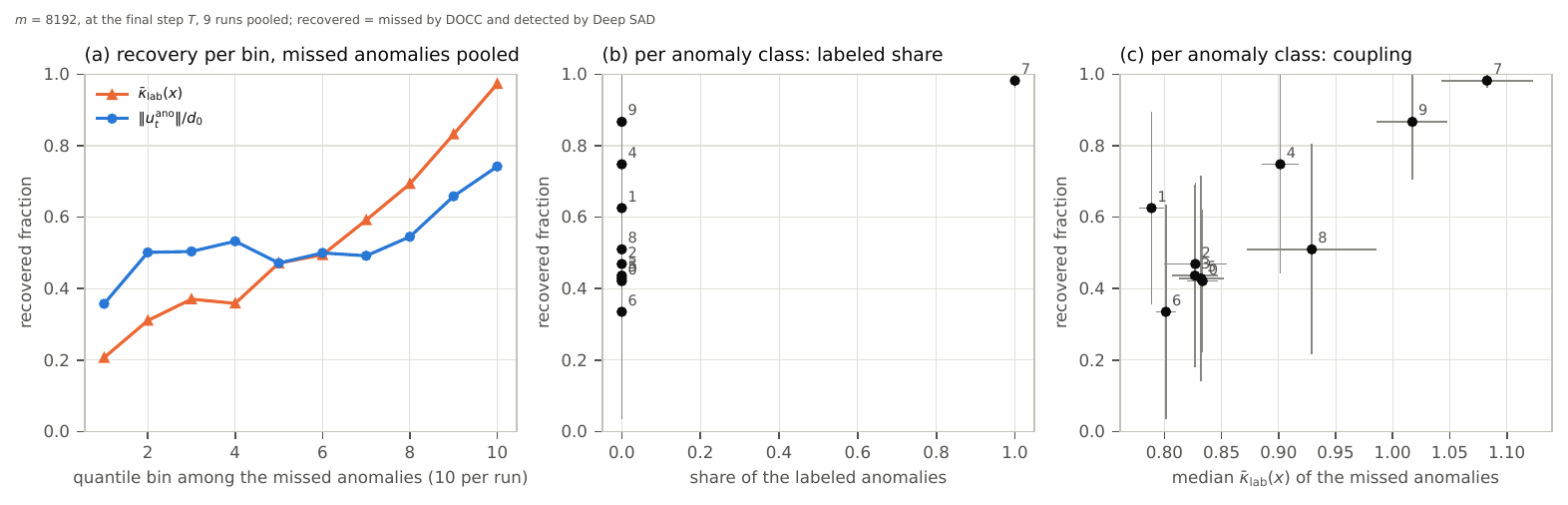}
\caption{Same as Figure~\ref{fig:recovery}, with all labeled anomalies drawn from digit~7 (MNIST, $m=8192$, final step $T$, pooled over nine runs). (a)~The recovery rate increases from $0.20$ to $0.97$ over the deciles of $\clab(x)$. (b)~Digit~7 holds the whole labeled share and is recovered at $98\%$. (c)~The recovery of the other classes tends to increase with their coupling to the labeled 7s.}
\label{fig:single-class}
\end{figure}

\paragraph{Labeled anomalies from a single class.}
As a more direct test, we draw all $\tilde n=50$ labeled anomalies from a single anomaly class. We run Deep SAD on MNIST with digit~7 as the only labeled class, on the nine tasks whose normal class is not~7 ($m\in\{128,512,2048,8192\}$, seed~0). Each run is paired with the same DOCC run as the corresponding run with the uniform labeled set, so that the two labeled sets are compared on identical runs. Table~\ref{tab:single-class} and Figure~\ref{fig:single-class} report the results at $m=8192$.

With the labeled set from digit~7, Deep SAD recovers $98\%$ of the missed 7s, compared with $70\%$ under the uniform labeled set, but only $47\%$ of the missed anomalies of the other classes, compared with $79\%$. Across the other classes, the recovery is positively associated with their coupling to the labeled 7s. For example, digit~9, which has the largest median $\clab$ after digit~7, is recovered at $78\%$, whereas digit~6, which has one of the smallest, is recovered at $22\%$. Across the classes within a run, the rank correlation between the recovery rate and the median $\clab$ of the class is $0.52$--$0.56$ over the widths, compared with $0.30$--$0.48$ under the uniform labeled set. For individual inputs, the AUROC of $\clab$ among the missed anomalies increases to $0.76$--$0.82$ ($0.88$--$0.91$ within bins of $\kbar(x)$), and the recovery rate increases from $0.20$ in the lowest decile of $\clab$ to $0.97$ in the highest (Figure~\ref{fig:single-class}(a)). Overall, the recovery decreases from $81\%$ to $61\%$, and the fraction of anomalies detected by DOCC that are lost increases from $1\%$ to $6\%$.

These results support the view that the outward correction is transferred through the coupling to the labeled anomalies: a labeled set concentrated on one class mainly corrects that class, and to a lesser extent the classes that are more strongly coupled to it.

\begin{table}[htbp]
\centering\small
\caption{Deep SAD with the uniform labeled set and with all labeled anomalies drawn from digit~7, on MNIST at $m=8192$ and the final step $T$, for the nine tasks whose normal class is not~7 (seed~0), pooled over the nine runs. For each anomaly class, the columns show the number of anomalies missed by DOCC per run (identical for both labeled sets), their median $\clab$ and the fraction recovered by Deep SAD. The last column is the difference in recovery in percentage points.}
\label{tab:single-class}
\resizebox{\linewidth}{!}{%
\begin{tabular}{lrrr@{\hspace{1.5em}}rrrr}
\toprule
& \multicolumn{3}{c}{uniform labeled set} & \multicolumn{3}{c}{labeled set from digit 7} & \\
\cmidrule(lr){2-4}\cmidrule(lr){5-7}
anomaly class & missed/run & median $\clab$ & recovered & missed/run & median $\clab$ & recovered & difference \\
\midrule
0 & 41 & 0.898 & 83\% & 41 & 0.839 & 38\% & $-45$ \\
1 & 50 & 0.866 & 92\% & 50 & 0.788 & 58\% & $-35$ \\
2 & 35 & 0.893 & 83\% & 35 & 0.840 & 44\% & $-39$ \\
3 & 49 & 0.911 & 69\% & 49 & 0.828 & 36\% & $-33$ \\
4 & 52 & 0.914 & 75\% & 52 & 0.899 & 67\% & $-8$ \\
5 & 37 & 0.896 & 72\% & 37 & 0.833 & 31\% & $-41$ \\
6 & 42 & 0.892 & 77\% & 42 & 0.800 & 22\% & $-55$ \\
7 (labeled) & 49 & 0.902 & 70\% & 49 & 1.091 & 98\% & $+28$ \\
8 & 52 & 0.972 & 83\% & 52 & 0.903 & 40\% & $-42$ \\
9 & 48 & 0.960 & 74\% & 48 & 1.011 & 78\% & $+5$ \\
\midrule
all but 7 & -- & -- & 79\% & -- & -- & 47\% & $-32$ \\
\bottomrule
\end{tabular}}
\end{table}

% ====================== end of Appendix G.3 ============================================
 
\end{document}